\documentclass[10pt,twocolumn,letterpaper]{article}

\usepackage[pagenumbers]{cvpr}

\usepackage{booktabs}
\usepackage{multirow}
\usepackage{amsmath,amssymb}

\definecolor{cvprblue}{rgb}{0.21,0.49,0.74}
\usepackage[pagebackref,breaklinks,colorlinks,allcolors=cvprblue]{hyperref}

\def\confName{CVPR}
\def\confYear{2027}

\title{DuoLoc: Fusing Multi-Planar Bird's-Eye and Range Views for Real-Time LiDAR Localization}

\author{Ayaan Choudhury\\
Indian Institute of Technology Jodhpur
\and
Avinash Sharma\\
Indian Institute of Technology Bombay
}

\begin{document}
\maketitle
\begin{abstract}
 Relocalization is an important task in autonomous navigation where the 6-DoF pose of the sensor is estimated from a single LiDAR scan. This task is non-trivial owing to severe sensor noise, variations in sampling rate, view-specific occlusions, movement of dynamic objects and often noisy ground-truth poses in real-world scenarios.  
Scene coordinate regression (SCR) is a popular learning-based approach for this task. However, current SCR methods rely on sparse 3D convolutions and on added components such as semantic distillation, ground-plane rectification and sometimes temporal fusion, which increase their computational cost. To address this inefficiency, we propose DuoLoc, a single-scan SCR network built only from dense 2D convolutions.
DuoLoc describes every point from two complementary projections of the scan, first a multi-planar bird's-eye view with a learned pillar encoder and second a full 360$^\circ$ range view, and regresses its world coordinate with a lightweight point-wise head trained with a simple L1 loss.
DuoLoc outperforms the current state of the art on QEOxford and is competitive on NCLT, with far fewer parameters and at real-time inference speed.
We further show that the benchmark labels themselves are inconsistent, as QEOxford places the same location at different coordinates on different days.
We propose MSCE, which optimizes the poses of all sessions of a scene jointly in one multi-session pose graph, and the resulting CEOxford labels are an order of magnitude more consistent across sessions than QEOxford.
The project page is at \url{https://ayaancdry.github.io/DuoLoc/}.
\end{abstract}
    
\section{Introduction}
\label{sec:intro}

Modern deep learning solutions coupled with dense 3D perception sensors such as LiDAR have revolutionized autonomous navigation in outdoor as well as indoor settings. Relocalization is a key task in the autonomous navigation domain with applications in planning and control~\cite{7490340}, multi-agent coordination~\cite{kim2010multiple} as well as in other domains like virtual reality~\cite{yu2021cofinet, 10.1609/aaai.v39i9.33055} and scene retrieval~\cite{warrier2026crossweave}. This task becomes critical in GPS-denied environments~\cite{5509700} such as regions shadowed by tall buildings, bridges \& trees, tunnels, parking structures and indoor spaces.

LiDAR-based relocalization involves accurately estimating the sensor/vehicle's 6-DoF pose consisting of position (3-DoF) and orientation (3-DoF) in the global frame of reference from a single input LiDAR scan.  
\begin{figure}[t]
  \centering
  \includegraphics[width=\linewidth]{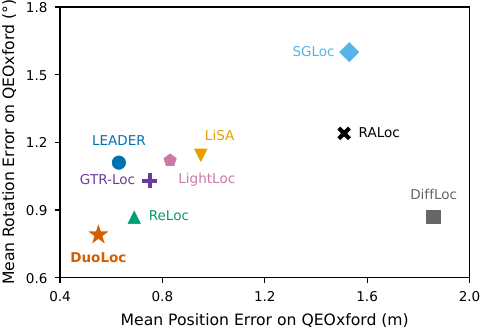}
  \caption{Mean position and orientation error over the four QEOxford test sessions. DuoLoc has the lowest errors of all methods.
  }
  \label{fig:teaser}
\end{figure}
There are multiple research challenges associated with this task. First, the LiDAR sensor readings are inherently noisy and thin out over long range. Second, dynamic objects such as moving cars temporarily block static structures, and changing seasons, growing vegetation, parked vehicles and construction alter a scene's appearance over time~\cite{ncarlevaris-2015a,RadarRobotCarDatasetArXiv}. Third, small variations in the vehicle's pose in another session can yield different sensor observations, making it difficult to accurately localize. Fourth, in urban environments, repetitive geometrical features like straight roads and uniform tree lines mean that distant places can often produce nearly identical scans, resulting in large position errors.
To complicate things further, the ground-truth poses used to train relocalization methods are often noisy themselves~\cite{10204339}.
Finally, the pose estimate must be calculated in real time and the scene representation itself must remain small enough to fit in memory.

Traditionally, LiDAR localization follows a retrieval-then-registration paradigm~\cite{Levinson2007MapBasedPV,121791}. However, storage \& retrieval in large maps become expensive in both memory and runtime. On the other hand, modern learning-based methods offer an alternative by encoding the scene directly within a neural network either through Absolute Pose Regression (APR) or through Scene Coordinate Regression (SCR).  
More specifically, APR methods~\cite{kendall2015posenet,9617633} predict the pose directly, but their accuracy remains limited. On the other hand, SCR methods~\cite{10204339,li2025lightloc,wu2026leader} split relocalization into two steps where first a network predicts the scene coordinates of the points for the input scan followed by RANSAC~\cite{Fischler1981RandomSC}, which recovers the pose from the resulting 3D--3D dense correspondences. Recent SCR methods have improved relocalization accuracy by adding components to a sparse 3D convolutional backbone, such as semantic distillation~\cite{10654844}, ground-plane rectification~\cite{wu2026leader}, attention modules~\cite{moon2026reloc}. However, these additions cost a large number of network parameters, slow down the runtime, or demand heavy preprocessing and compute. Moreover, sparse 3D convolutions need dedicated libraries~\cite{choy20194d}, whereas dense 2D convolutions are supported by every standard inference toolchain. Some methods also proposed temporal fusion over consecutive scans~\cite{zhu2026single} for improved localization; however, this cannot help when a robot needs to localize immediately from a single, isolated scan. 

To address the aforementioned challenges, we propose DuoLoc, a single-scan LiDAR SCR network built entirely from dense 2D convolutions, avoiding expensive 3D convolution blocks. More specifically, DuoLoc describes every 3D point in the input scan using two distinct but complementary projections. First, a multi-planar bird's-eye view (BEV) representation preserves the strict metric layout of the scene, and second, a full 360$^\circ$ range image captures every single return, ensuring we do not miss tall or distant structures that fall outside the BEV. The multi-scale features of the multi-planar BEV are extracted by a pillar encoder followed by a 2D U-Net with CBAM~\cite{woo2018cbam}, and a range-view encoder similarly encodes the range image. Subsequently,
a lightweight point-wise coordinate head fuses the two complementary features from the multi-planar BEV and the range image at each point and predicts the point's scene (world) coordinate.
This regression is performed with a simple L1 loss, unlike semantic, reliability or temporal supervision used in prior work. Finally, the pose is recovered by standard RANSAC exploiting dense 3D--3D correspondences between the single input scan and the predicted scene coordinates. In terms of quantitative performance on QEOxford~\cite{RadarRobotCarDatasetArXiv,10204339}, DuoLoc reduces the mean position and orientation errors of LEADER~\cite{wu2026leader} by 13\% and 29\% and is highly competitive on NCLT~\cite{ncarlevaris-2015a}, while using 4$\times$ fewer parameters and running up to 3$\times$ faster. As shown in \cref{fig:teaser}, DuoLoc achieves the lowest mean position and orientation errors on the QEOxford dataset. 

We further establish that the benchmark labels are themselves inconsistent in QEOxford~\cite{10204339}. Registering scans of the same places shows that the label set misplaces the same structure by 0.43--0.62\,m and 0.7--1.1$^\circ$ across days, due to which even a good method appears to yield erroneous poses. We therefore propose MSCE, which applies multi-session pose-graph optimization~\cite{kim2010multiple,kim2022ltmapper} to the benchmark and jointly optimizes all sessions in one pose graph of LiDAR odometry and scan registration instead of aligning each to a reference, yielding a more consistent label set named \textit{CEOxford} that is 7--10$\times$ more consistent in position and about 3$\times$ in orientation. We further report that our method DuoLoc yields superior results on CEOxford in comparison to other methods.

In summary, our key contributions are:
\begin{itemize}
  \item We propose DuoLoc, a single-scan SCR network that uses dense 2D convolutions, which describes every point by a multi-planar BEV with a learned pillar encoder and by a full 360$^\circ$ range image, fused at the point level by a point-wise head trained with a simple L1 loss.
  \item DuoLoc yields state-of-the-art accuracy on QEOxford and competitive accuracy on NCLT, with 4$\times$ fewer parameters and up to 3$\times$ faster inference than LEADER.
  \item We propose MSCE, a multi-session pose-graph refinement of the QEOxford labels. The resulting CEOxford labels are an order of magnitude more consistent across sessions, and we retrain four SCR methods on them.

\end{itemize}

\section{Related work}
\label{sec:related}

\subsection{Traditional relocalization}
Classical approaches keep an explicit map of the scene and follow a retrieval-then-registration paradigm. A global descriptor such as Scan Context~\cite{8593953}, PointNetVLAD~\cite{8578568}, MinkLoc3D~\cite{9423215}, HiTPR~\cite{10.1109/ICRA46639.2022.9811737} or CASSPR~\cite{Xia_2023_ICCV} first retrieves the most similar scans from a stored database, and the query is then registered against them~\cite{Levinson2007MapBasedPV}, either with ICP~\cite{121791} or with learned and robust correspondence estimation~\cite{Wang_2019_ICCV,chen2023sc2pcrpp}. Retrieval alone is fast but only as precise as the spacing of the stored scans, and a wrong candidate gives a wrong pose. Registration is accurate, but it needs a dense point cloud map whose storage and search become costly at city scale.

\subsection{Absolute pose regression}
Absolute pose regression (APR) is a learning-based, map-free method that predicts the pose in an end-to-end manner~\cite{kendall2015posenet}.
LiDAR-based APR methods PointLoc~\cite{9617633} and PosePN++~\cite{YU2022108685} derive poses from point-cloud features, HypLiLoc~\cite{wang2023hypliloc} merges point and projected features, and DiffLoc~\cite{10657300} refines poses via a diffusion model. Although APR is fast, it remains far less accurate than scene coordinate regression methods.

\begin{figure*}[t]
  \centering
  \includegraphics[width=\textwidth, trim={0.5cm 1cm 0cm 0cm}]{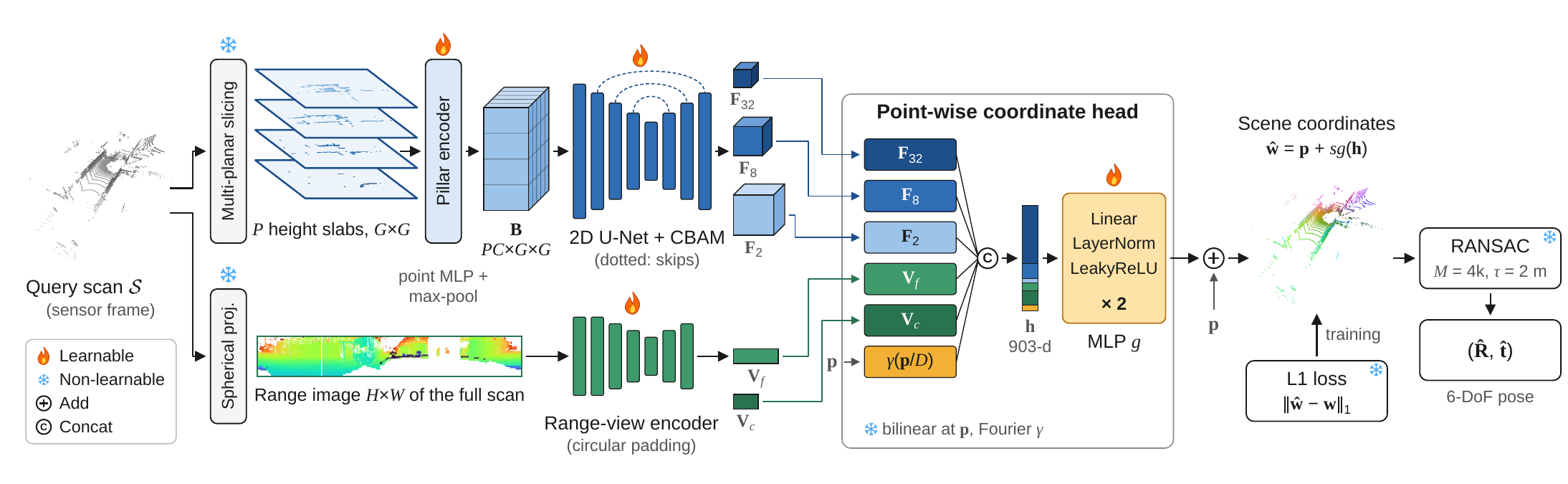}
  \caption{\textbf{Overview of DuoLoc.} The scan is cut into $P$ height slabs, whose cells are encoded by the pillar encoder into the BEV image $\mathbf{B}$, and a 2D U-Net turns $\mathbf{B}$ into the feature maps $\mathbf{F}_{32}$, $\mathbf{F}_{8}$ and $\mathbf{F}_{2}$ (\cref{sec:method:bev}). In parallel, the whole scan is projected onto a range image, from which a CNN with circular padding computes $\mathbf{V}_{f}$ and $\mathbf{V}_{c}$ (\cref{sec:method:rv}). For every point $\mathbf{p}$, the head samples the five maps at the point's position, appends the Fourier code $\gamma(\mathbf{p}/D)$ and predicts the world coordinate $\hat{\mathbf{w}}=\mathbf{p}+s\,g(\mathbf{h})$ (\cref{sec:method:head}). The network is trained with an L1 loss, and RANSAC recovers the pose $(\hat{\mathbf{R}},\hat{\mathbf{t}})$ from the correspondences $(\mathbf{p},\hat{\mathbf{w}})$ (\cref{sec:method:training}).}
  \label{fig:overview}
\end{figure*}

\subsection{Scene coordinate regression}
Unlike APR, scene coordinate regression (SCR) splits the relocalization task into two steps. A learning-based network first predicts the world coordinates of the points in the input scan, and subsequently RANSAC~\cite{Fischler1981RandomSC} recovers the sensor pose from the resulting 3D--3D correspondences between the points in the input sensor coordinate and the output scene coordinate, in a map-free setting. SGLoc~\cite{10204339} was the first to bring this formulation to LiDAR, using a sparse 3D convolutional network built on the Minkowski Engine~\cite{choy20194d}. Later work kept this sparse convolutional design and extended it with new components, such as semantic distillation during training in LiSA~\cite{10654844}, sample classification guidance in LightLoc~\cite{li2025lightloc}, rotation-aware modules in RALoc~\cite{Yang_2025_ICCV}, learnable context tokens with attention in ReLoc~\cite{moon2026reloc}, and ground-plane rectification with reliability loss in LEADER~\cite{wu2026leader}. TempLoc~\cite{zhu2026single} takes a different route and fuses consecutive scans, which requires a history of scans at test time.

\subsection{Projection-based LiDAR representations}
A common way to process LiDAR scans efficiently is to project them into 2D images, which can then be handled by standard 2D CNNs, such as in LiDAR detection~\cite{lang2019pointpillars}, segmentation~\cite{8967762} and place recognition~\cite{luo2023bevplace,ma2022ral}. A bird's-eye view (BEV) built from pillar features~\cite{lang2019pointpillars} keeps the metric layout of the scene, but it covers only a bounded region around the sensor and merges each vertical column into a single feature. Slicing the scene into several height slabs keeps more of this vertical structure~\cite{choudhury2026mb}. A range view instead projects the whole scan onto a spherical image~\cite{8967762}, so it also keeps tall and distant structures that fall outside the BEV, but the metric size of objects changes with their distance and neighboring pixels can lie far apart in 3D. Detection and segmentation networks fuse BEV and range-view features at the point level~\cite{zhou2020end,xu2021rpvnet,li2022cpgnet}, but to label each point with a class, not to regress where it lies in a known scene.
DuoLoc combines a multi-planar BEV with a 360$^\circ$ range view, so that each view covers what the other loses.

\section{Method}
\label{sec:method}

\subsection{Overview}
\label{sec:method:overview}
We give an overview of DuoLoc in \cref{fig:overview}. Given a LiDAR scan $\mathcal{S}=\{\mathbf{p}_i\}_{i=1}^{N}$ in the sensor frame, DuoLoc estimates the sensor pose $\mathbf{T}=(\mathbf{R},\mathbf{t})\in SE(3)$ in the world frame of a previously visited scene.
More specifically, DuoLoc predicts for every point its world coordinate $\hat{\mathbf{w}}_i$, supervised by $\mathbf{w}_i=\mathbf{R}\mathbf{p}_i+\mathbf{t}$ from the label pose, and recovers the pose from the correspondences $(\mathbf{p}_i,\hat{\mathbf{w}}_i)$ with RANSAC.
A point-wise head (\cref{sec:method:head}) reads every point from a multi-planar BEV (\cref{sec:method:bev}) and from a range image of the full scan (\cref{sec:method:rv}), so that apart from scattering points into cells and pixels, every operation is a dense 2D convolution or a per-point MLP.
We present MSCE, which makes the labels of all sessions of a scene consistent with each other, in \cref{sec:method:msce}.

\subsection{Multi-planar BEV}
\label{sec:method:bev}
Our method DuoLoc represents the scan as a multi-planar BEV, which keeps its vertical structure while remaining suitable for 2D convolutions. First, we keep the points inside a fixed box around the sensor and cut the box into $P$ horizontal slabs of equal thickness, each rasterized into a $G\times G$ grid.
Every point thus falls into exactly one cell $(k_i,u_i,v_i)$, with slab $k_i$ and grid indices $(u_i,v_i)$.
We also keep its continuous grid position $(\tilde{u}_i,\tilde{v}_i)\in[0,G-1]^2$, of which $(u_i,v_i)$ is the integer part, because the head samples the BEV features there (\cref{sec:method:head}). Next, unlike a similar BEV representation proposed in MB-Loc~\cite{choudhury2026mb}, which stores only one value per cell (the z-height of the closest point), we let a small network, the pillar encoder, summarize the points of each cell in the spirit of PointPillars~\cite{lang2019pointpillars}. Each point is described by a 16-dimensional vector $\tilde{\mathbf{f}}_i$ of its own measurements, its position inside its cell and slab, and its relation to the other points of the cell, with lengths divided by $D=100$\,m (Suppl.~\cref{sec:supp:method:bev}). 

Subsequently, a shared MLP $\phi$ maps every point to a feature with $C$ channels, the feature $\mathbf{c}_{kuv}\in\mathbb{R}^{C}$ of a cell is the channel-wise maximum of $\phi(\tilde{\mathbf{f}}_i)$ over the points in it, and empty cells are set to zero.
Stacking the $P$ slabs along the channel dimension gives a BEV image $\mathbf{B}\in\mathbb{R}^{PC\times G\times G}$, which a standard 2D CNN can process.
Finally, a 2D U-Net turns $\mathbf{B}$ into a feature pyramid.
Its encoder is a ResNet-style network~\cite{he2016deep} that reaches stride 32, with a CBAM block~\cite{woo2018cbam} at the end of each stage to reweight channels and positions, and its decoder upsamples back to stride 2 with skip connections from the encoder.
The head reads three levels of this pyramid, indexed by their stride, of which the coarsest $\mathbf{F}_{32}$ has a receptive field that covers a large part of the scene and thus identifies where along the route the scan is, and the finest level $\mathbf{F}_{2}$ keeps the local geometry needed to place an individual point.

\subsection{Range image }
\label{sec:method:rv}
The BEV box must be bounded to keep the grid fine, so it discards tall and distant structures above the box even though they are particularly informative about the sensor's orientation.
In order to capture the complementary information from scene geometry, in a separate feature extraction branch, we project the whole scan, without the box, onto a spherical range image of $H\times W$ pixels~\cite{8967762}, indexed by each point's normalized azimuth $a_i\in[0,1)$, which covers the full 360$^\circ$, and its normalized elevation $e_i\in[0,1]$.
A small CNN, which pads the azimuth circularly so that no seam appears behind the vehicle, encodes it into a fine map $\mathbf{V}_{f}$ of the vertical structure around each point and a coarse map $\mathbf{V}_{c}$ of wide azimuthal context (Suppl.~\cref{sec:supp:method:rv}).

\subsection{Point-wise coordinate head}
\label{sec:method:head}
To combine the metric layout of the BEV with the vertical and distant context of the range image, the point-wise head fuses both at each point and predicts a coordinate for every point inside the BEV box.
It samples each BEV level bilinearly at the point's continuous grid position $(\tilde{u}_i,\tilde{v}_i)$, rescaled to the level's resolution and without rounding to a cell, and each range-view map bilinearly at $(a_i,e_i)$, wrapping around in azimuth.
It adds a Fourier encoding $\gamma$~\cite{mildenhall2021nerf} of the point's own scaled position $\mathbf{p}_i/D$ with $L=6$ frequencies, which tells the head where inside the sampled features the point lies.
The concatenation $\mathbf{h}_i$ of the samples of $\mathbf{F}_{32}$, $\mathbf{F}_{8}$, $\mathbf{F}_{2}$, $\mathbf{V}_{f}$ and $\mathbf{V}_{c}$ and of $\gamma(\mathbf{p}_i/D)$ has $512+128+32+64+128+39=903$ dimensions and passes through an MLP $g$ with two hidden layers of 128 units and three outputs, and the head regresses the world coordinate as an offset from the point itself,
\begin{equation}
  \hat{\mathbf{w}}_i \;=\; \mathbf{p}_i + s\,g(\mathbf{h}_i).
  \label{eq:head}
\end{equation}
Predicting an offset rather than an absolute coordinate removes the part of $\mathbf{w}_i$ that is already known, namely the point's position relative to the sensor, so the network only has to explain the sensor's pose.
As the offset reaches hundreds of metres, the fixed scale $s=100$ lets $g$ produce it with outputs of order one.
The last layer of $g$ is initialized to zero, so training starts from $\hat{\mathbf{w}}_i=\mathbf{p}_i$.
Because every point is described by its own samples and position, the prediction is not shared within a cell, and RANSAC receives the actual points of the scan rather than cell centres.

\subsection{Training and pose estimation}
\label{sec:method:training}
The network is trained with a plain L1 loss, the mean of $\lVert\hat{\mathbf{w}}_i-\mathbf{w}_i\rVert_1$ over all points of the batch at which the head is evaluated. DuoLoc uses no reliability or uncertainty output, no semantic or auxiliary supervision and no temporal information.
We augment each training scan with a random horizontal translation and a random rotation about the vertical axis, and transform its label pose accordingly, so that the targets $\mathbf{w}_i$ are unchanged.
This exposes the network to viewpoints between the training trajectories, such as another lane or heading.
To simulate occlusion, we also remove a random azimuth sector of the scan and randomly drop points. At test time, the head is evaluated on all points of the scan inside the box, and the pose is estimated from at most $M$ of the correspondences $\{(\mathbf{p}_i,\hat{\mathbf{w}}_i)\}$ with RANSAC~\cite{Fischler1981RandomSC}.
Each hypothesis is fitted to three correspondences by SVD~\cite{4767965} and scored by its correspondences within $\tau$, the final pose $(\hat{\mathbf{R}},\hat{\mathbf{t}})$ is a least-squares fit to the inliers of the best one (Suppl.~\cref{sec:supp:method:pose}), and every scan is localized independently.
The values of $P$, $G$, $M$, $\tau$ and the box are given in \cref{sec:experiments}, and the sampling of the correspondences and the stopping criterion in Suppl.~\cref{sec:supp:method:pose}.

\subsection{Multi-session consistency enhancement (MSCE) of the labels}
\label{sec:method:msce}
An SCR network learns a scene from the label poses of its training scans and is scored against those of its test scans, so labels that put the same place at different coordinates in different sessions bound the accuracy that any method can reach and measure.
PQEE~\cite{10204339} refined the GPS/INS labels of Oxford by aligning 20\,m pieces of every session rigidly to one reference session, which leaves the errors within a piece, the errors within the reference session and the errors of the reference itself.
MSCE instead optimizes the poses of all sessions jointly in one pose graph~\cite{article} without a reference session, so that the LiDAR scans decide where a place is and the original labels only fix the global frame.
This is the standard formulation of multi-session pose-graph SLAM~\cite{kim2010multiple,kim2022ltmapper}, and our contribution lies in applying it carefully to the Oxford benchmark and in measuring its effect on localization.
The unknowns of the graph are the poses $\mathbf{X}_j=(\mathbf{R}_j,\mathbf{t}_j)$ of keyframes placed every 2\,m of travel in every session, initialized at their original label poses $\bar{\mathbf{T}}_j$.
Each factor compares the relative pose $\mathbf{X}_j^{-1}\mathbf{X}_l$ of two keyframes $j$ and $l$ with a relative pose $\mathbf{Z}_{jl}$ measured from the LiDAR, and $\mathbf{r}_{jl}\in\mathbb{R}^6$ denotes the rotation and translation by which the two differ.
Odometry factors $\mathcal{E}_{\mathrm{odo}}$ connect consecutive keyframes of a session, with $\mathbf{Z}_{jl}$ from KISS-ICP~\cite{vizzo2023kiss} and a covariance $\boldsymbol{\Sigma}_{jl}$ that grows with their distance, so they hold the local shape of the trajectory while allowing slow drift.
Registration factors $\mathcal{E}_{\mathrm{reg}}$ connect keyframes of the same place, in different sessions or in revisits within a session, with $\mathbf{Z}_{jl}$ from point-to-plane ICP~\cite{CHEN1992145} between the two scans.
A weak prior with residual $\mathbf{r}^{0}_{j}$ pulls every keyframe towards its original label and thus keeps the global frame of the dataset.
The poses are the solution of
\begin{equation}
  \begin{aligned}
  \min_{\{\mathbf{X}_j\}}\ &\sum_{(j,l)\in\mathcal{E}_{\mathrm{odo}}}\lVert\mathbf{r}_{jl}\rVert^2_{\boldsymbol{\Sigma}_{jl}}
  +\sum_{(j,l)\in\mathcal{E}_{\mathrm{reg}}}\rho\big(\lVert\mathbf{r}_{jl}\rVert^2_{\boldsymbol{\Sigma}_{\mathrm{reg}}}\big)\\
  &+\sum_{j}\lVert\mathbf{r}^{0}_{j}\rVert^2_{\boldsymbol{\Sigma}_{0}},
  \end{aligned}
  \label{eq:graph}
\end{equation}
where $\lVert\mathbf{r}\rVert^2_{\boldsymbol{\Sigma}}=\mathbf{r}^{\top}\boldsymbol{\Sigma}^{-1}\mathbf{r}$ and the Cauchy loss $\rho$ down-weights wrong ICP matches and moved objects instead of letting them distort the solution.
We solve \cref{eq:graph} by Gauss--Newton with iteratively reweighted least squares, and give all residuals, covariances and thresholds in Suppl.~\cref{sec:supp:method:msce}.

Finally, the correction $\mathbf{X}_j\bar{\mathbf{T}}_j^{-1}$ of each keyframe is interpolated to the scans between keyframes, by spherical linear interpolation~\cite{Shoemake1985AnimatingRW} for the rotation and linearly for the translation, and applied to their original label poses.
The resulting label set, which we call CEOxford, varies smoothly along each trajectory and is stored in double precision.
As with PQEE, the labels of training and test sessions are refined, but the network never sees test scans during training, and we measure the consistency of the labels on scans that were not used to build the graph in \cref{sec:exp:labels}.

\section{Experimental Evaluation}
\label{sec:experiments}

\subsection{Experimental setup}
\label{sec:exp:setup}

\textbf{Datasets:} We evaluate on two outdoor benchmarks.
\textit{QEOxford}~\cite{RadarRobotCarDatasetArXiv,10204339} is the Oxford Radar RobotCar dataset with the labels refined by PQEE~\cite{10204339}, with about 9\,km of urban driving per session recorded with a Velodyne HDL-32E. We train on sessions 11-14-02-26, 14-12-05-52, 14-14-48-55 and 18-15-20-12 and test on 15-13-06-37, 17-13-26-39, 17-14-03-00 and 18-14-14-42.
\textit{NCLT}~\cite{ncarlevaris-2015a} was recorded with a Segway robot on the University of Michigan North Campus over 15 months. We train on 2012-01-22, 2012-02-02, 2012-02-18 and 2012-05-11 and test on 2012-02-12, 2012-02-19, 2012-03-31 and 2012-05-26.

\noindent\textbf{Implementation details:}
We implemented DuoLoc using PyTorch~\cite{paszke2019pytorch} on a single RTX 5070 Ti GPU (16\,GB) with 64\,GB of host memory and use $P=15$ slabs, a $G=512$ grid over a box centred on the sensor that covers $120\times90$\,m around each scan on Oxford and $100\times100$\,m on NCLT, and a $32\times1024$ range image matching the 32 beams of the HDL-32E in both datasets.  During training, scans are rotated about the vertical axis within $\pm30^\circ$ on Oxford, where the vehicle drives the route in the same direction every time, and within $\pm180^\circ$ on NCLT, where the robot traverses the campus in all directions. We train with AdamW~\cite{loshchilov2017decoupled} (learning rate: $10^{-3}$), batch size 8 for 80 epochs.
RANSAC uses $M=4000$ correspondences and an inlier threshold $\tau=2$\,m. The exact box, augmentation details, optimization and RANSAC settings are given in Suppl.~\cref{sec:supp:impl}.

\begin{table*}[t]
  \centering
  \caption{\textbf{Results on QEOxford.} Mean position error (m) / mean orientation error ($^\circ$) per test session and averaged. Best in bold, second best underlined.}
  \label{tab:oxford}
  \small
  \begin{tabular}{@{}llccccc@{}}
    \toprule
    & Method & 15-13-06-37 & 17-13-26-39 & 17-14-03-00 & 18-14-14-42 & Average \\
    \midrule
    \multirow{4}{*}{APR}
    & PointLoc~\cite{9617633} & 10.75 / 2.36 & 11.07 / 2.21 & 11.53 / 1.92 & 9.82 / 2.07 & 10.79 / 2.14 \\
    & PosePN++~\cite{YU2022108685} & 4.54 / 1.83 & 6.44 / 1.78 & 4.89 / 1.55 & 4.64 / 1.61 & 5.13 / 1.69 \\
    & HypLiLoc~\cite{wang2023hypliloc} & 5.03 / 1.46 & 4.31 / 1.43 & 3.61 / 1.11 & 2.61 / 1.09 & 3.89 / 1.27 \\
    & DiffLoc~\cite{10657300} & 2.03 / 1.04 & 1.78 / \underline{0.79} & 2.05 / \underline{0.83} & 1.56 / \textbf{0.83} & 1.86 / \underline{0.87} \\
    \midrule
    \multirow{8}{*}{SCR}
    & SGLoc~\cite{10204339} & 1.79 / 1.67 & 1.81 / 1.76 & 1.33 / 1.59 & 1.19 / 1.39 & 1.53 / 1.60 \\
    & LiSA~\cite{10654844} & 0.94 / 1.10 & 1.17 / 1.21 & 0.84 / 1.15 & 0.85 / 1.11 & 0.95 / 1.14 \\
    & LightLoc~\cite{li2025lightloc} & 0.82 / 1.12 & 0.85 / 1.07 & 0.81 / 1.11 & 0.82 / 1.16 & 0.83 / 1.12 \\
    & RALoc~\cite{Yang_2025_ICCV} & 1.52 / 1.28 & 1.71 / 1.27 & 1.37 / 1.20 & 1.41 / 1.23 & 1.51 / 1.24 \\
    & GTR-Loc~\cite{yu2025gtrloc} & 0.77 / 1.02 & 0.77 / 1.01 & 0.67 / 1.01 & 0.80 / 1.07 & 0.75 / 1.03 \\
    & ReLoc~\cite{moon2026reloc} & 0.73 / \underline{0.87} & \underline{0.64} / 0.83 & \underline{0.57} / 0.85 & 0.80 / 0.94 & 0.69 / \underline{0.87} \\
    & LEADER~\cite{wu2026leader} & \underline{0.69} / 1.08 & \underline{0.64} / 1.16 & 0.59 / 1.10 & \underline{0.62} / 1.09 & \underline{0.63} / 1.11 \\
    & DuoLoc (ours) & \textbf{0.59} / \textbf{0.81} & \textbf{0.54} / \textbf{0.74} & \textbf{0.52} / \textbf{0.77} & \textbf{0.56} / \underline{0.85} & \textbf{0.55} / \textbf{0.79} \\
    \bottomrule
  \end{tabular}
\end{table*}

\begin{table*}[t]
  \centering
  \caption{\textbf{Results on NCLT.} Mean position error (m) / mean orientation error ($^\circ$) per test session and averaged. Best in bold, second best underlined.}
  \label{tab:nclt}
  \small
  \begin{tabular}{@{}llccccc@{}}
    \toprule
    & Method & 2012-02-12 & 2012-02-19 & 2012-03-31 & 2012-05-26 & Average \\
    \midrule
    \multirow{4}{*}{APR}
    & PointLoc~\cite{9617633} & 7.23 / 4.88 & 6.31 / 3.89 & 6.71 / 4.32 & 10.02 / 5.32 & 7.57 / 4.60 \\
    & PosePN++~\cite{YU2022108685} & 4.97 / 3.75 & 3.68 / 2.65 & 4.35 / 3.38 & 9.59 / 4.49 & 5.65 / 3.57 \\
    & HypLiLoc~\cite{wang2023hypliloc} & 1.71 / 3.56 & 1.68 / 2.69 & 1.52 / 2.90 & 2.90 / 3.47 & 1.95 / 3.16 \\
    & DiffLoc~\cite{10657300} & 0.99 / 2.40 & 0.92 / 2.14 & 0.98 / 2.27 & 1.88 / 2.43 & 1.19 / 2.31 \\
    \midrule
    \multirow{9}{*}{SCR}
    & SGLoc~\cite{10204339} & 1.20 / 3.08 & 1.20 / 3.05 & 1.12 / 3.28 & 3.81 / 4.74 & 1.83 / 3.54 \\
    & LiSA~\cite{10654844} & 0.97 / 2.23 & 0.91 / 2.09 & 0.87 / 2.21 & 3.30 / 2.84 & 1.51 / 2.34 \\
    & LightLoc~\cite{li2025lightloc} & 1.03 / 2.91 & 0.92 / 2.63 & 0.86 / 2.78 & 3.99 / 3.49 & 1.70 / 2.95 \\
    & RALoc~\cite{Yang_2025_ICCV} & 1.61 / 4.71 & 1.61 / 4.88 & 1.58 / 4.71 & 3.51 / 5.40 & 2.07 / 4.92 \\
    & GTR-Loc~\cite{yu2025gtrloc} & 0.95 / 2.53 & 0.82 / 2.45 & 0.82 / 2.52 & 3.01 / 2.99 & 1.40 / 2.62 \\
    & ReLoc~\cite{moon2026reloc} & 0.88 / 2.25 & 0.76 / 2.01 & 0.65 / 2.18 & 2.46 / 2.66 & 1.19 / 2.28 \\
    & LEADER~\cite{wu2026leader} & \textbf{0.37} / \textbf{1.89} & \textbf{0.27} / \textbf{1.75} & \textbf{0.29} / \underline{1.81} & \textbf{0.32} / \underline{1.79} & \textbf{0.31} / \underline{1.81} \\
    & DuoLoc (ours) & \underline{0.48} / \underline{1.93} & \underline{0.31} / \textbf{1.75} & \underline{0.31} / \textbf{1.80} & \underline{0.38} / \textbf{1.74} & \underline{0.37} / \textbf{1.80} \\
    \bottomrule
  \end{tabular}
\end{table*}

\begin{figure*}[t]
  \centering
  \includegraphics[width=\textwidth]{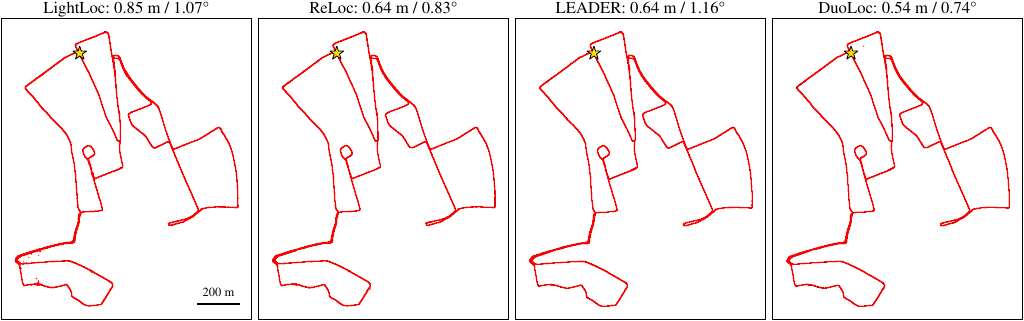}
  \caption{\textbf{Predicted positions on QEOxford session 17-13-26-39.} Ground truth in black, predictions in red; the star marks the first scan. LightLoc, ReLoc and LEADER are evaluated with their released weights.}
  \label{fig:traj_oxford}
\end{figure*}

\subsection{Results}
We compare DuoLoc with the published results on QEOxford~\cite{RadarRobotCarDatasetArXiv} in \cref{tab:oxford}.
DuoLoc has the lowest mean position error on every test session and on average, 0.55\,m against 0.63\,m for the previous best, LEADER (13\% lower).
It also has the lowest average orientation error, 0.79$^\circ$ against 1.11$^\circ$ for LEADER (29\% lower), and the lowest on three of the four sessions.
Scored scan by scan against the same labels, DuoLoc is more accurate in position than LightLoc, ReLoc and LEADER (released weights) on 74--87\% of the route segments of 200 consecutive scans (Wilcoxon signed-rank test, $p<10^{-40}$ in position and orientation), and the 95\% interval of its gain over LEADER is 0.08--0.13\,m.
In terms of qualitative visualisation, \cref{fig:traj_oxford} shows that DuoLoc follows the route closely and has only 8 scans with an error above 5\,m, against 234 for LightLoc, 130 for ReLoc and 82 for LEADER.

\begin{figure*}[t]
  \centering
  \includegraphics[width=\textwidth]{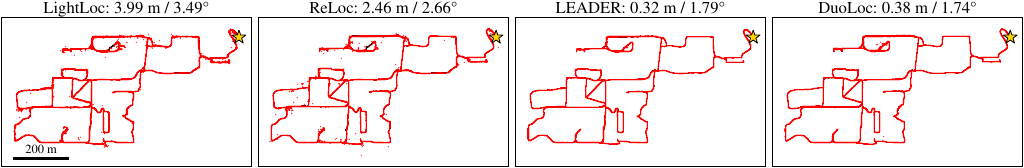}
  \caption{\textbf{Predicted positions on NCLT session 2012-05-26.} Ground truth in black, predictions in red; the star marks the first scan. LightLoc, ReLoc and LEADER are evaluated with their released weights.}
  \label{fig:traj_nclt}
\end{figure*}

We also report the results on NCLT~\cite{ncarlevaris-2015a} in \cref{tab:nclt}.
DuoLoc is second only to LEADER in position (0.37\,m against 0.31\,m), matches it in orientation and reduces the position error of every other method by more than a factor of three.
\cref{fig:traj_nclt} shows that on 2012-05-26, the earlier SCR methods fail on large parts of the route, whereas DuoLoc stays close to LEADER. One probable reason why DuoLoc is only on par with LEADER on NCLT is that this data is recorded from a Segway platform, which pitches as it drives, and LEADER levels every scan to the ground plane before its network, whereas the slabs of DuoLoc are fixed in the sensor frame. 

\begin{figure}[t]
  \centering
  \includegraphics[width=\linewidth, trim={0cm 0.4cm 0cm 0cm}, clip,]{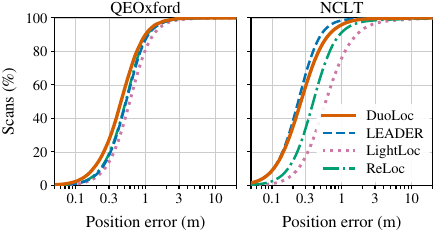}
  \caption{\textbf{Cumulative distribution of the position error} over all test scans of the QEOxford and the NCLT datasets.}
  \label{fig:cdf}
\end{figure}

\noindent\textbf{Error distribution:}
We plot the cumulative distribution of the position error over all test scans in \cref{fig:cdf}.
On QEOxford, 57.6\% of the DuoLoc predictions are within 0.5\,m against 46.6\% for LEADER, and the 99th percentile of the error is 2.40\,m against 2.60\,m.
On NCLT, LEADER is more accurate at every threshold, but both rarely fail: 99\% of their scans are within 1.82\,m (DuoLoc) and 1.19\,m (LEADER), against 4.96\,m for ReLoc and 8.68\,m for LightLoc.

\subsection{Runtime comparison}
\label{sec:exp:runtime}

We compare the number of parameters and the end-to-end median latency in \cref{tab:latency}, measured from the raw scan to the pose on one RTX 5070 Ti with the same protocol for every method. DuoLoc has the fewest parameters and runs in real time on both datasets (20\,Hz and 10\,Hz).
LightLoc and ReLoc are faster, mainly because their preprocessing is a single voxelization while DuoLoc builds two projections, but they are clearly less accurate, and LEADER is 3.0$\times$ slower than DuoLoc on QEOxford and 1.9$\times$ on NCLT.
LEADER's network and pose solver alone take 46.0 and 48.2\,ms, consistent with the 46 and 48\,ms reported in LEADER, which are averaged over a batch and leave out the preprocessing, including its ground segmentation and plane fitting on QEOxford. Please refer to Suppl.~\cref{tab:runtime} for more details.

\subsection{Ablation studies}
\label{sec:exp:ablation}

\begin{table}[t]
  \centering
  \caption{\textbf{Parameters and runtime.} Number of parameters in millions and end-to-end median time per scan in milliseconds (ms).}
  \label{tab:latency}
  \small
  \begin{tabular}{@{}lccc@{}}
    \toprule
    Dataset &  & QEOxford & NCLT \\ 
    \midrule
    Method & Param. & Time (ms) & Time (ms) \\
    \midrule
    LightLoc~\cite{li2025lightloc} & 21.4 & 12.8 & 13.1 \\
    ReLoc~\cite{moon2026reloc} & 40.5 & 16.4 & 15.3 \\
    LEADER~\cite{wu2026leader} & 73.1 & 58.0 & 52.8 \\
    DuoLoc (ours) & 16.5 & 19.4 & 28.1 \\
    \bottomrule
  \end{tabular}
\end{table}

\textbf{Slabs and grid size:}
We vary the number of height slabs $P$ and the BEV grid size $G$ on QEOxford and report in \cref{tab:grid} the mean and median position (m) / orientation ($^\circ$) error averaged over the four test sessions, the 90th percentile of the position error (m) and the end-to-end median time per scan (ms). Going from $G=256$ to $512$ lowers the mean position error from 0.59 to 0.55\,m for 1--4\,ms more per scan, while the number of slabs barely matters, as even 5 slabs reach the same accuracy at $G=512$.  
~\\

\noindent\textbf{Components:}
We remove one component at a time from DuoLoc on NCLT, at $P=15$ and $G=256$ to keep the training cost low, and report the results in \cref{tab:components} where we additionally show the mean position error with errors clipped at 5\,m (Clip.) and the number of scans with a position error above 5 and 20\,m. The removed components are the range image (RM), the pillar encoder (replaced by one occupancy value per cell), and the point-wise head (replaced by a per-cell output read bilinearly at each point). Each removal raises the mean, median and the 90th percentile of the position error and the orientation error. The per-cell head is no better than removing the range image, since a per-cell output cannot use the range image or the positional encoding, and the point-wise head is what lets each point combine the two views.
\begin{table}[t]
  \centering
  \caption{\textbf{Ablation results on slabs $P$ and grid size $G$.}}
  \label{tab:grid}
  \small
  \begin{tabular}{@{}cccccc@{}}
    \toprule
    $P$ & $G$ & Mean & Median & p90 & ms \\
    \midrule
    10 & 256 & 0.59 / 0.80 & 0.48 / 0.69 & 1.03 & 15.9 \\
    15 & 256 & 0.59 / 0.78 & 0.48 / 0.68 & 1.05 & 15.1 \\
    5  & 512 & 0.55 / 0.79 & 0.45 / 0.68 & 0.98 & 16.3 \\
    10 & 512 & 0.55 / 0.77 & 0.44 / 0.68 & 0.98 & 17.2 \\
    15 & 512 & 0.55 / 0.79 & 0.44 / 0.68 & 1.00 & 19.4 \\
    \bottomrule
  \end{tabular}
\end{table}
\begin{table}[t]
  \centering
  \caption{\textbf{Ablation results on components of DuoLoc.}}
  \label{tab:components}
  \small
  \resizebox{\columnwidth}{!}{%
  \begin{tabular}{@{}lcccccc@{}}
    \toprule
    Variant & Mean & Median & Clip.\ & p90 & $>5$\,m & $>20$\,m \\
    \midrule
    DuoLoc & \textbf{0.53} / \textbf{1.85} & \textbf{0.31} / \textbf{1.55} & \textbf{0.41} & \textbf{0.73} & \textbf{396} & \textbf{44} \\
    w/o RM & 0.54 / 1.97 & 0.35 / 1.64 & 0.45 & 0.83 & 409 & 50 \\
    w/o pillars & 0.57 / 1.98 & 0.35 / 1.62 & 0.46 & 0.84 & 459 & 74 \\
    per-cell head & 0.64 / 1.97 & 0.35 / 1.67 & 0.46 & 0.82 & 452 & 52 \\
    \bottomrule
  \end{tabular}}
\end{table}
\begin{table}[t]
  \centering
\caption{\textbf{Robustness of DuoLoc to degraded scans.} Mean position (m) / orientation ($^\circ$) error on QEOxford and NCLT.}
  \label{tab:robustness}
  \small
  \begin{tabular}{@{}lcc@{}}
    \toprule
    Condition & QEOxford & NCLT \\
    \midrule
    None & 0.55 / 0.79 & 0.37 / 1.80 \\
    Dropout 0--50\% & 0.56 / 0.81 & 0.38 / 1.81 \\
    Noise $\sigma=0.05$\,m & 0.56 / 0.80 & 0.44 / 1.87 \\
    \bottomrule
  \end{tabular}
\end{table}

\noindent\textbf{Robustness:}
We apply two perturbations to every test scan without retraining the models of \cref{tab:oxford,tab:nclt}, dropping a random fraction of up to 50\% of the points and adding Gaussian noise with $\sigma=0.05$\,m to the point coordinates, and report the results in \cref{tab:robustness}.
Both barely affect DuoLoc, raising the mean position error by at most 0.01\,m on QEOxford and 0.07\,m on NCLT.

\noindent \textbf{Please refer to the supplementary material for more results.}
\begin{table}[t]
  \centering
  \caption{\textbf{Consistency of the Oxford labels.} Median ICP offset between the label poses of two scans of the same place.}
  \label{tab:labels}
  \small
  \begin{tabular}{@{}lccc@{}}
    \toprule
    Pairs & GPS/INS & QEOxford & CEOxford \\
    \midrule
    Across days (m) & 2.2--3.1 & 0.43--0.62 & \textbf{0.050--0.065} \\
    Across days ($^\circ$) & 0.60--0.85 & 0.72--1.08 & \textbf{0.21--0.33} \\
    Within a drive (m) & 1.0--1.5 & 0.77--1.36 & \textbf{0.05--0.14} \\
    \midrule
    \multicolumn{4}{l}{\emph{factors withheld from the graph}} \\
    18-14 vs.\ 11-14 (m) & 1.87 & 0.51 & \textbf{0.047} \\
    Within 18-14 (m) & 2.97 & 1.93 & \textbf{0.39} \\
    \midrule
    10 frames apart (m) & 0.088 & 0.146 & \textbf{0.052} \\
    \bottomrule
  \end{tabular}
\end{table}
\subsection{Label consistency and CEOxford}
\label{sec:exp:labels}
\begin{figure}[t]
  \centering
  \includegraphics[width=\linewidth]{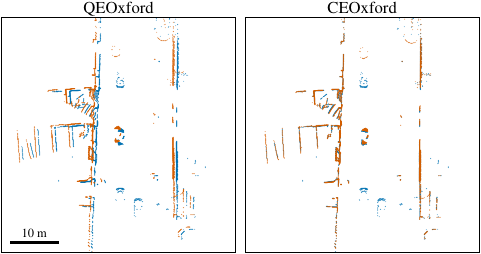}
  \caption{\textbf{Two sessions placed by their labels.} Top view of one place in 15-13-06-37 (blue) and 14-12-05-52 (orange), with the QEOxford (left) and CEOxford (right) labels, drawn in the frame of the first scan (points 0.4 to 4\,m above the ground).}
  \label{fig:labels}
\end{figure}

\textbf{Label consistency:}
We measure how well the labels agree and report the results in \cref{tab:labels}. For pairs of scans that the labels place at the same spot, we register the two scans with ICP and take the median residual offset over 60 pairs per group, drawn from scans that are not keyframes of the MSCE graph. A perfect label set would give the noise of the registration itself, which the last row estimates from scans 10 frames apart.
QEOxford removes most of the GPS/INS error between days, but on the test sessions its revisits within one drive are no more consistent than with GPS/INS.
CEOxford brings the disagreement across days down to the registration noise, 7--10$\times$ lower in position and about 3$\times$ in orientation.
To test places that the graph does not constrain directly, we withhold all registration factors between 18-14-14-42 and 11-14-02-26 and all revisit factors within 18-14-14-42. These pairs still agree as well as those of the constrained sessions, and the revisits within 18-14-14-42 improve by 5$\times$. We show in \cref{fig:labels} a place at the 90th percentile of the QEOxford misalignment over 713 places along the route, where walls and poles appear twice with the QEOxford labels and coincide with the CEOxford labels. These labels are defined by the scene geometry, which is also what a LiDAR localizer has to reproduce, and although no factor was built from the measured scans, their poses are interpolated from keyframes 2\,m apart.

\begin{table}[t]
  \centering
  \caption{\textbf{Training and testing on CEOxford.} Mean position (m) / orientation ($^\circ$) error averaged over the four test sessions.}
  \label{tab:ceoxford}
  \small
  \begin{tabular}{@{}lccc@{}}
    \toprule
    Method & Param. & QEOxford & CEOxford \\
    \midrule
    LightLoc~\cite{li2025lightloc} & 21.4 & 0.83 / 1.12 & 0.57 / 0.86 \\
    ReLoc~\cite{moon2026reloc} & 40.5 & 0.69 / 0.87 & 0.55 / 0.65 \\
    LEADER~\cite{wu2026leader} & 73.1 & 0.63 / 1.11 & 0.37 / 0.83 \\
    DuoLoc (ours) & 16.5 & 0.55 / 0.79 & 0.27 / 0.55 \\
    \bottomrule
  \end{tabular}
\vspace{-12pt}
\end{table}

\smallskip
\noindent\textbf{Training on CEOxford:}
We retrain SCR methods on CEOxford with their published settings (Suppl.~\cref{sec:supp:ceoxford}), evaluate them on the CEOxford test labels and report the results in \cref{tab:ceoxford}.
Every method improves substantially, by 20--51\% in position, and DuoLoc remains the most accurate in both position and orientation.
Part of this gain comes from more consistent test labels rather than better models. Since the two label sets also differ systematically, by about 2\,m in height and 2$^\circ$ in roll and pitch, a model can only be compared fairly on the labels it was trained on (Suppl.~\cref{sec:supp:crossscoring}).

\section{Conclusion}
\label{sec:conclusion}
We presented DuoLoc, a single-scan SCR network built only from dense 2D convolutions, which fuses a multi-planar BEV and a full 360$^\circ$ range image at every point.
It is the most accurate method on QEOxford and competitive on NCLT, with 4$\times$ fewer parameters than LEADER.
We showed that the QEOxford labels are inconsistent across days and proposed MSCE, whose CEOxford labels are an order of magnitude more consistent.
Future work can incorporate dynamic object removal and level each scan to the ground plane to handle tilting platforms.

\clearpage
\maketitlesupplementary

This supplementary material gives the details of the method that the main paper leaves out, further results and ablations, and the training and evaluation of every method on CEOxford.

\section{Method details}
\label{sec:supp:method}

This section completes \cref{sec:method} of the main paper in the same order and with the same notation, where a point is $\mathbf{p}_i=(x_i,y_i,z_i)^{\top}$ in the sensor frame.

\subsection{Implementation details}
\label{sec:supp:impl}
We list every setting of the models in the main paper in \cref{tab:supp:hparams}.
On NCLT, whose scans contain up to 50k points, the head is evaluated on a random subset of 20{,}000 points per scan during training, while the pillar encoder always sees every point.
On Oxford the box is given in the sensor frame and on NCLT in the dataset's body frame. All training and experiments were done on a single NVIDIA RTX 5070 Ti with a Ryzen 7 9700X processor.

\begin{table}[!htb]
  \centering
  \caption{\textbf{Settings of DuoLoc} on QEOxford and NCLT.}
  \label{tab:supp:hparams}
  \footnotesize
  \resizebox{\columnwidth}{!}{%
  \begin{tabular}{lcc}
    \toprule
    Setting & QEOxford & NCLT \\
    \midrule
    \multicolumn{3}{l}{\emph{Input}} \\
    Box $x$ / $y$ (m) & $[-60,60]$ / $[-45,45]$ & $[-50,50]$ / $[-50,50]$ \\
    Box $z$ (m) & $[-3,7]$ & $[-12,2]$ \\
    Slabs $P$, grid $G$ & \multicolumn{2}{c}{15, 512} \\
    Cell size (m) & $0.23\times0.18$ & $0.20\times0.20$ \\
    Slab thickness (m) & 0.67 & 0.93 \\
    Range image $H\times W$ & \multicolumn{2}{c}{$32\times1024$} \\
    Vertical field of view & $-30^\circ$ to $12^\circ$ & $-31.5^\circ$ to $10.9^\circ$ \\
    Range limits (m) & \multicolumn{2}{c}{0.5 to 120} \\
    Scale $D$ (m) & \multicolumn{2}{c}{100} \\
    \midrule
    \multicolumn{3}{l}{\emph{Network}} \\
    Pillar MLP $\phi$ & \multicolumn{2}{c}{32, $C=16$ channels} \\
    U-Net encoder & \multicolumn{2}{c}{64, 128, 256, 512 channels} \\
    Range image $\mathbf{V}_f$ / $\mathbf{V}_c$ & \multicolumn{2}{c}{64 / 128 channels} \\
    Fourier frequencies $L$ & \multicolumn{2}{c}{6} \\
    Head $g$ & \multicolumn{2}{c}{2 hidden layers of 128} \\
    Output scale $s$ (m) & \multicolumn{2}{c}{100} \\
    Parameters & \multicolumn{2}{c}{16.5\,M} \\
    \midrule
    \multicolumn{3}{l}{\emph{Training}} \\
    Loss & \multicolumn{2}{c}{L1} \\
    Optimizer & \multicolumn{2}{c}{AdamW~\cite{loshchilov2017decoupled}, weight decay $10^{-6}$} \\
    Learning rate & \multicolumn{2}{c}{$10^{-3}$} \\
    Schedule & \multicolumn{2}{c}{$\times0.75$ / 10 epochs to 60, then $\times0.8$ / epoch} \\
    Epochs, batch size & \multicolumn{2}{c}{80, 8} \\
    Gradient clipping & \multicolumn{2}{c}{10} \\
    Precision & \multicolumn{2}{c}{fp16; range-image encoder, output layer fp32} \\
    Head points per scan & all & 20{,}000 \\
    \midrule
    \multicolumn{3}{l}{\emph{Augmentation (probability)}} \\
    Rotation about $z$ & $\pm30^\circ$ (0.8) & $\pm180^\circ$ (0.8) \\
    Translation $x$ / $y$ & \multicolumn{2}{c}{$\pm2$\,m (0.5) / $\pm3$\,m (0.7)} \\
    Removed sector & \multicolumn{2}{c}{$20^\circ$ to $90^\circ$ (0.3)} \\
    Point dropout & \multicolumn{2}{c}{up to 30\% (0.3)} \\
    \midrule
    \multicolumn{3}{l}{\emph{RANSAC}~\cite{Fischler1981RandomSC}} \\
    Correspondences $M$ & \multicolumn{2}{c}{4000, range-balanced} \\
    Inlier threshold $\tau$ (m) & \multicolumn{2}{c}{2} \\
    Hypotheses & \multicolumn{2}{c}{300 to 10\,000, confidence 0.95} \\
    \bottomrule
  \end{tabular}}
\end{table}

\subsection{Multi-planar BEV with learned cells}
\label{sec:supp:method:bev}
The box is $[x_{\min},x_{\max}]\times[y_{\min},y_{\max}]\times[z_{\min},z_{\max}]$ in the sensor frame, and its $P$ slabs have a thickness of $\Delta z=(z_{\max}-z_{\min})/P$.
A point inside the box falls into slab $k_i$ (counted from the top) and grid cell $(u_i,v_i)=(\lfloor\tilde{u}_i\rfloor,\lfloor\tilde{v}_i\rfloor)$, with the continuous grid position $(\tilde{u}_i,\tilde{v}_i)$ that the head samples at:
\begin{equation}
  \begin{aligned}
  k_i &= \Big\lfloor \frac{z_{\max}-z_i}{\Delta z} \Big\rfloor, \\
  \tilde{u}_i &= (G-1)\,\frac{x_i-x_{\min}}{x_{\max}-x_{\min}}, \quad
  \tilde{v}_i = (G-1)\,\frac{y_i-y_{\min}}{y_{\max}-y_{\min}}.
  \end{aligned}
  \label{eq:supp:cell}
\end{equation}

\begin{figure*}[t]
  \centering
  \includegraphics[width=\textwidth]{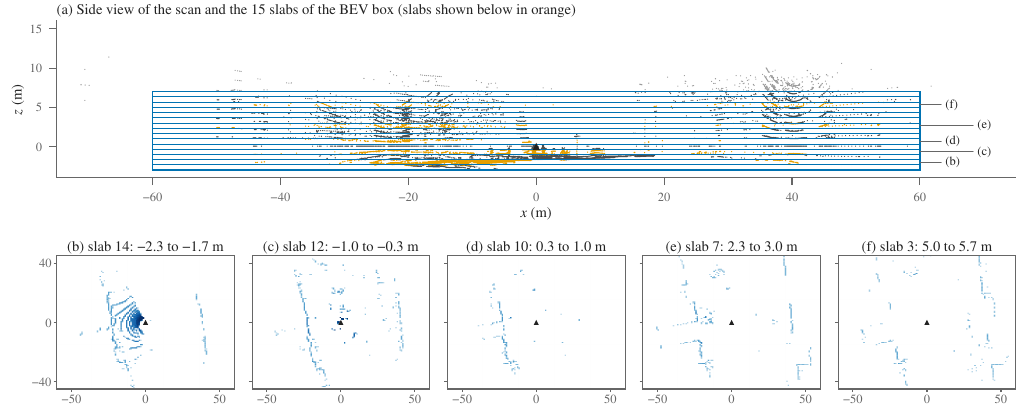}
  \caption{\textbf{Multi-planar BEV of one QEOxford scan.} (a) Side view with the 15 slabs. (b)--(f) Points per cell of five slabs, seen from above.}
  \label{fig:supp:mpbev}
\end{figure*}

Every point carries a 12-dimensional descriptor $\mathbf{f}_i$, which consists of its offset from its cell's corner in $x$ and $y$ (2 entries), its offset from the centre of its slab and its height above the bottom of its slab (2), its position in the sensor frame (3) and its normalized position inside the box (3), its range (1) and its intensity (1).
Positions and ranges are divided by $D=100$\,m so that all entries are of order one.
Inside the pillar network~\cite{lang2019pointpillars}, two terms that depend on the other points of the cell are appended:
\begin{equation}
  \tilde{\mathbf{f}}_i = \big[\,\mathbf{f}_i,\ \mathbf{p}_i-\boldsymbol{\mu}_{k_i u_i v_i},\ \log(1+n_{k_i u_i v_i})\,\big]\in\mathbb{R}^{16},
\end{equation}
where $\boldsymbol{\mu}_{kuv}$ and $n_{kuv}$ are the mean and the number of the points in cell $(k,u,v)$.
The shared MLP $\phi$ consists of two linear layers with 32 and $C=16$ channels, each followed by batch normalization and a LeakyReLU, and its outputs are max-pooled per cell~\cite{qi2017pointnet}, with empty cells set to zero.
We show the slabs of one scan of QEOxford~\cite{RadarRobotCarDatasetArXiv,10204339} session 15-13-06-37 in \cref{fig:supp:mpbev}. The side view (a) shows the BEV box cut into $P=15$ slabs of 0.67\,m, with the points of the five slabs shown below in orange, the points outside the box in light grey and the sensor as a triangle. Panels (b)--(f) show the number of points per cell in these five slabs from above, summed over $4\times4$ cells of the $512\times512$ grid for visibility, where darker is more points. Each slab keeps a different layer of the scene, from the road surface (b) to the upper storeys of buildings and tree crowns (f), which a single BEV would merge into one image.

\subsection{BEV U-Net}
\label{sec:supp:method:unet}
The encoder of the U-Net that turns $\mathbf{B}$ into the feature pyramid starts with a $3\times3$ stride-2 convolution and a stride-2 max pooling, followed by four stages of two residual blocks~\cite{he2016deep} with 64, 128, 256 and 512 channels at strides 4, 8, 16 and 32.
Each stage ends with a CBAM block~\cite{woo2018cbam}.
The decoder upsamples with stride-2 transposed convolutions, concatenates the encoder feature map of the same stride where one exists (strides 16, 8 and 4), fuses the two with a $3\times3$ convolution, and stops at stride 2.
The head reads $\mathbf{F}_{32}$ with 512 channels, $\mathbf{F}_{8}$ with 128 channels and $\mathbf{F}_{2}$ with 32 channels.

\subsection{Range image}
\label{sec:supp:method:rv}
With point coordinates taken relative to the LiDAR's optical centre, the normalized azimuth and elevation of a point are
\begin{equation}
  \begin{aligned}
  a_i &= \frac{\operatorname{atan2}(y_i,x_i)+\pi}{2\pi},\\
  e_i &= \frac{\theta_{\mathrm{up}}-\arctan\!\big(z_i/\sqrt{x_i^2+y_i^2}\big)}{\theta_{\mathrm{up}}-\theta_{\mathrm{down}}},
  \end{aligned}
  \label{eq:supp:rv}
\end{equation}
where $[\theta_{\mathrm{down}},\theta_{\mathrm{up}}]$ is the vertical field of view of the sensor and $e_i$ is clipped to $[0,1]$.
The point falls into pixel $(\lfloor e_i H\rfloor,\lfloor a_i W\rfloor)$, and each pixel stores the range, the 3D position, the intensity and a validity flag of the nearest return that falls into it~\cite{8967762}.
The range-image encoder consists of $3\times3$ convolution blocks that downsample the image to $H\times\tfrac{W}{2}$, $\tfrac{H}{2}\times\tfrac{W}{4}$ and $\tfrac{H}{4}\times\tfrac{W}{8}$, and a top-down pathway with lateral connections fuses the coarse levels back into the fine one.
Every convolution pads the azimuth axis circularly.
The fine map $\mathbf{V}_{f}$ has 64 channels at $H\times\tfrac{W}{2}$, and the coarse map $\mathbf{V}_{c}$ has 128 channels at $\tfrac{H}{4}\times\tfrac{W}{8}$.

\subsection{Point-wise coordinate head}
\label{sec:supp:method:head}
The Fourier encoding~\cite{mildenhall2021nerf} of the scaled point position $\mathbf{q}_i=\mathbf{p}_i/D$ is
\begin{equation}
  \gamma(\mathbf{q}_i) = \big[\,\mathbf{q}_i,\ \sin(2^{\nu}\pi\mathbf{q}_i),\ \cos(2^{\nu}\pi\mathbf{q}_i)\,\big]_{\nu=0}^{L-1},
\end{equation}
applied to each coordinate, which gives $3+6L=39$ entries for $L=6$.
Each hidden layer of the MLP $g$ is followed by layer normalization and a LeakyReLU.
We vary the output scale $s$ and the number of frequencies $L$ in \cref{sec:supp:head}.

\subsection{Training}
\label{sec:supp:method:training}
The targets $\mathbf{w}_i=\mathbf{R}\mathbf{p}_i+\mathbf{t}$ are computed in double precision from the label pose of the scan.
The augmentation applies a random horizontal translation $\mathbf{t}_a$ followed by a random rotation $\mathbf{R}_a$ about the vertical axis to the points, and updates the label pose to $(\mathbf{R}',\mathbf{t}')$:
\begin{equation}
  \mathbf{p}_i' = \mathbf{R}_a(\mathbf{p}_i+\mathbf{t}_a), \qquad
  \mathbf{R}' = \mathbf{R}\mathbf{R}_a^{\top}, \qquad
  \mathbf{t}' = \mathbf{t}-\mathbf{R}\mathbf{t}_a,
\end{equation}
so that $\mathbf{R}'\mathbf{p}_i'+\mathbf{t}'=\mathbf{R}\mathbf{p}_i+\mathbf{t}=\mathbf{w}_i$ and the targets are unchanged.
The rotation range is small on Oxford, where the vehicle drives the route in the same direction every time, and covers all headings on NCLT, where the robot traverses the campus in all directions.
To make the network robust to occlusion and to sparser scans, two further augmentations remove an azimuth sector of the scan or drop a random fraction of its points.
Removing points does not change the targets of the remaining ones, since each target is the point's own world coordinate, and a scan that would keep fewer than 30\% of its points is left unchanged.
We list the ranges and probabilities of all augmentations in \cref{tab:supp:hparams} and ablate the translation in \cref{sec:supp:head}.

\subsection{Pose estimation}
\label{sec:supp:method:pose}
Most points of a scan lie close to the sensor (about two thirds within 10\,m on Oxford), mostly on the ground, while distant structure constrains the orientation better.
By default, the $M$ correspondences are therefore drawn evenly over seven horizontal range bands, with edges at 5, 10, 15, 20, 30 and 50\,m, so that every band contributes the same number of points (or all of its points, if it has fewer).
This choice matters little (\cref{sec:supp:ransac}).
Each hypothesis is the rigid transform fitted to three random correspondences by SVD~\cite{4767965}, and its inlier set is $\mathcal{I}=\{i : \lVert\mathbf{R}\mathbf{p}_i+\mathbf{t}-\hat{\mathbf{w}}_i\rVert<\tau\}$.
Sampling stops adaptively~\cite{Fischler1981RandomSC} after $\log(1-\eta)/\log(1-\omega^3)$ hypotheses, where $\omega$ is the inlier ratio of the best hypothesis so far and $\eta=0.95$ the confidence, within the limits of \cref{tab:supp:hparams}.
The final pose is the least-squares fit to the inliers $\mathcal{I}^{\star}$ of the best hypothesis, again solved in closed form by SVD:
\begin{equation}
  (\hat{\mathbf{R}},\hat{\mathbf{t}}) \;=\; \operatorname*{arg\,min}_{\mathbf{R}\in SO(3),\,\mathbf{t}\in\mathbb{R}^3}\ \sum_{i\in\mathcal{I}^{\star}} \big\lVert \mathbf{R}\mathbf{p}_i+\mathbf{t}-\hat{\mathbf{w}}_i \big\rVert_2^2 .
\end{equation}

\subsection{Multi-session consistency enhancement}
\label{sec:supp:method:msce}
All label poses are converted to double precision and expressed relative to a common origin before the keyframes are placed.
For keyframes $j$ and $l$ with estimated poses $\mathbf{X}_j=(\mathbf{R}_j,\mathbf{t}_j)$ and $\mathbf{X}_l=(\mathbf{R}_l,\mathbf{t}_l)$ and a measured relative pose $\mathbf{Z}_{jl}=(\mathbf{R}^{z}_{jl},\mathbf{t}^{z}_{jl})$, the residual of a factor is
\begin{equation}
  \mathbf{r}_{jl}=\begin{bmatrix}\operatorname{Log}\big(\mathbf{R}^{z\top}_{jl}\mathbf{R}_j^{\top}\mathbf{R}_l\big)\\[2pt]
  \mathbf{R}^{z\top}_{jl}\big(\mathbf{R}_j^{\top}(\mathbf{t}_l-\mathbf{t}_j)-\mathbf{t}^{z}_{jl}\big)\end{bmatrix}\in\mathbb{R}^6,
  \label{eq:supp:factor}
\end{equation}
where $\operatorname{Log}$ maps a rotation to its rotation vector, so that the residual is zero for $\mathbf{X}_j^{-1}\mathbf{X}_l=\mathbf{Z}_{jl}$.
The prior residual of keyframe $j$ with original label pose $\bar{\mathbf{T}}_j=(\bar{\mathbf{R}}_j,\bar{\mathbf{t}}_j)$ is $\mathbf{r}^{0}_{j}=\big[\operatorname{Log}(\mathbf{R}_j\bar{\mathbf{R}}_j^{\top});\ \mathbf{t}_j-\bar{\mathbf{t}}_j\big]$.

\begin{figure}[t]
  \centering
  \includegraphics[width=\columnwidth]{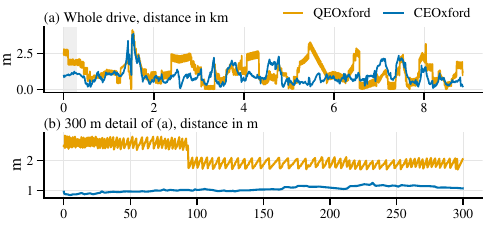}
  \caption{\textbf{Horizontal correction of the GPS/INS positions} by QEOxford and CEOxford along test session 15-13-06-37.}
  \label{fig:supp:label_corr}
\end{figure}

Odometry factors take $\mathbf{Z}_{jl}$ from KISS-ICP~\cite{vizzo2023kiss} run over all scans of the session.
Their standard deviations grow with the distance $\delta_{jl}$ between the two keyframes, as $0.02\,\text{m}+0.01\,\delta_{jl}$ in translation and $0.05^\circ+0.02^\circ\,\delta_{jl}/\text{m}$ in rotation, which defines $\boldsymbol{\Sigma}_{jl}$.
Registration factors pair each keyframe with the nearest keyframe of every other session within 6\,m, and with the keyframes of its own session within 6\,m that were recorded at least 60\,s apart (revisits).
They estimate $\mathbf{Z}_{jl}$ by coarse-to-fine point-to-plane ICP~\cite{CHEN1992145} between the two scans, starting from the relative pose given by the labels.
A pair is kept if the ICP fitness exceeds 0.5 and its RMSE is below 0.35\,m, and $\boldsymbol{\Sigma}_{\mathrm{reg}}$ has standard deviations of 0.10\,m and $0.2^\circ$.
The prior $\boldsymbol{\Sigma}_{0}$ has standard deviations of 1.5\,m horizontally, 3\,m vertically and $2^\circ$.
The Cauchy loss is $\rho(\xi)=\kappa^2\log(1+\xi/\kappa^2)$ with $\kappa=2$, applied to the squared Mahalanobis norm $\xi$ of a registration residual.
The Gauss--Newton steps solve sparse linear systems, and $\rho$ is handled by iteratively reweighted least squares.
We show in \cref{fig:supp:label_corr} the correction that QEOxford and CEOxford apply to the GPS/INS positions along test session 15-13-06-37. The CEOxford correction varies smoothly, and its horizontal part changes by less than 0.05\,m between consecutive scans for 99\% of the scans, whereas that of QEOxford changes by up to 0.45\,m (99th percentile), because its positions are stored in single precision at UTM magnitude and its 20\,m pieces are aligned separately.

\subsection{Measuring label consistency}
\label{sec:supp:method:consistency}
\begin{figure}[t]
  \centering
  \includegraphics[width=\columnwidth]{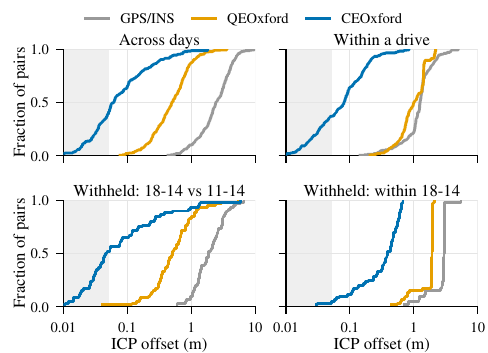}
  \caption{\textbf{Distribution of the label disagreement} behind \cref{tab:labels} of the main paper, as the fraction of pairs whose ICP offset is below a value.}
  \label{fig:supp:label_cdf}
\end{figure}

\begin{figure}[t]
  \centering
  \includegraphics[width=\columnwidth]{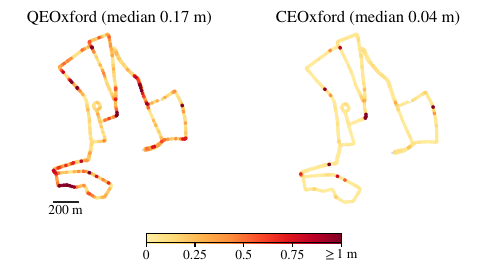}
  \caption{\textbf{Label disagreement along the route} with the QEOxford (left) and the CEOxford (right) labels. The colour scale saturates at 1\,m.}
  \label{fig:supp:label_map}
\end{figure}

We measure how well labels agree with the LiDAR at frames that are not keyframes and report the results in \cref{tab:labels} of the main paper.
For two scans of the same place, both are placed in the world with their labels and registered with ICP, and the displacement that ICP applies to one scan relative to the other is the disagreement of the two labels at that place.
We evaluate pairs across sessions (a test scan and the nearest training scan), revisits within a session, and, as the noise floor of the measurement, scans of the same session 10 frames apart.
So that consistency is also measured where the graph had no direct constraint, we withhold all factors between one test session (18-14-14-42) and one training session (11-14-02-26) and all revisit factors within that test session.
We show the distribution of the ICP offsets of every pair group in \cref{fig:supp:label_cdf}. The across-days group pools the four test sessions against the training sessions, the within-a-drive group pools the revisits of four sessions, and the two withheld groups are the pairs whose factors were left out of the graph. The grey band marks offsets below the registration noise, the median offset of scans 10 frames apart (0.05\,m).
We show in \cref{fig:supp:label_map} where along the route the labels disagree. Each of the 713 places of test session 15-13-06-37 is paired with the nearest scan of training session 14-12-05-52 and coloured by the misalignment of the two scans placed with the labels, measured as in \cref{fig:labels} of the main paper. With QEOxford the disagreement is spread over the whole route, and with CEOxford it remains at a few places.

\begin{table*}[t]
\centering
\caption{\textbf{Per-session results on QEOxford}, and of the model trained and tested on CEOxford (last row).}
\label{tab:supp:sessions_oxford}
\footnotesize
\begin{tabular}{lcccccccc}
    \toprule
    Configuration & 15-13-06-37 & 17-13-26-39 & 17-14-03-00 & 18-14-14-42 & Mean & Median & $>5$\,m & $>20$\,m \\
    \midrule
    $P{=}10$, $G{=}256$ & 0.64 / 0.81 & 0.56 / 0.73 & 0.56 / 0.78 & 0.61 / 0.87 & 0.59 / 0.80 & 0.48 & 162 & 2 \\
    $P{=}15$, $G{=}256$ & 0.64 / 0.78 & 0.57 / 0.71 & 0.56 / 0.78 & 0.59 / 0.85 & 0.59 / 0.78 & 0.48 & 106 & 1 \\
    $P{=}5$, $G{=}512$ & 0.59 / 0.81 & 0.53 / 0.72 & 0.52 / 0.77 & 0.56 / 0.87 & 0.55 / 0.79 & 0.45 & 32 & 2 \\
    $P{=}10$, $G{=}512$ & 0.59 / 0.78 & 0.53 / 0.71 & 0.52 / 0.75 & 0.57 / 0.86 & 0.55 / 0.77 & 0.44 & 5 & 1 \\
    $P{=}15$, $G{=}512$ & 0.59 / 0.81 & 0.54 / 0.74 & 0.52 / 0.77 & 0.56 / 0.85 & 0.55 / 0.79 & 0.44 & 27 & 2 \\
    \midrule
    CEOxford, $P{=}15$, $G{=}512$ & 0.26 / 0.59 & 0.28 / 0.55 & 0.25 / 0.52 & 0.27 / 0.54 & 0.27 / 0.55 & 0.19 & 82 & 2 \\
    \bottomrule
  \end{tabular}
\end{table*}

\section{Per-session results and gross failures}
\label{sec:supp:sessions}

\begin{figure}[!htb]
  \centering
  \includegraphics[width=\columnwidth]{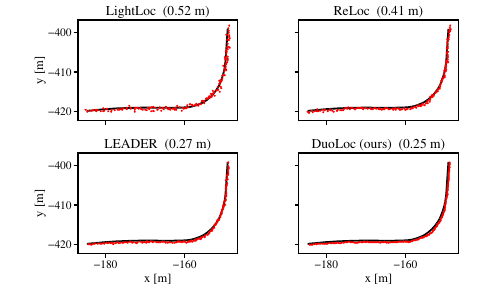}
  \caption{\textbf{Zoom on a 50\,m stretch of CEOxford session 17-14-03-00.} Ground truth in black and predictions in red, with the mean position error over the stretch in brackets.}
  \label{fig:supp:zoom}
\end{figure}

\begin{figure*}[p]
  \centering
  \small
  \setlength{\tabcolsep}{0pt}
  \renewcommand{\arraystretch}{0.6}
  \begin{tabular*}{\textwidth}{@{\extracolsep{\fill}}ccccc}
    & 15-13-06-37 & 17-13-26-39 & 17-14-03-00 & 18-14-14-42 \\
    \rotatebox{90}{\parbox{0.11\textwidth}{\centering PosePN++ \cite{YU2022108685}}} &
    \includegraphics[width=0.153\textwidth]{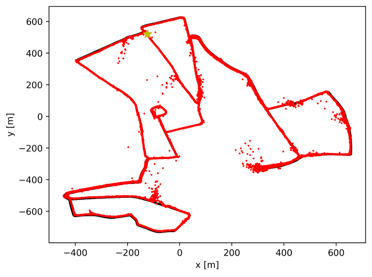} &
    \includegraphics[width=0.153\textwidth]{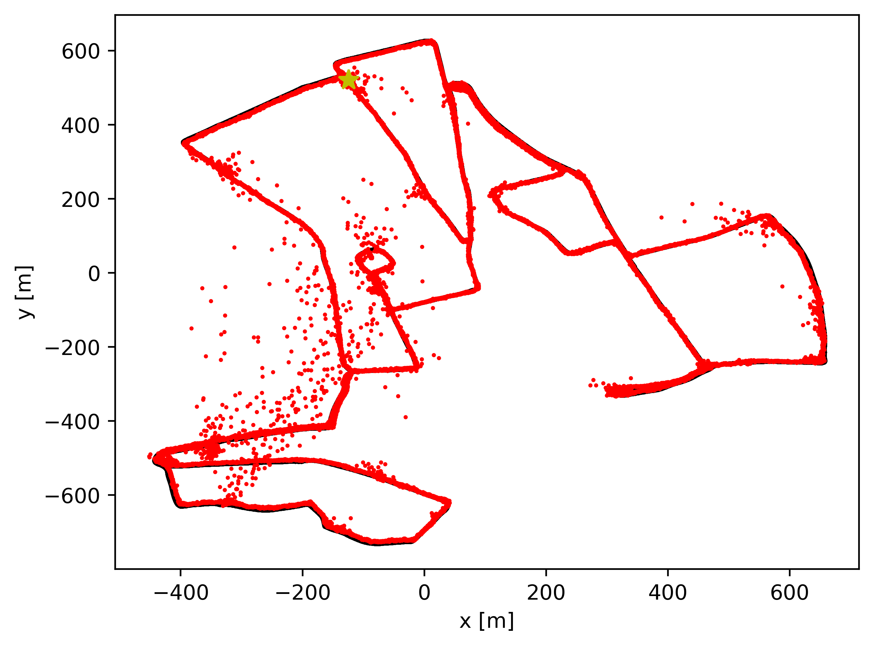} &
    \includegraphics[width=0.153\textwidth]{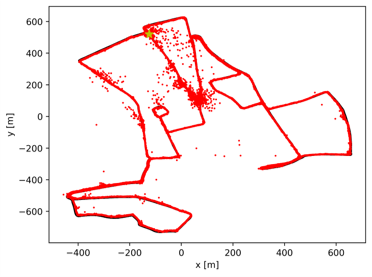} &
    \includegraphics[width=0.153\textwidth]{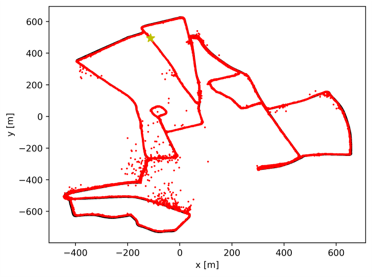} \\
    \rotatebox{90}{\parbox{0.11\textwidth}{\centering PointLoc~\cite{9617633}}} &
    \includegraphics[width=0.153\textwidth]{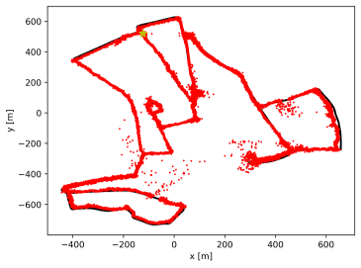} &
    \includegraphics[width=0.153\textwidth]{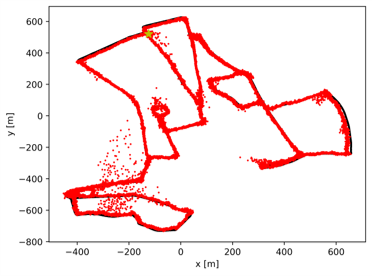} &
    \includegraphics[width=0.153\textwidth]{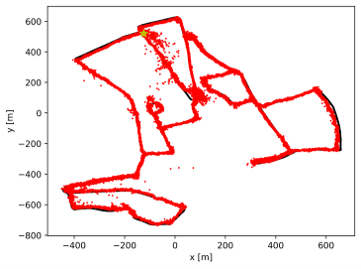} &
    \includegraphics[width=0.153\textwidth]{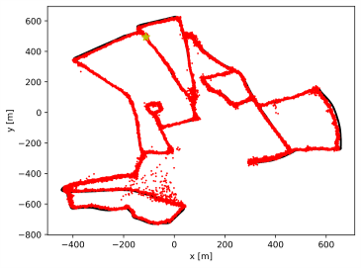} \\
    \rotatebox{90}{\parbox{0.11\textwidth}{\centering HypLiLoc~\cite{wang2023hypliloc}}} &
    \includegraphics[width=0.153\textwidth]{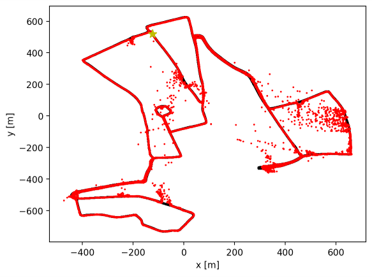} &
    \includegraphics[width=0.153\textwidth]{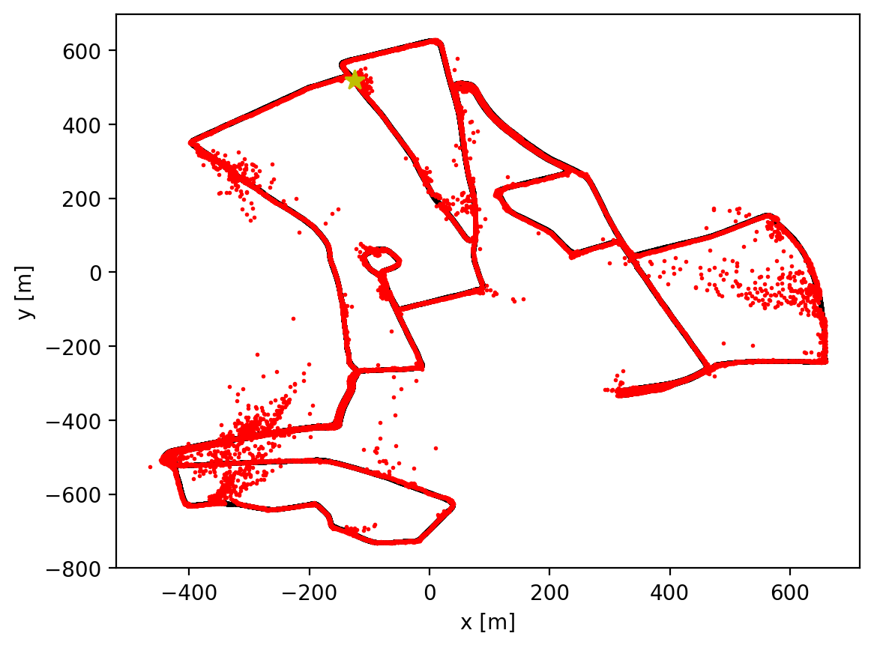} &
    \includegraphics[width=0.153\textwidth]{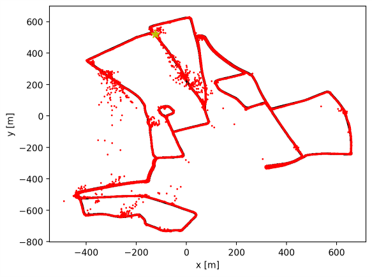} &
    \includegraphics[width=0.153\textwidth]{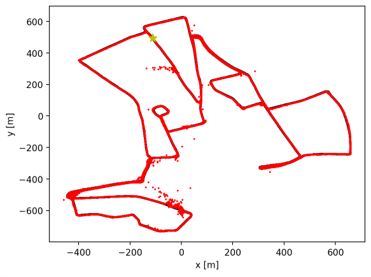} \\
    \rotatebox{90}{\parbox{0.11\textwidth}{\centering SGLoc~\cite{10204339}}} &
    \includegraphics[width=0.153\textwidth]{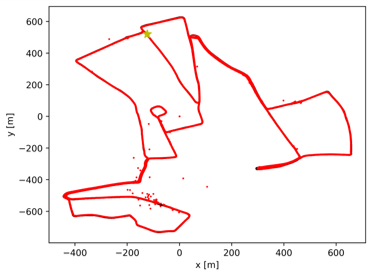} &
    \includegraphics[width=0.153\textwidth]{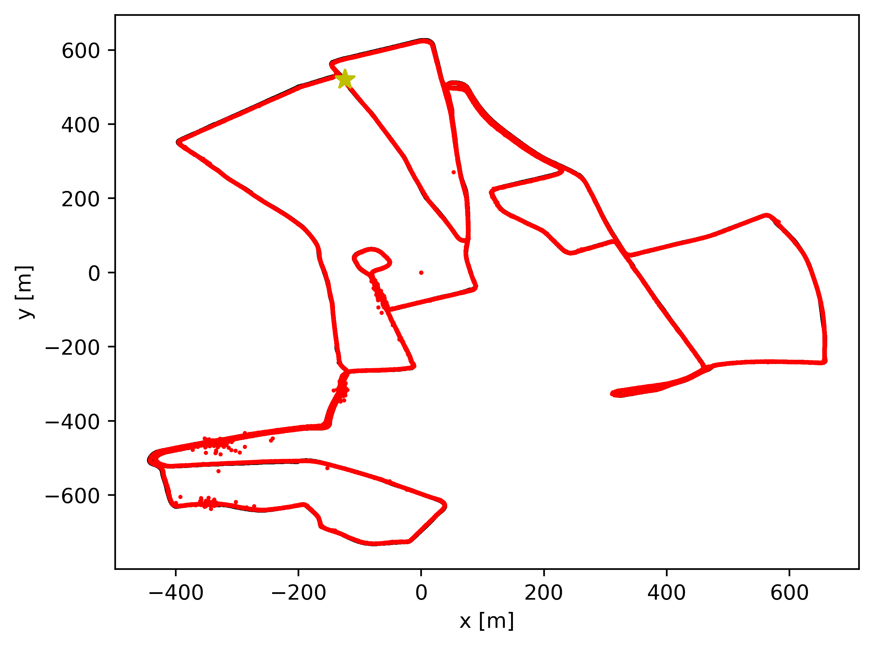} &
    \includegraphics[width=0.153\textwidth]{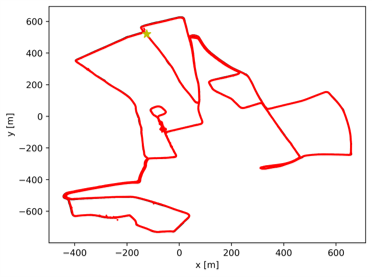} &
    \includegraphics[width=0.153\textwidth]{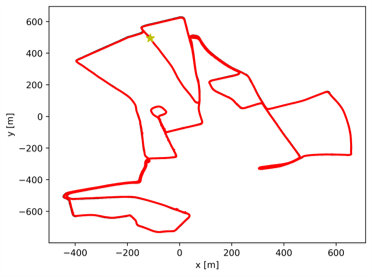} \\
    \rotatebox{90}{\parbox{0.11\textwidth}{\centering LiSA~\cite{10654844}}} &
    \includegraphics[width=0.153\textwidth]{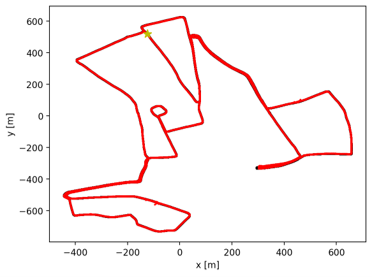} &
    \includegraphics[width=0.153\textwidth]{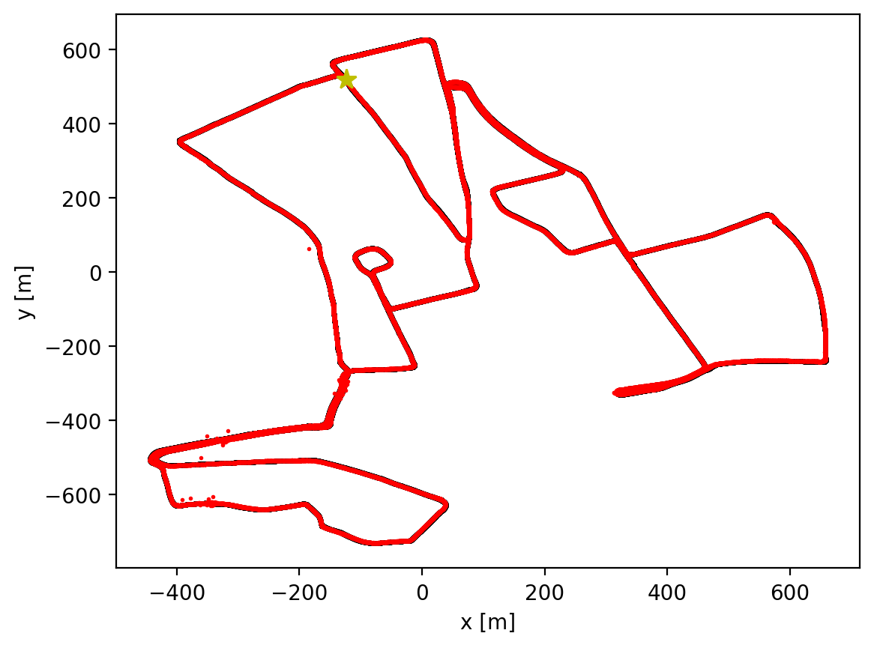} &
    \includegraphics[width=0.153\textwidth]{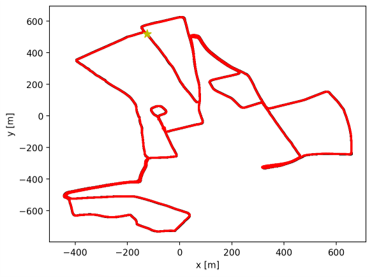} &
    \includegraphics[width=0.153\textwidth]{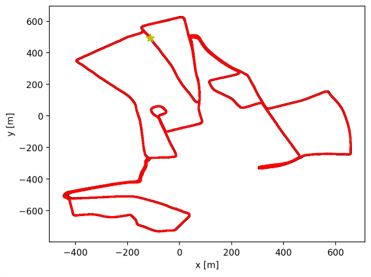} \\
    \rotatebox{90}{\parbox{0.11\textwidth}{\centering DiffLoc~\cite{10657300}}} &
    \includegraphics[width=0.153\textwidth]{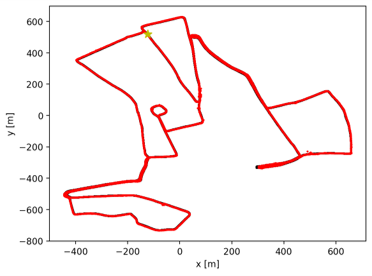} &
    \includegraphics[width=0.153\textwidth]{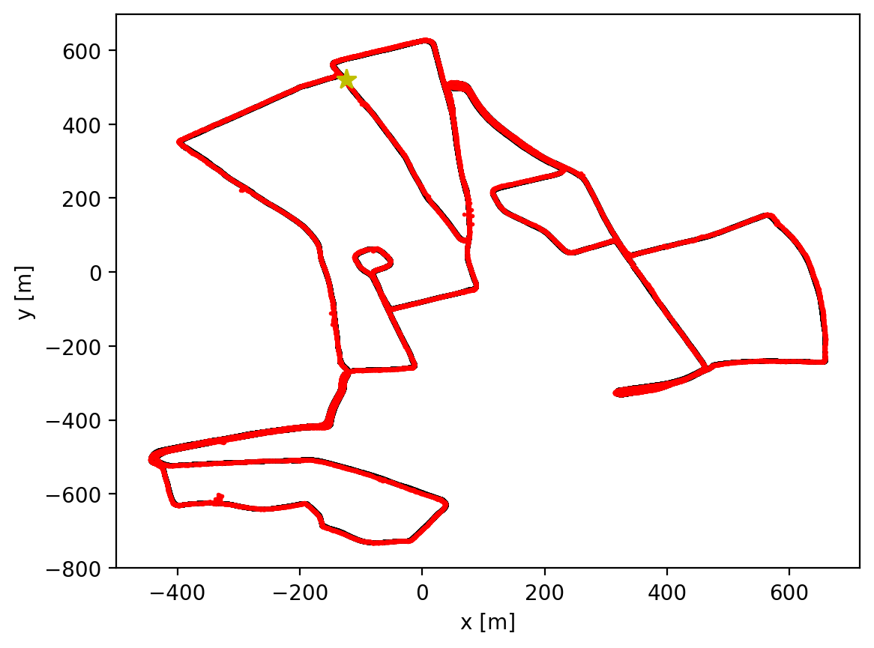} &
    \includegraphics[width=0.153\textwidth]{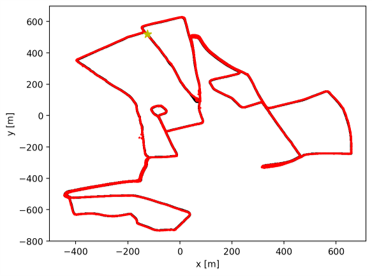} &
    \includegraphics[width=0.153\textwidth]{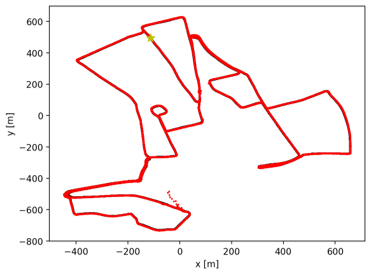} \\
    \rotatebox{90}{\parbox{0.11\textwidth}{\centering LightLoc~\cite{li2025lightloc}}} &
    \includegraphics[width=0.153\textwidth]{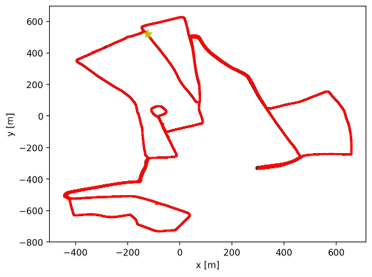} &
    \includegraphics[width=0.153\textwidth]{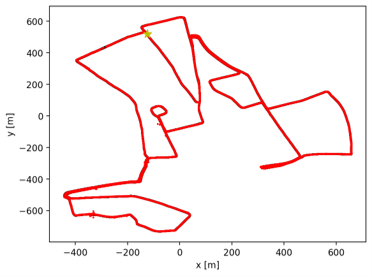} &
    \includegraphics[width=0.153\textwidth]{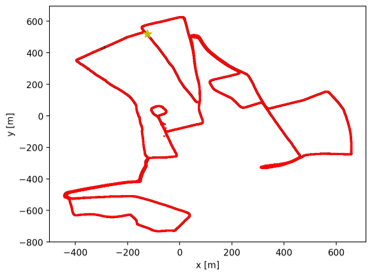} &
    \includegraphics[width=0.153\textwidth]{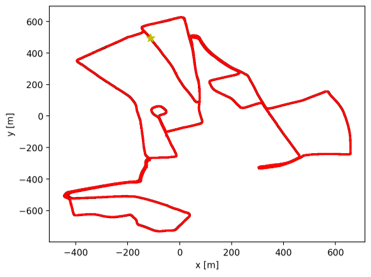} \\
    \rotatebox{90}{\parbox{0.11\textwidth}{\centering LEADER~\cite{wu2026leader}}} &
    \includegraphics[width=0.153\textwidth]{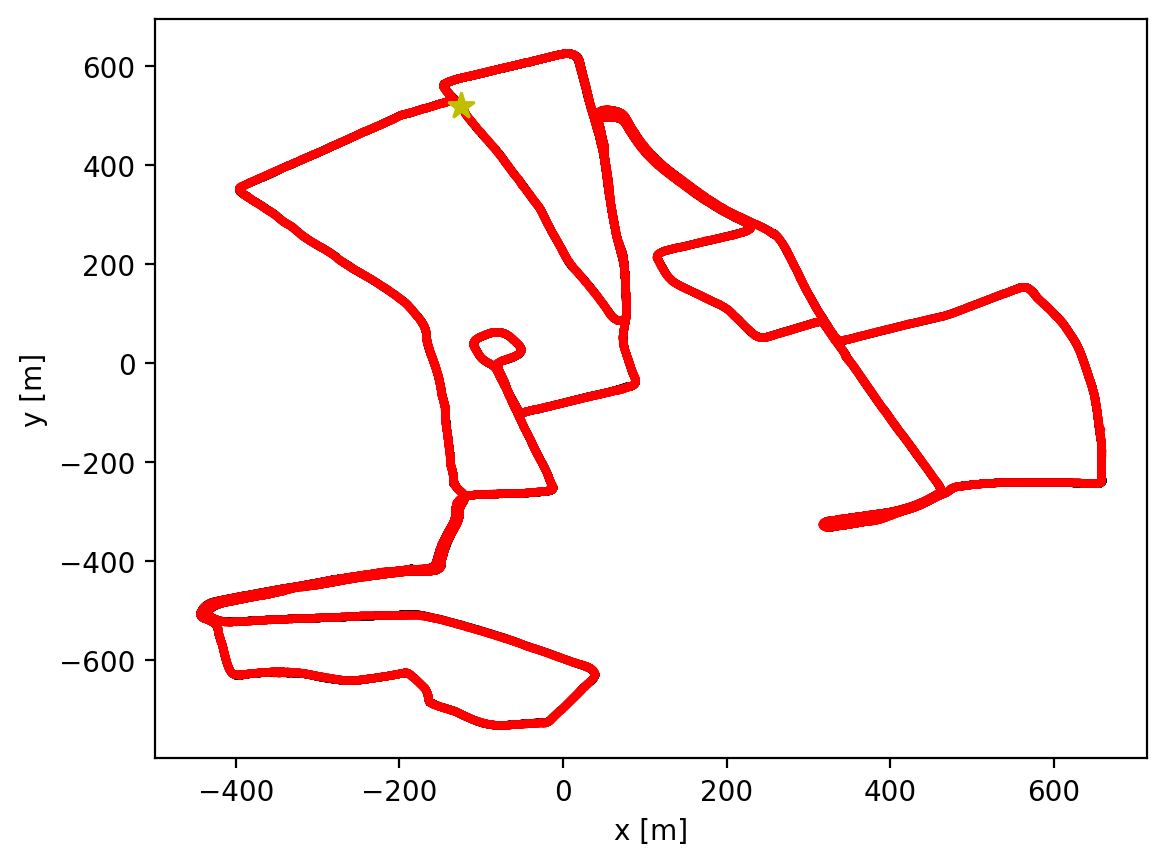} &
    \includegraphics[width=0.153\textwidth]{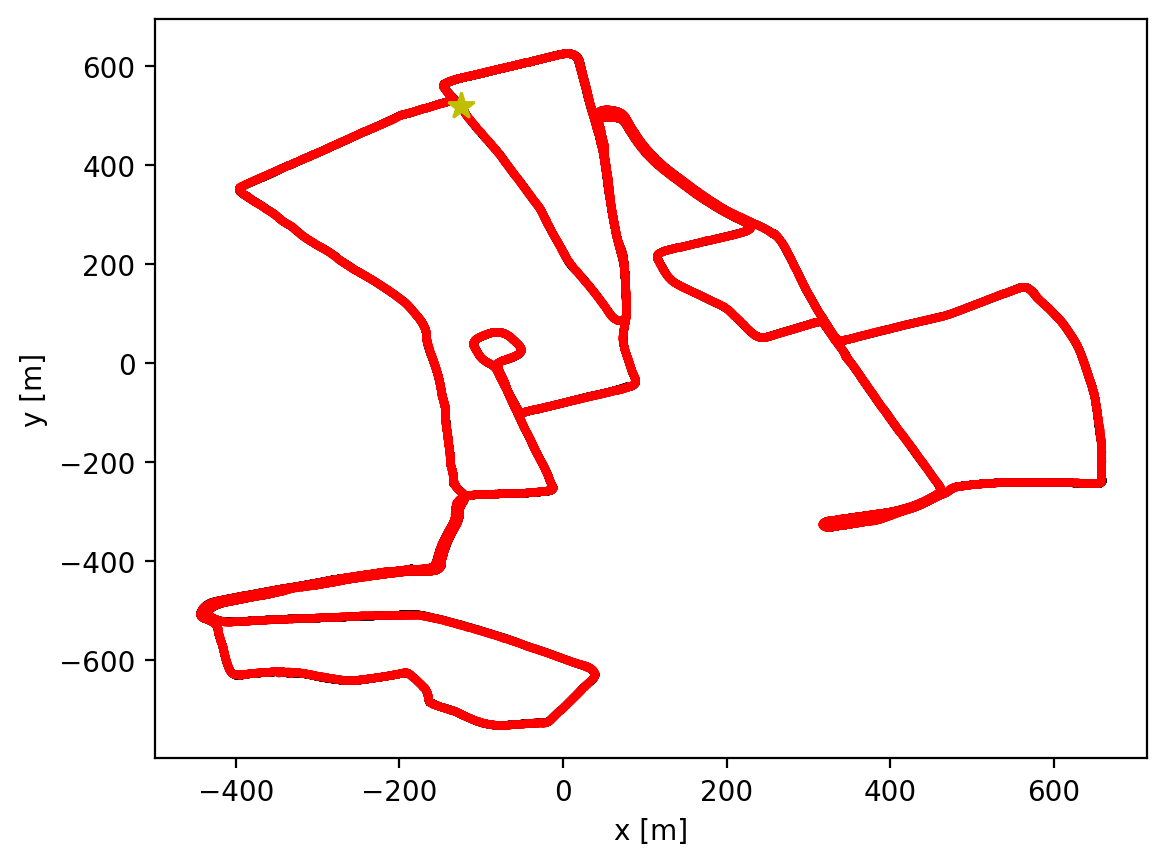} &
    \includegraphics[width=0.153\textwidth]{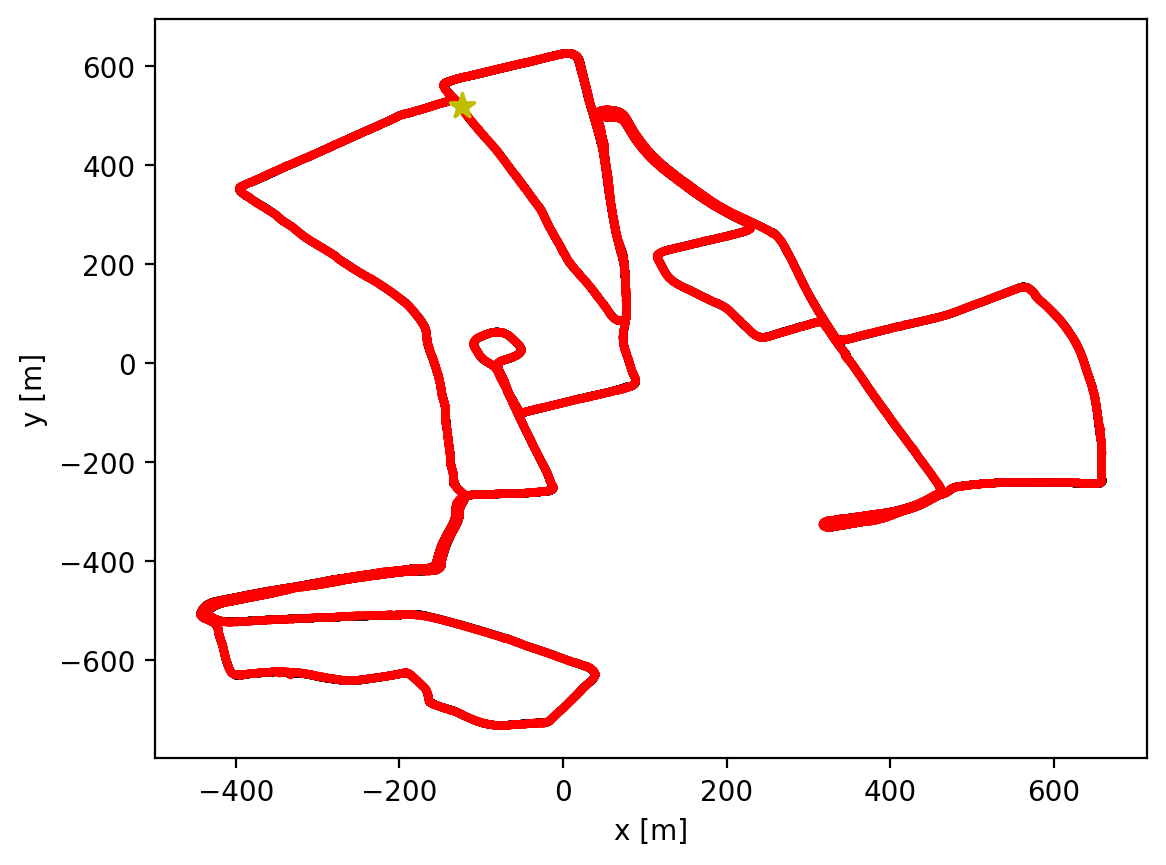} &
    \includegraphics[width=0.153\textwidth]{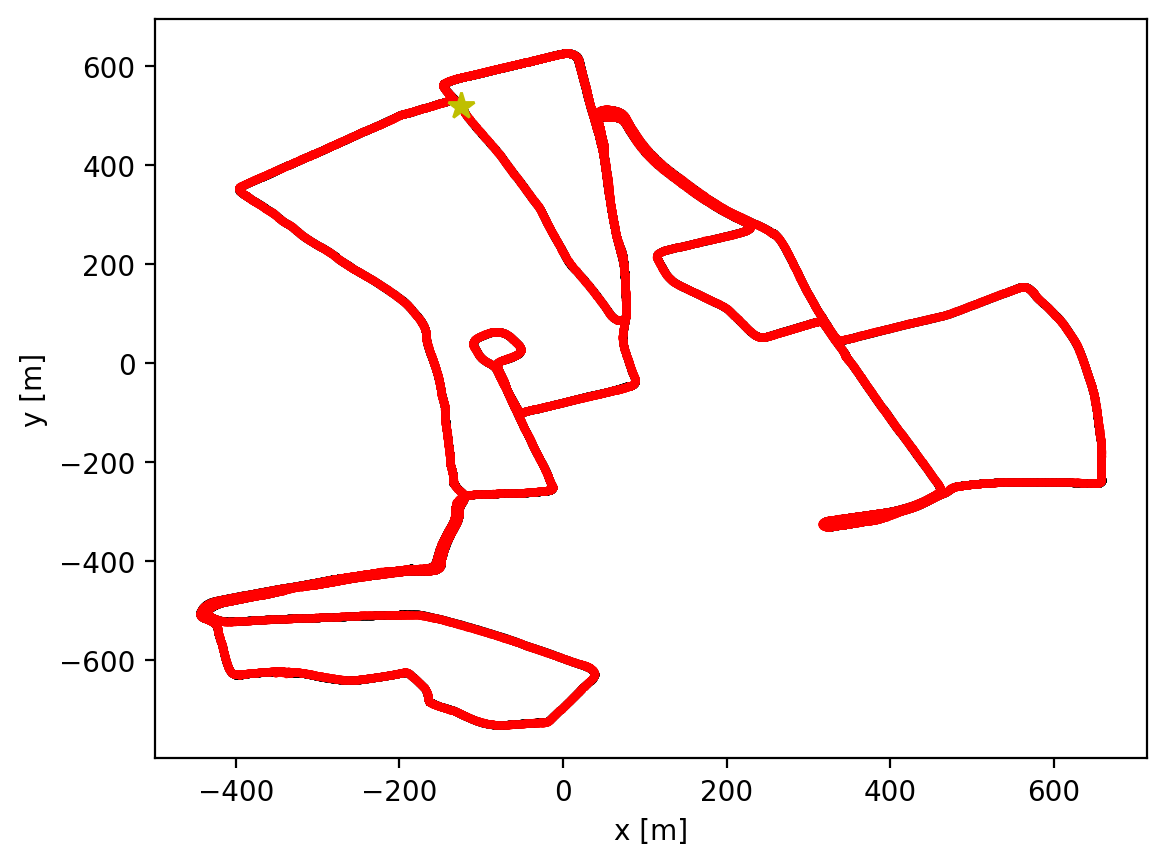} \\
    \rotatebox{90}{\parbox{0.11\textwidth}{\centering ReLoc~\cite{moon2026reloc}}} &
    \includegraphics[width=0.153\textwidth]{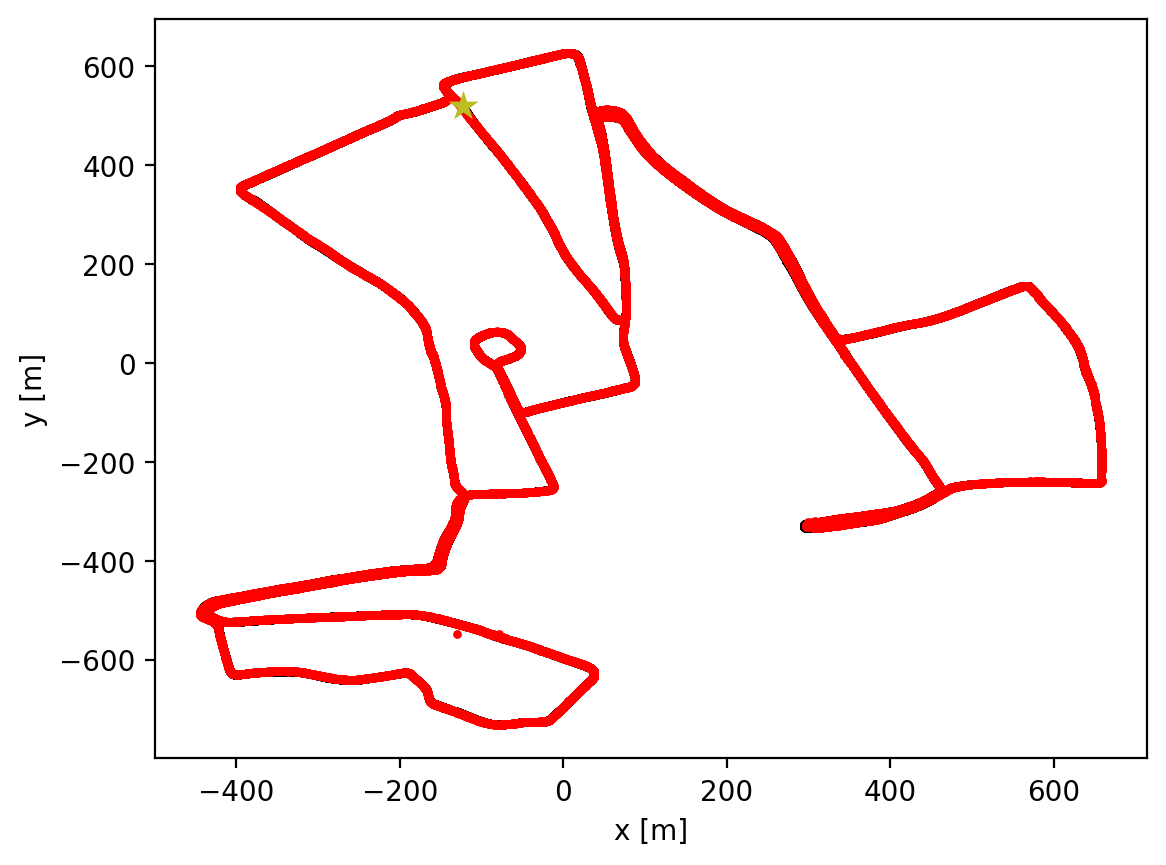} &
    \includegraphics[width=0.153\textwidth]{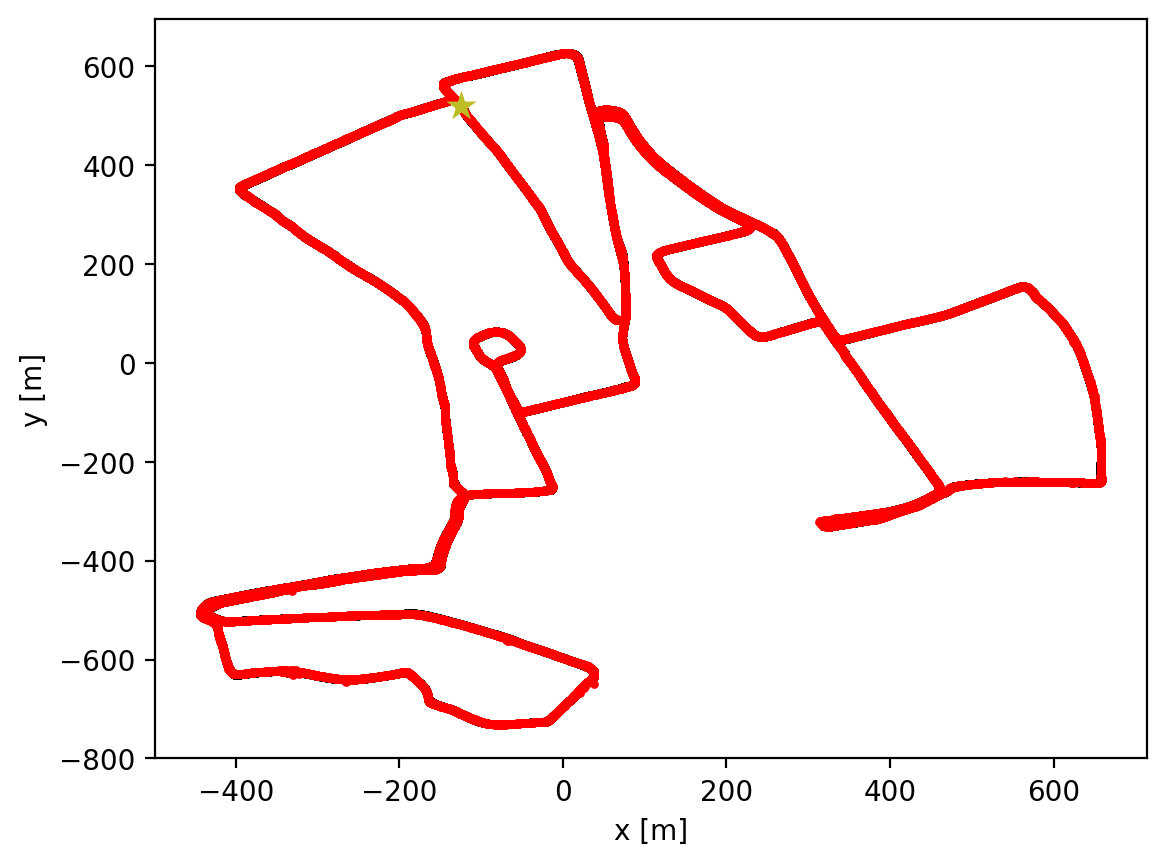} &
    \includegraphics[width=0.153\textwidth]{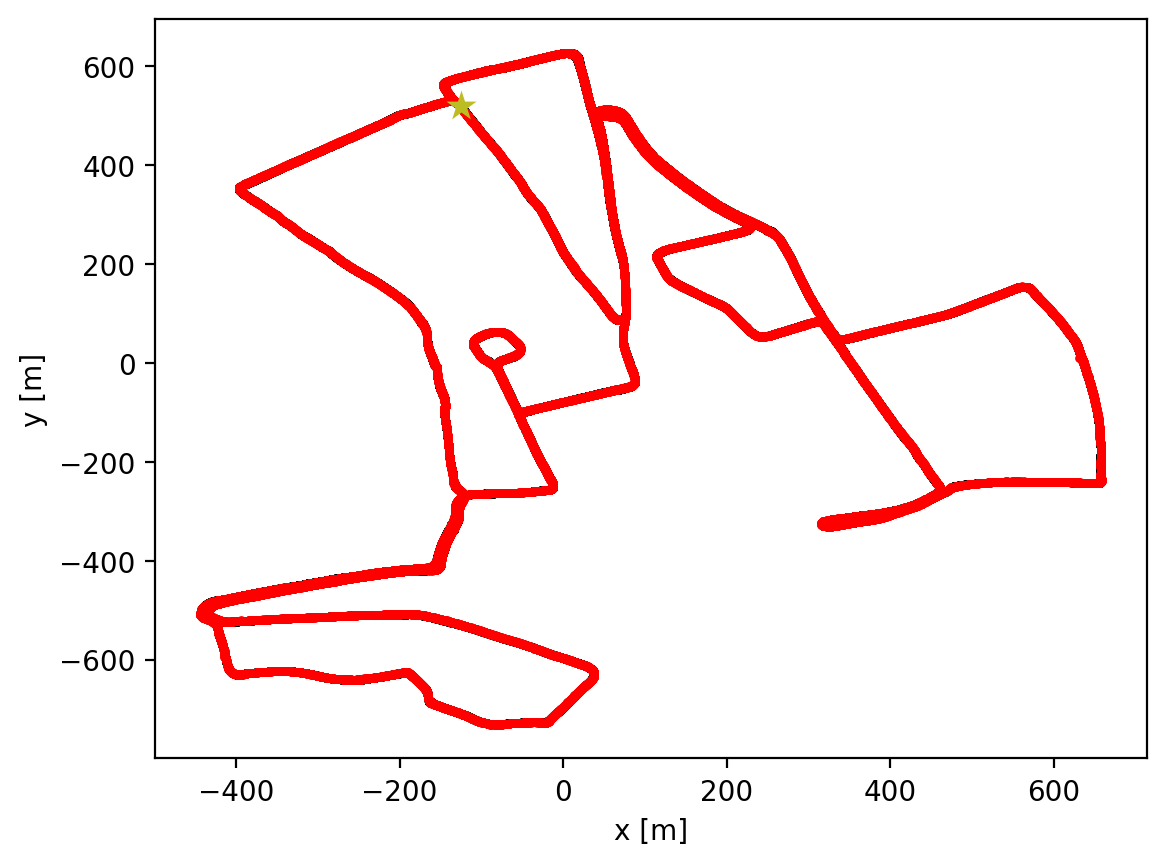} &
    \includegraphics[width=0.153\textwidth]{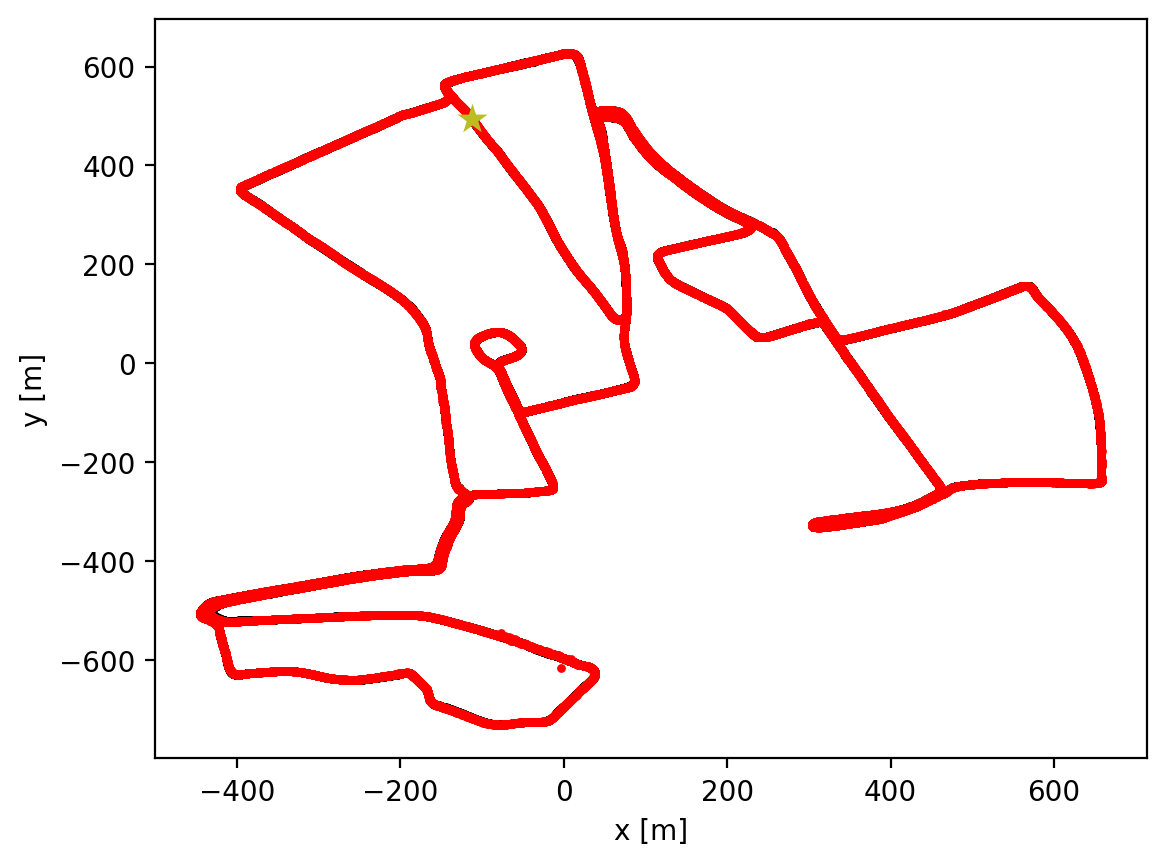} \\
    \rotatebox{90}{\parbox{0.11\textwidth}{\centering DuoLoc (ours)}} &
    \includegraphics[width=0.153\textwidth]{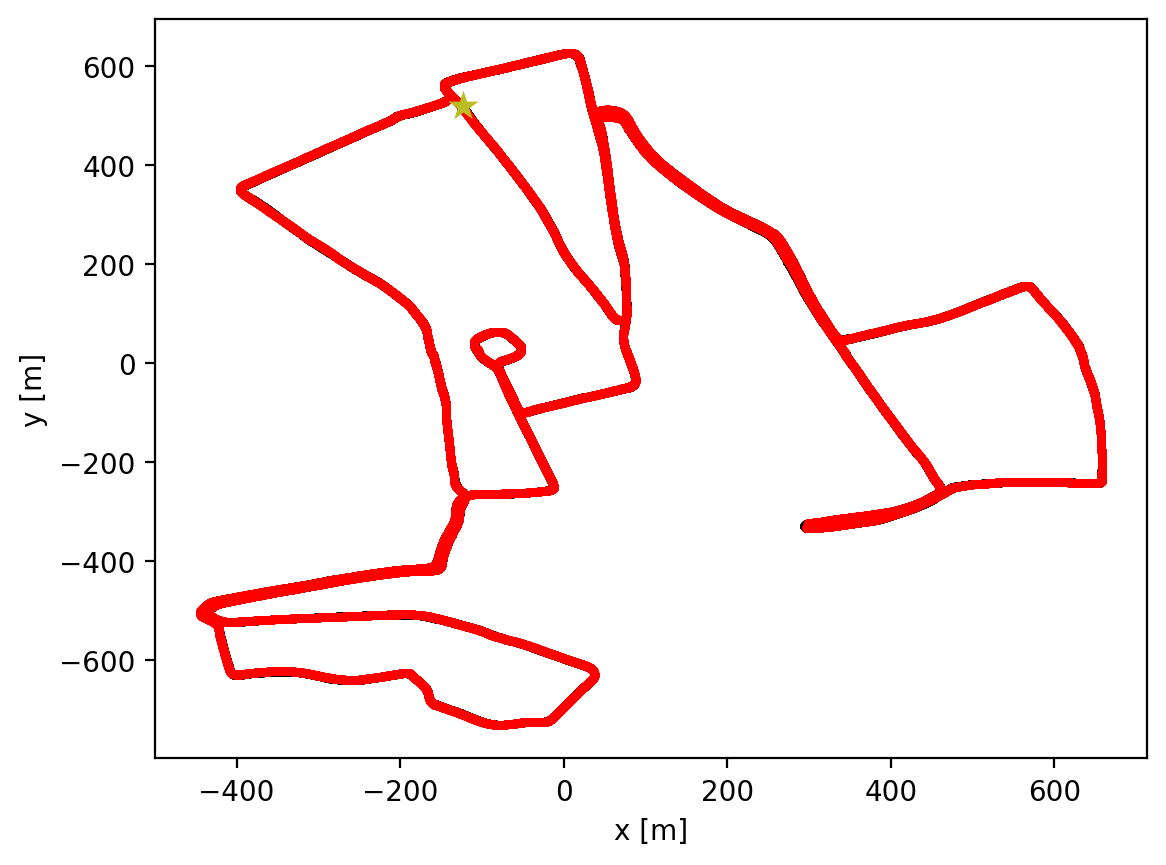} &
    \includegraphics[width=0.153\textwidth]{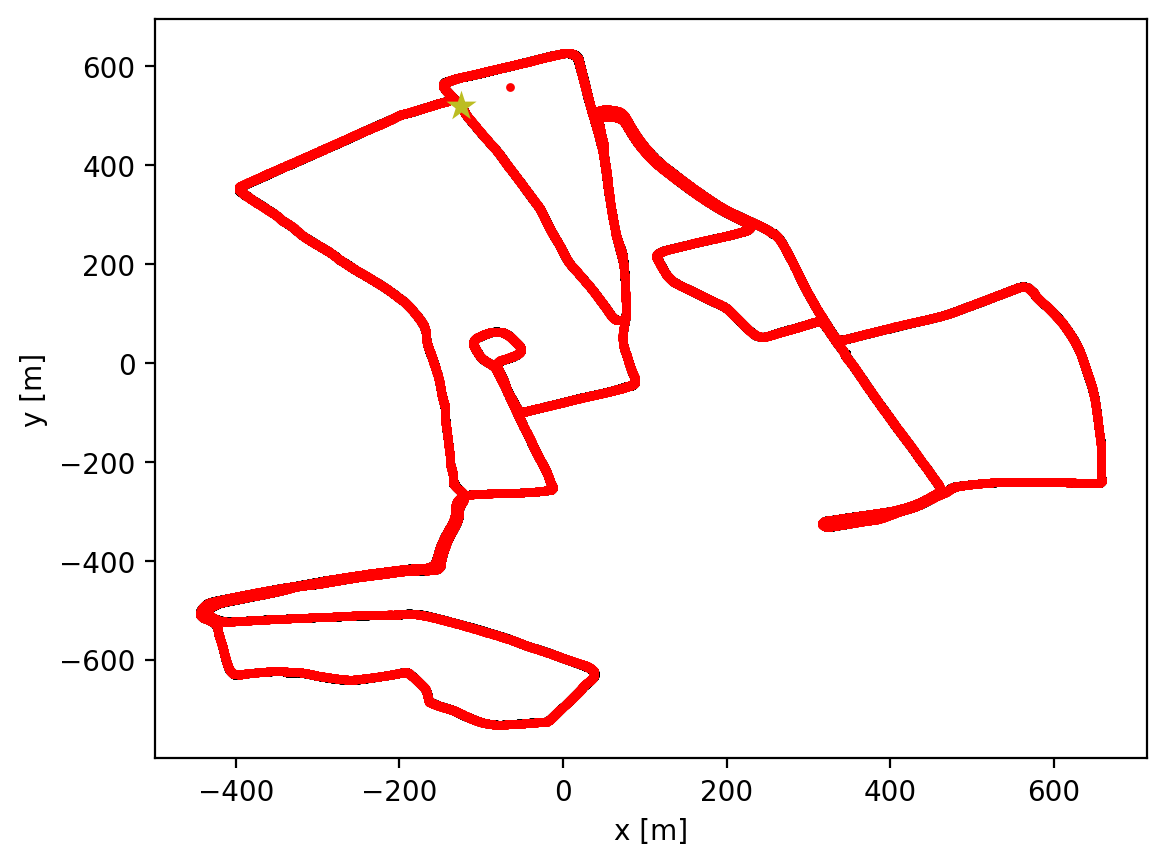} &
    \includegraphics[width=0.153\textwidth]{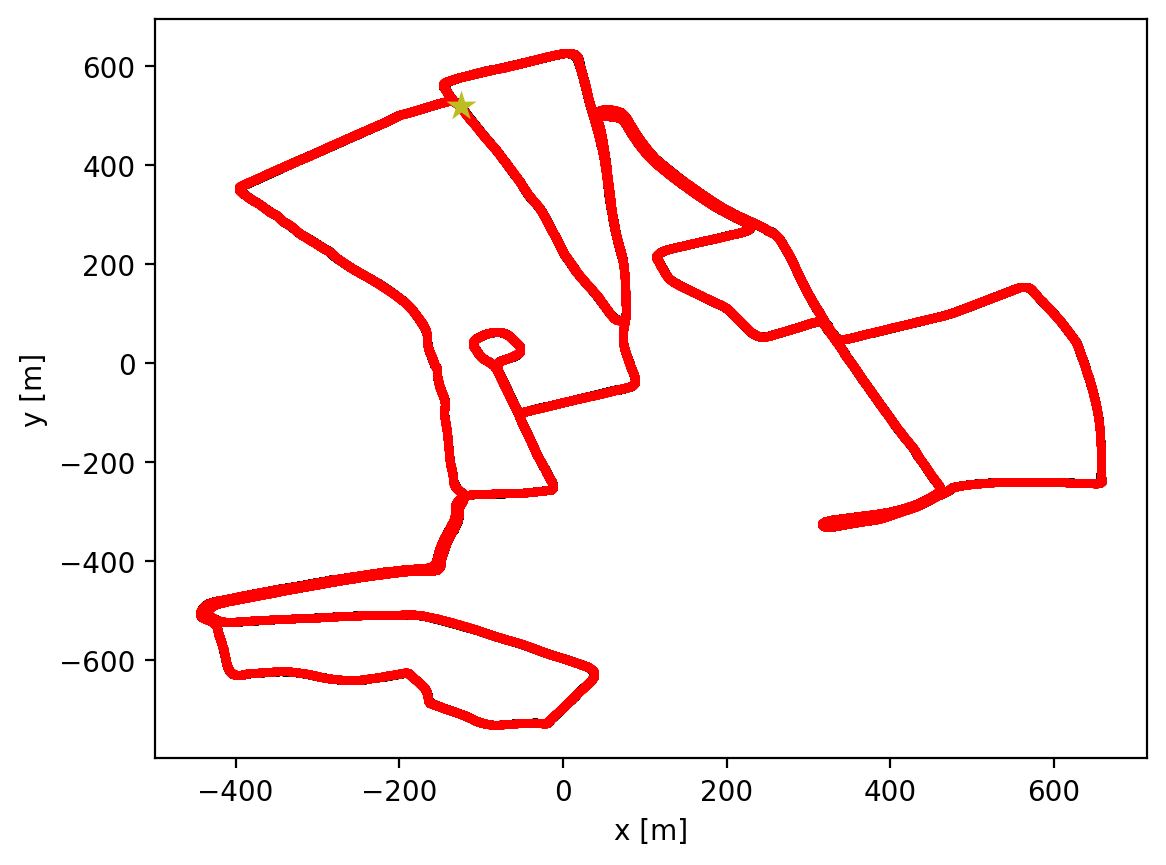} &
    \includegraphics[width=0.153\textwidth]{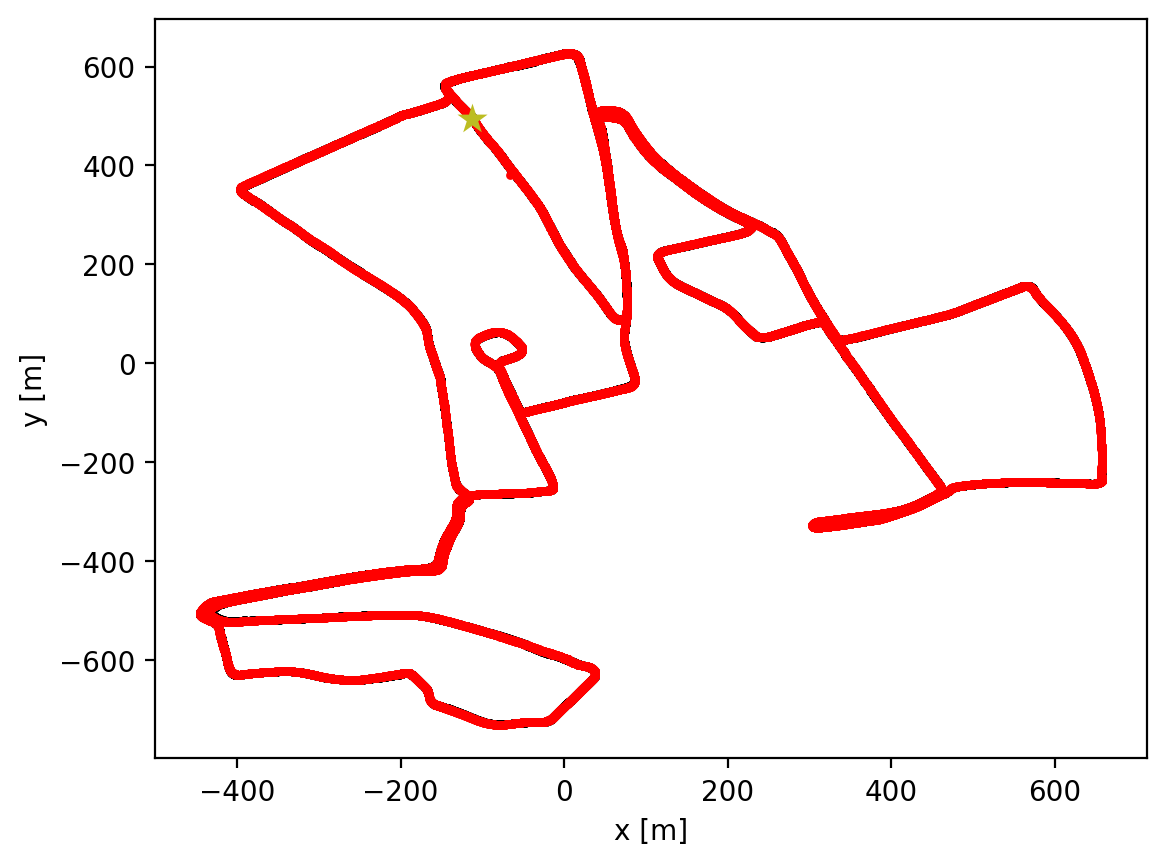} \\
  \end{tabular*}
  \caption{Visualization on QEOxford; the star indicates the starting point.}
  \label{fig:supp:traj_oxford}
\end{figure*}

\begin{figure*}[p]
  \centering
  \small
  \setlength{\tabcolsep}{0pt}
  \renewcommand{\arraystretch}{0.6}
  \begin{tabular*}{\textwidth}{@{\extracolsep{\fill}}ccccc}
    & 2012-02-12 & 2012-02-19 & 2012-03-31 & 2012-05-26 \\
    \rotatebox{90}{\parbox{0.11\textwidth}{\centering PosePN++ \cite{YU2022108685}}} &
    \includegraphics[width=0.153\textwidth]{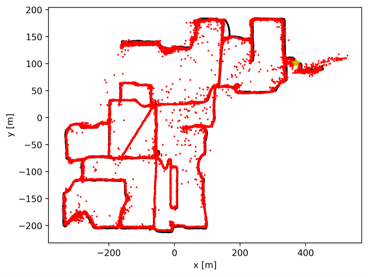} &
    \includegraphics[width=0.153\textwidth]{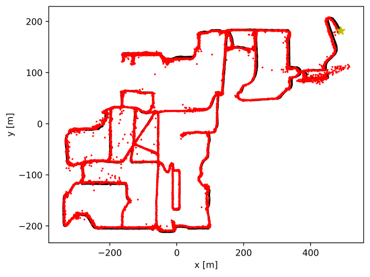} &
    \includegraphics[width=0.153\textwidth]{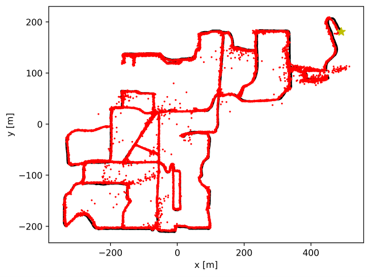} &
    \includegraphics[width=0.153\textwidth]{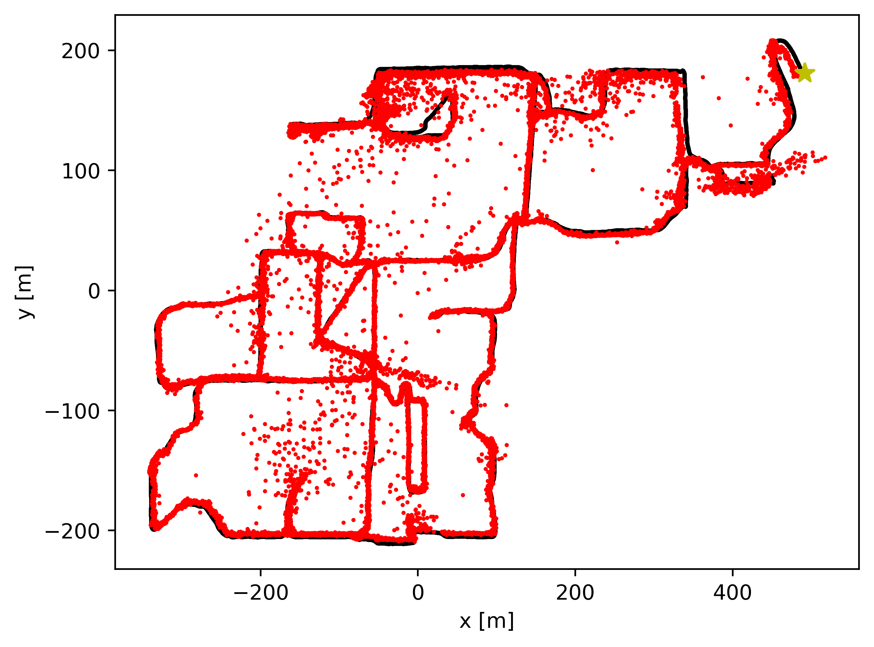} \\
    \rotatebox{90}{\parbox{0.11\textwidth}{\centering PointLoc~\cite{9617633}}} &
    \includegraphics[width=0.153\textwidth]{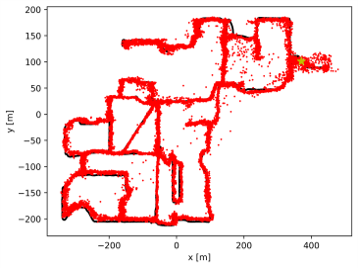} &
    \includegraphics[width=0.153\textwidth]{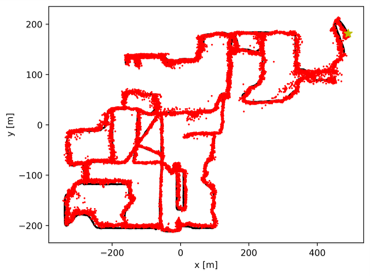} &
    \includegraphics[width=0.153\textwidth]{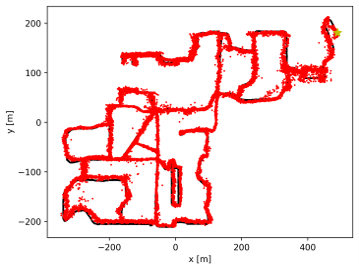} &
    \includegraphics[width=0.153\textwidth]{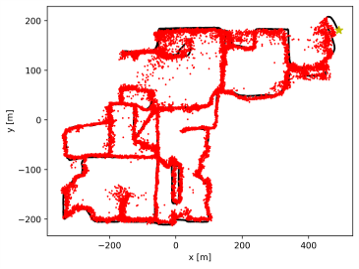} \\
    \rotatebox{90}{\parbox{0.11\textwidth}{\centering HypLiLoc~\cite{wang2023hypliloc}}} &
    \includegraphics[width=0.153\textwidth]{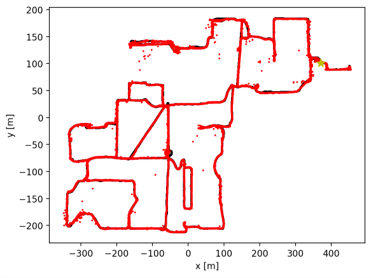} &
    \includegraphics[width=0.153\textwidth]{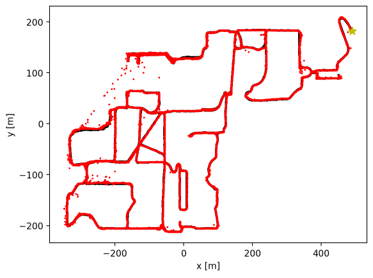} &
    \includegraphics[width=0.153\textwidth]{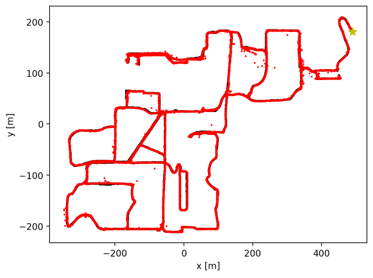} &
    \includegraphics[width=0.153\textwidth]{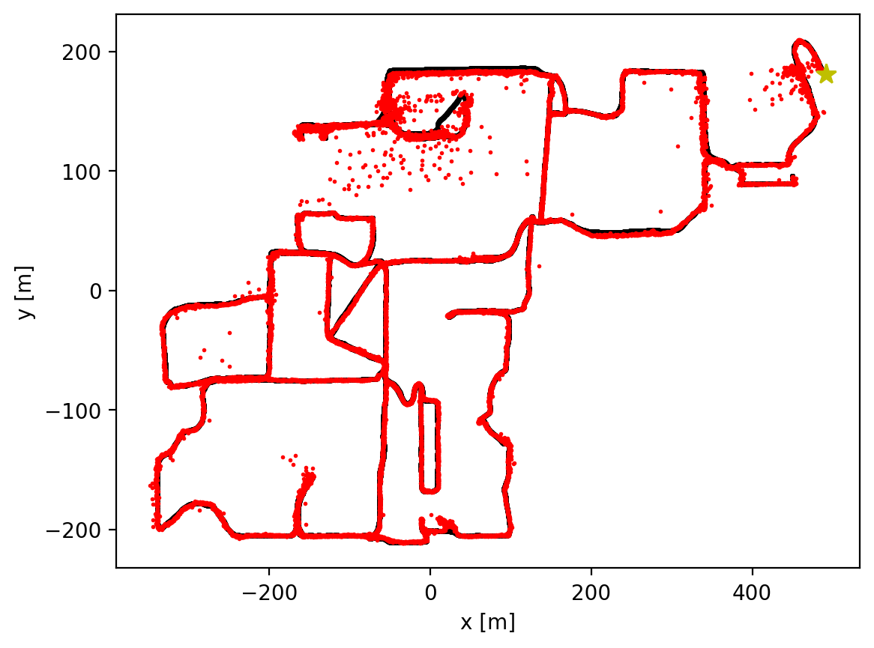} \\
    \rotatebox{90}{\parbox{0.11\textwidth}{\centering SGLoc~\cite{10204339}}} &
    \includegraphics[width=0.153\textwidth]{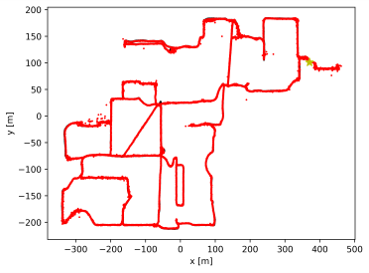} &
    \includegraphics[width=0.153\textwidth]{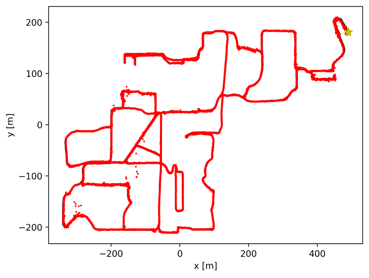} &
    \includegraphics[width=0.153\textwidth]{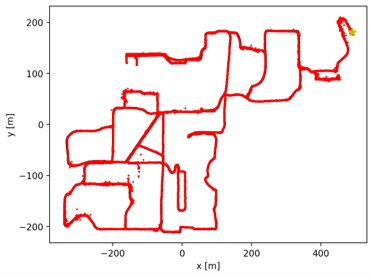} &
    \includegraphics[width=0.153\textwidth]{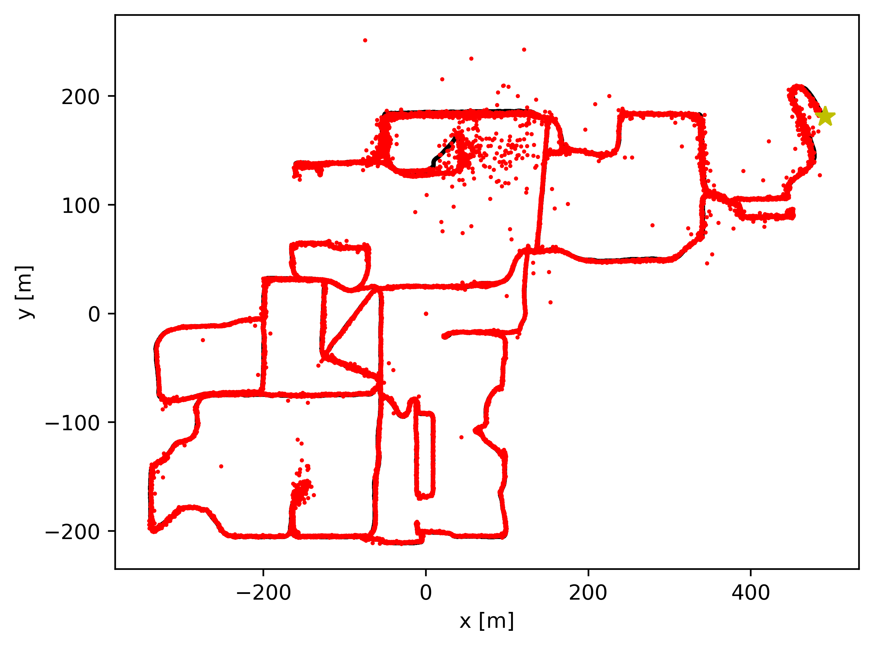} \\
    \rotatebox{90}{\parbox{0.11\textwidth}{\centering LiSA~\cite{10654844}}} &
    \includegraphics[width=0.153\textwidth]{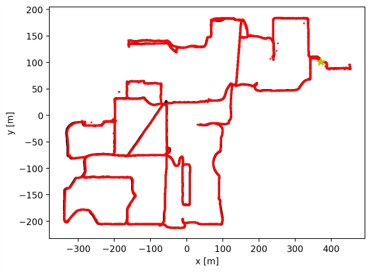} &
    \includegraphics[width=0.153\textwidth]{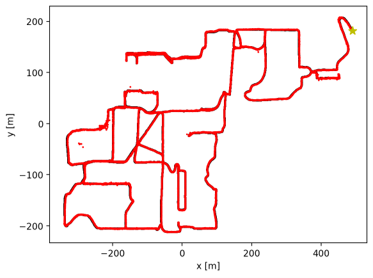} &
    \includegraphics[width=0.153\textwidth]{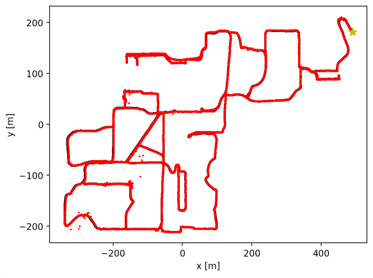} &
    \includegraphics[width=0.153\textwidth]{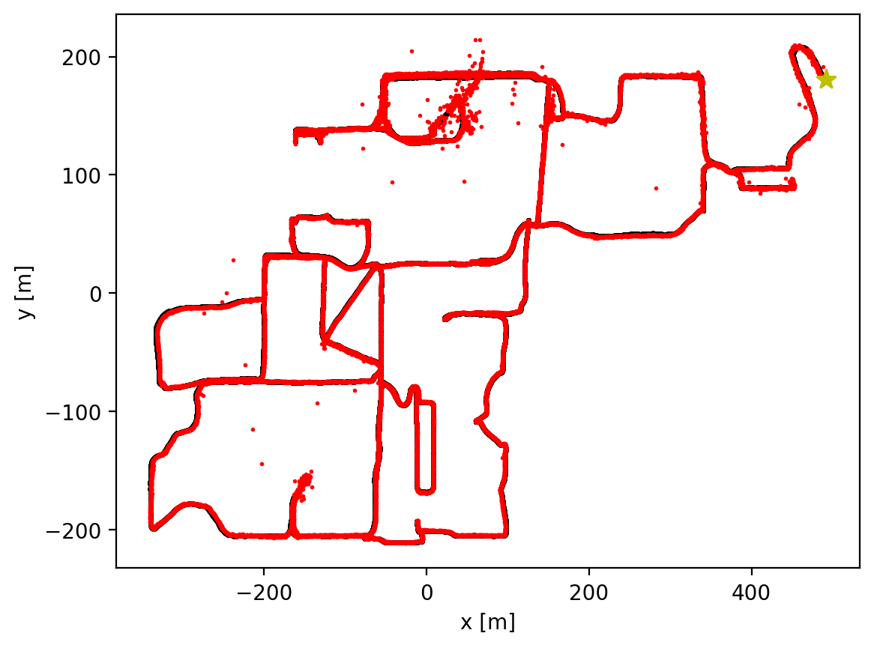} \\
    \rotatebox{90}{\parbox{0.11\textwidth}{\centering DiffLoc~\cite{10657300}}} &
    \includegraphics[width=0.153\textwidth]{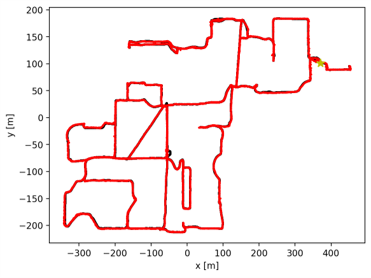} &
    \includegraphics[width=0.153\textwidth]{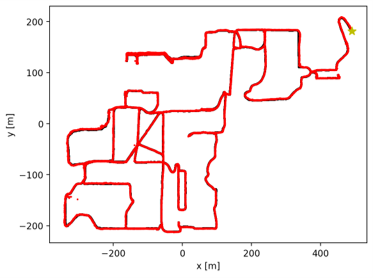} &
    \includegraphics[width=0.153\textwidth]{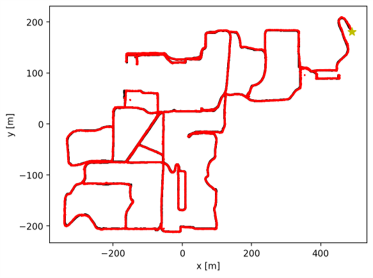} &
    \includegraphics[width=0.153\textwidth]{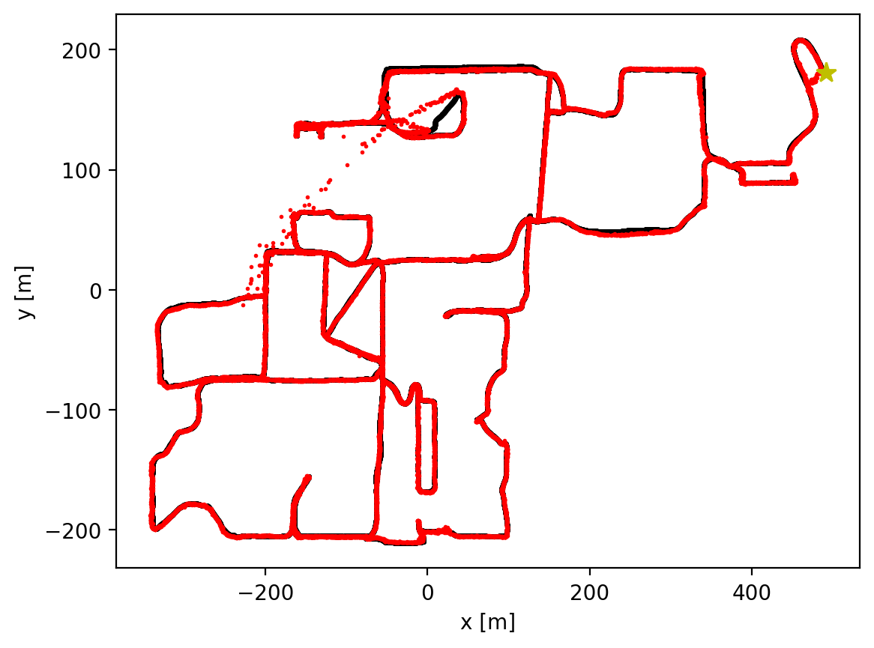} \\
    \rotatebox{90}{\parbox{0.11\textwidth}{\centering LightLoc~\cite{li2025lightloc}}} &
    \includegraphics[width=0.153\textwidth]{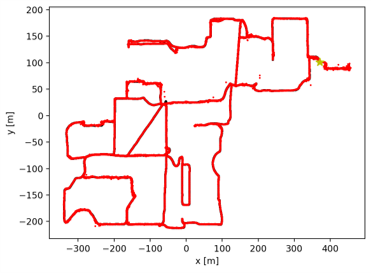} &
    \includegraphics[width=0.153\textwidth]{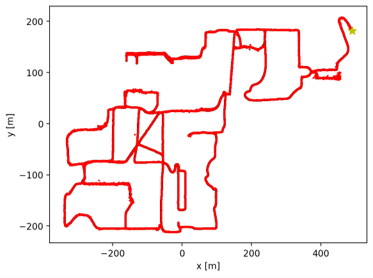} &
    \includegraphics[width=0.153\textwidth]{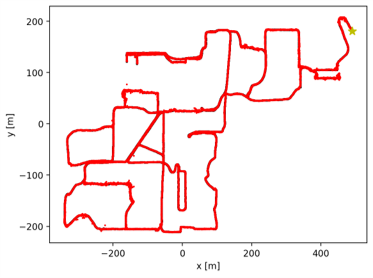} &
    \includegraphics[width=0.153\textwidth]{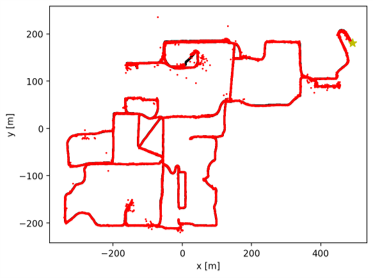} \\
    \rotatebox{90}{\parbox{0.11\textwidth}{\centering LEADER~\cite{wu2026leader}}} &
    \includegraphics[width=0.153\textwidth]{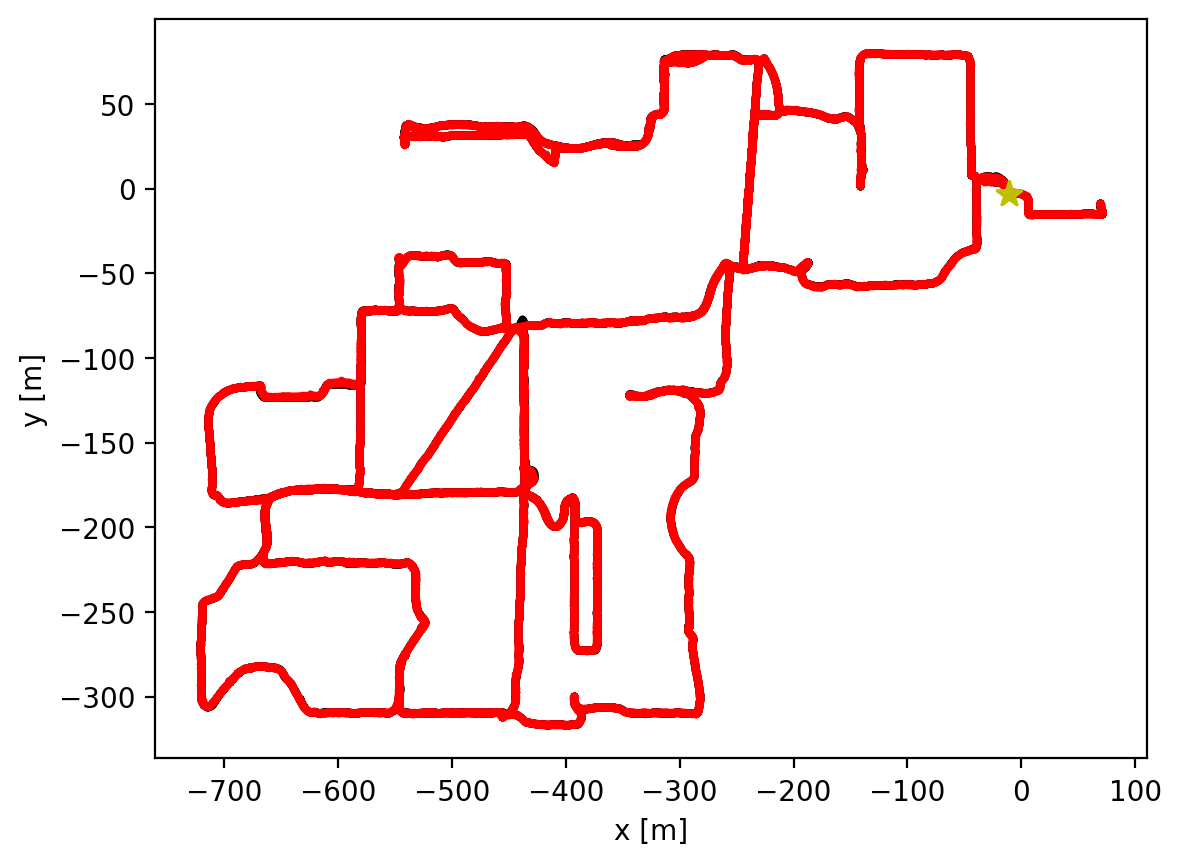} &
    \includegraphics[width=0.153\textwidth]{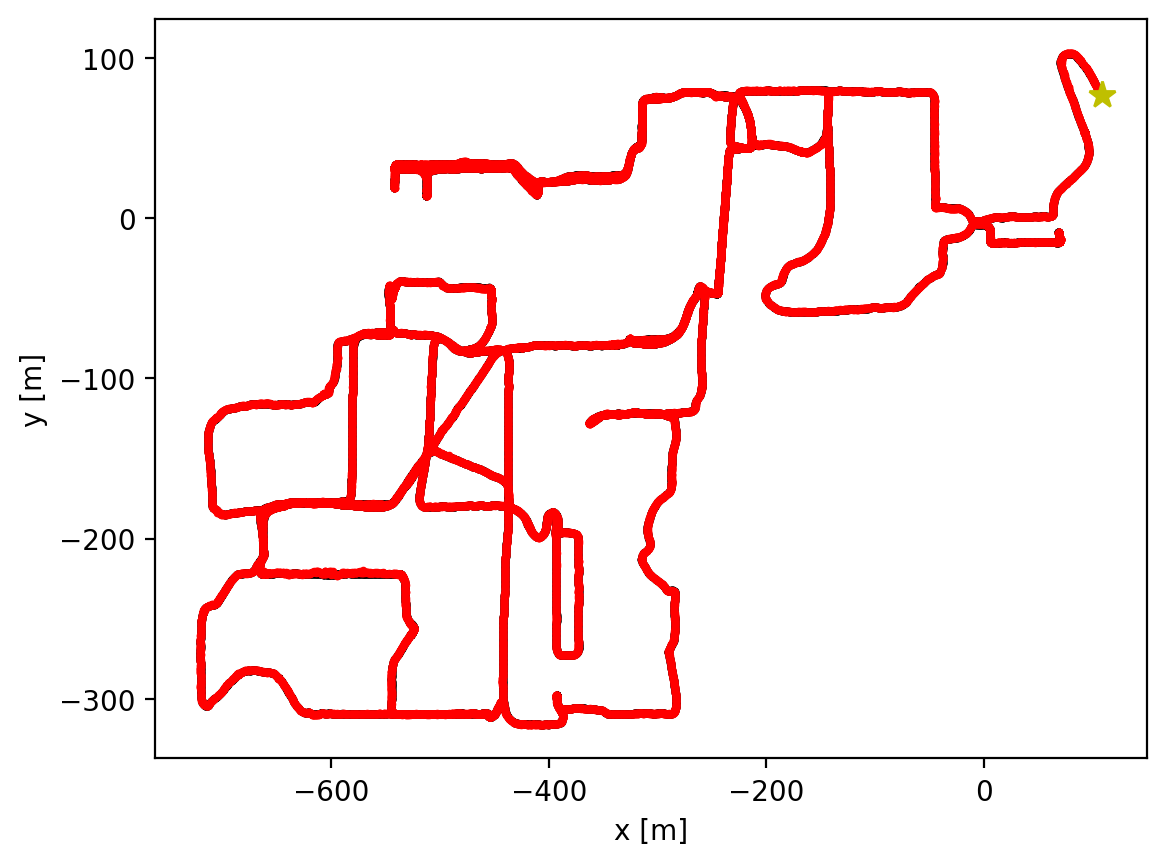} &
    \includegraphics[width=0.153\textwidth]{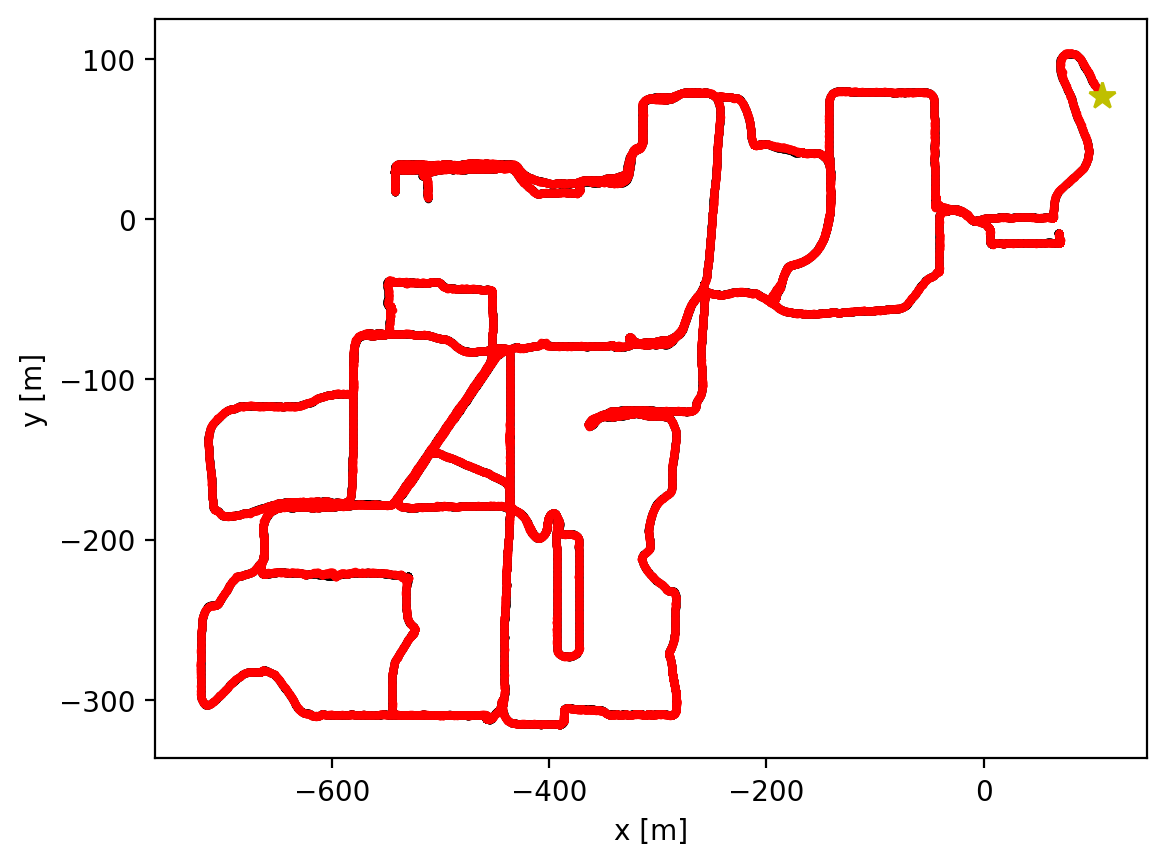} &
    \includegraphics[width=0.153\textwidth]{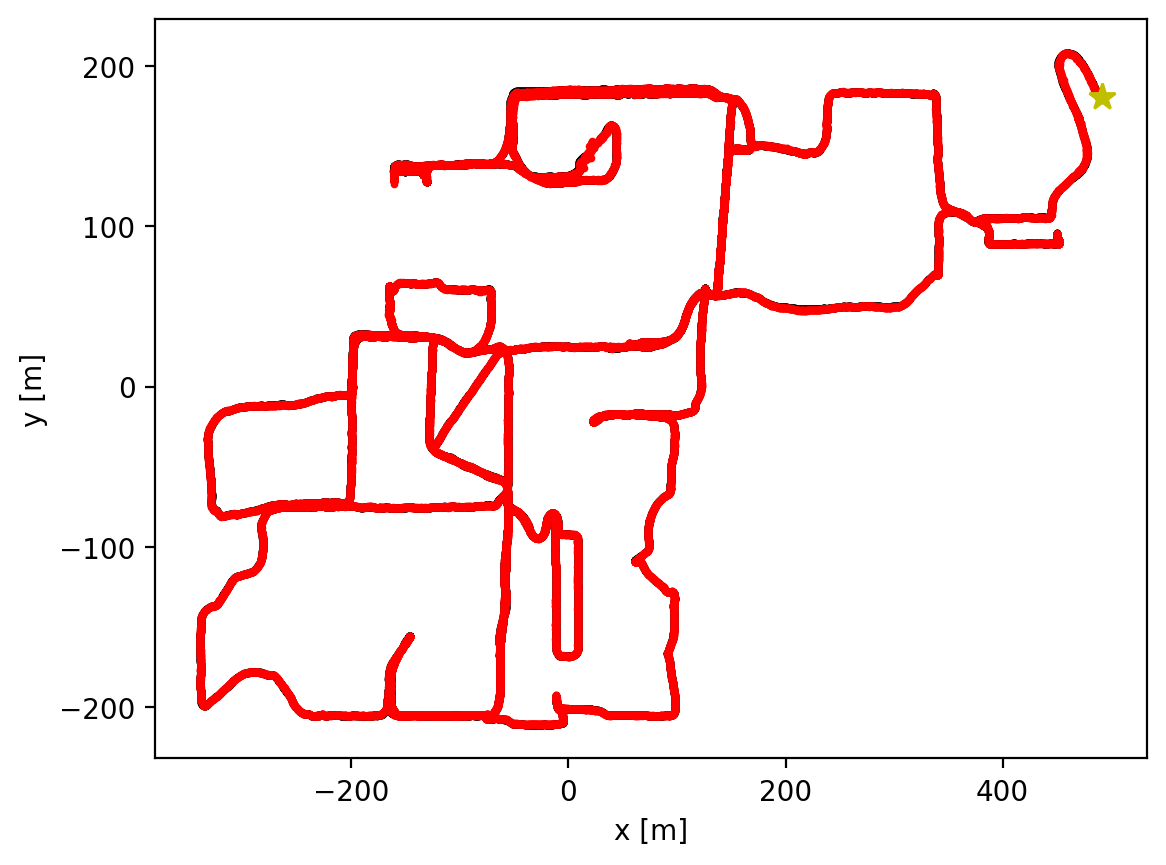} \\
    \rotatebox{90}{\parbox{0.11\textwidth}{\centering ReLoc~\cite{moon2026reloc}}} &
    \includegraphics[width=0.153\textwidth]{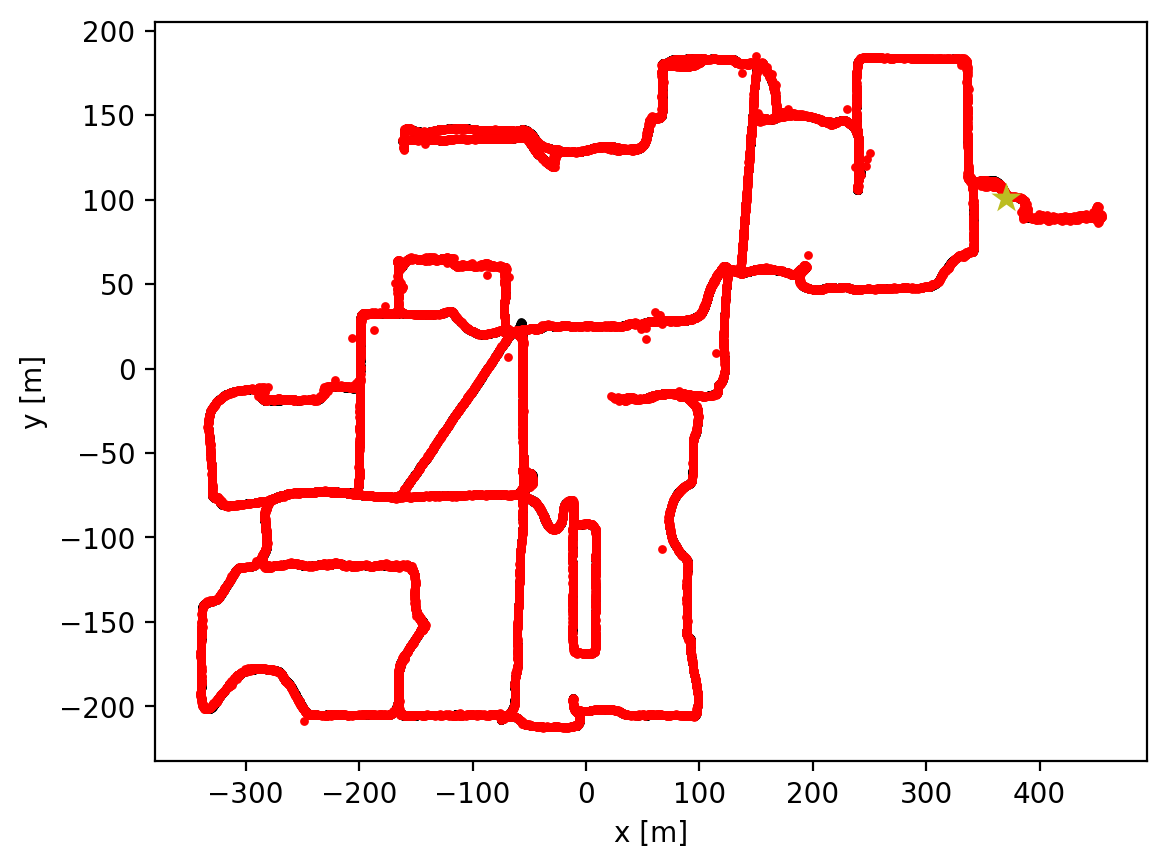} &
    \includegraphics[width=0.153\textwidth]{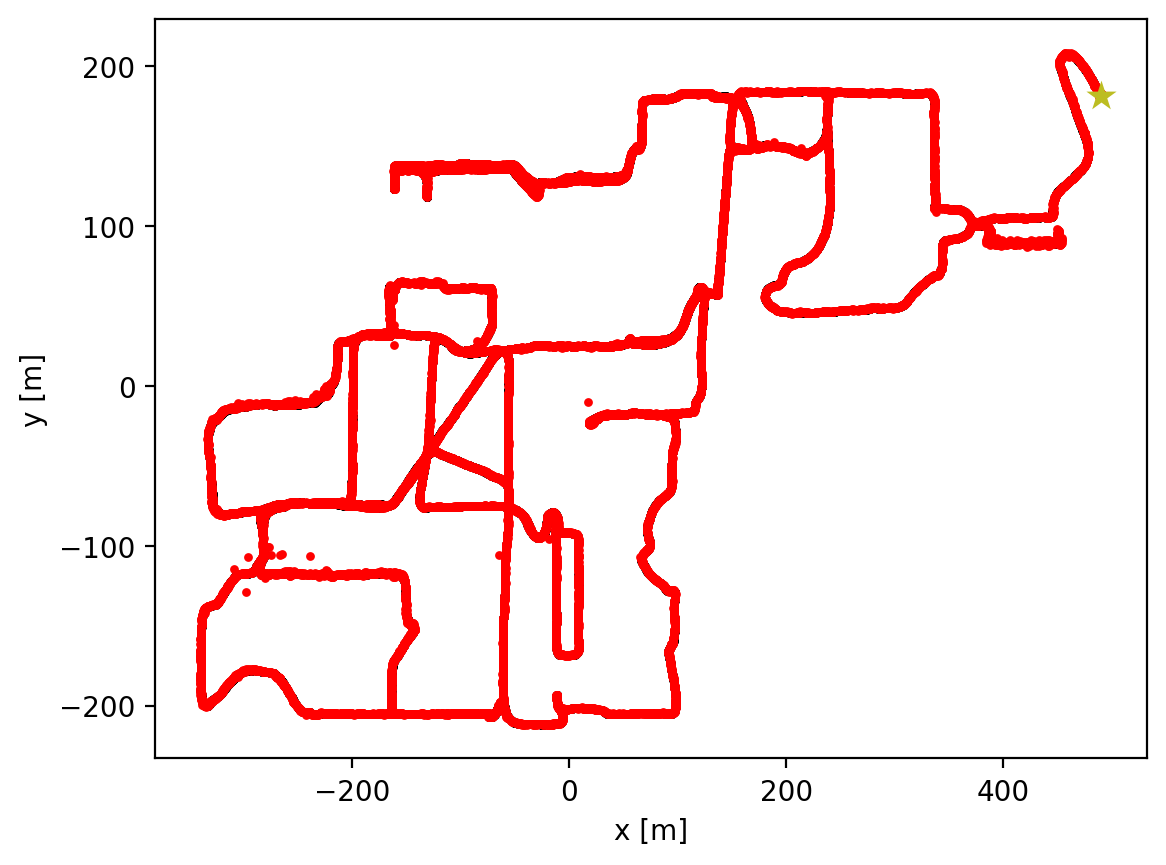} &
    \includegraphics[width=0.153\textwidth]{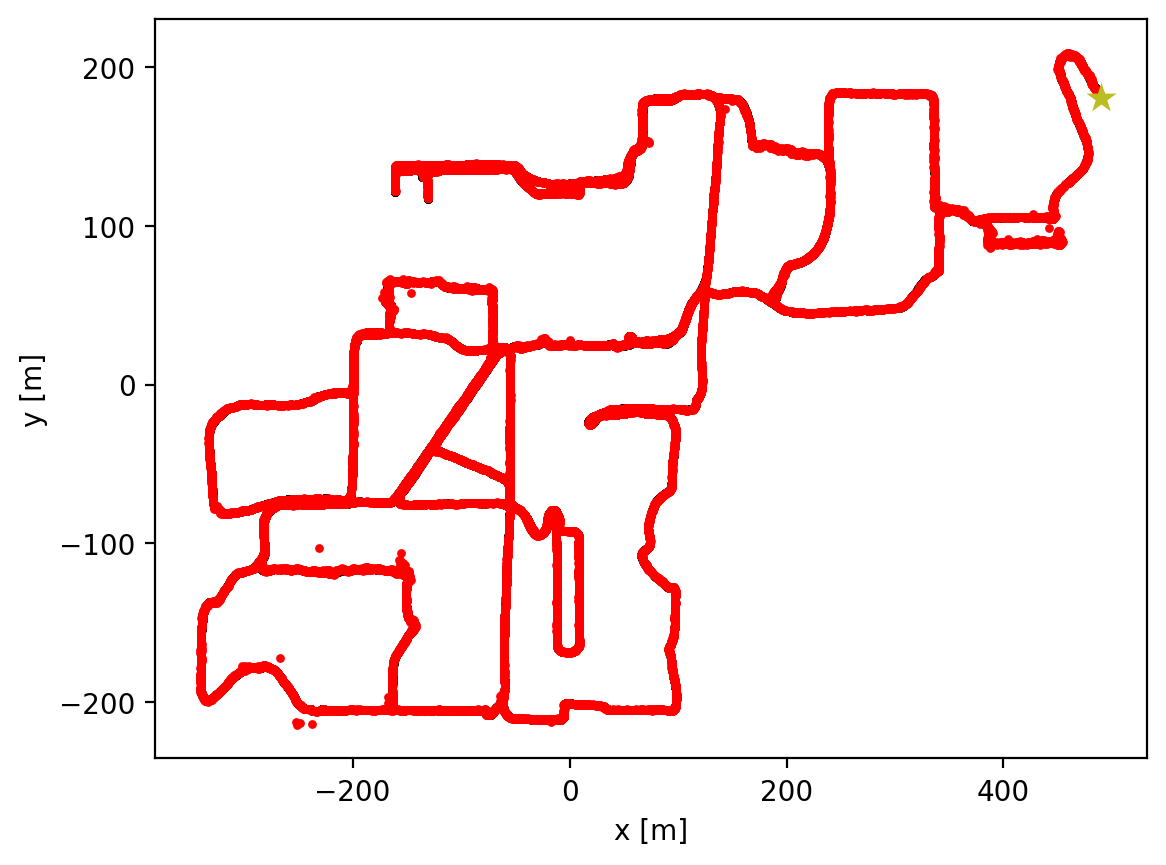} &
    \includegraphics[width=0.153\textwidth]{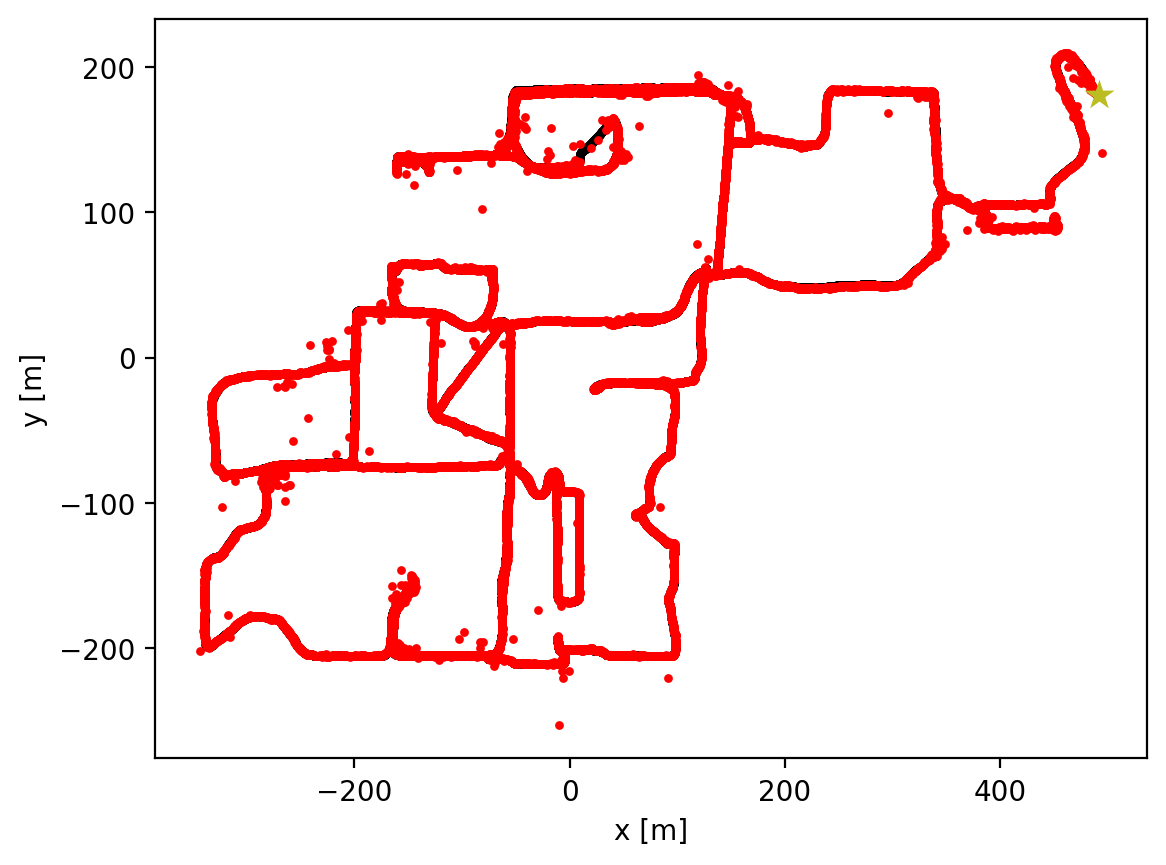} \\
    \rotatebox{90}{\parbox{0.11\textwidth}{\centering DuoLoc (ours)}} &
    \includegraphics[width=0.153\textwidth]{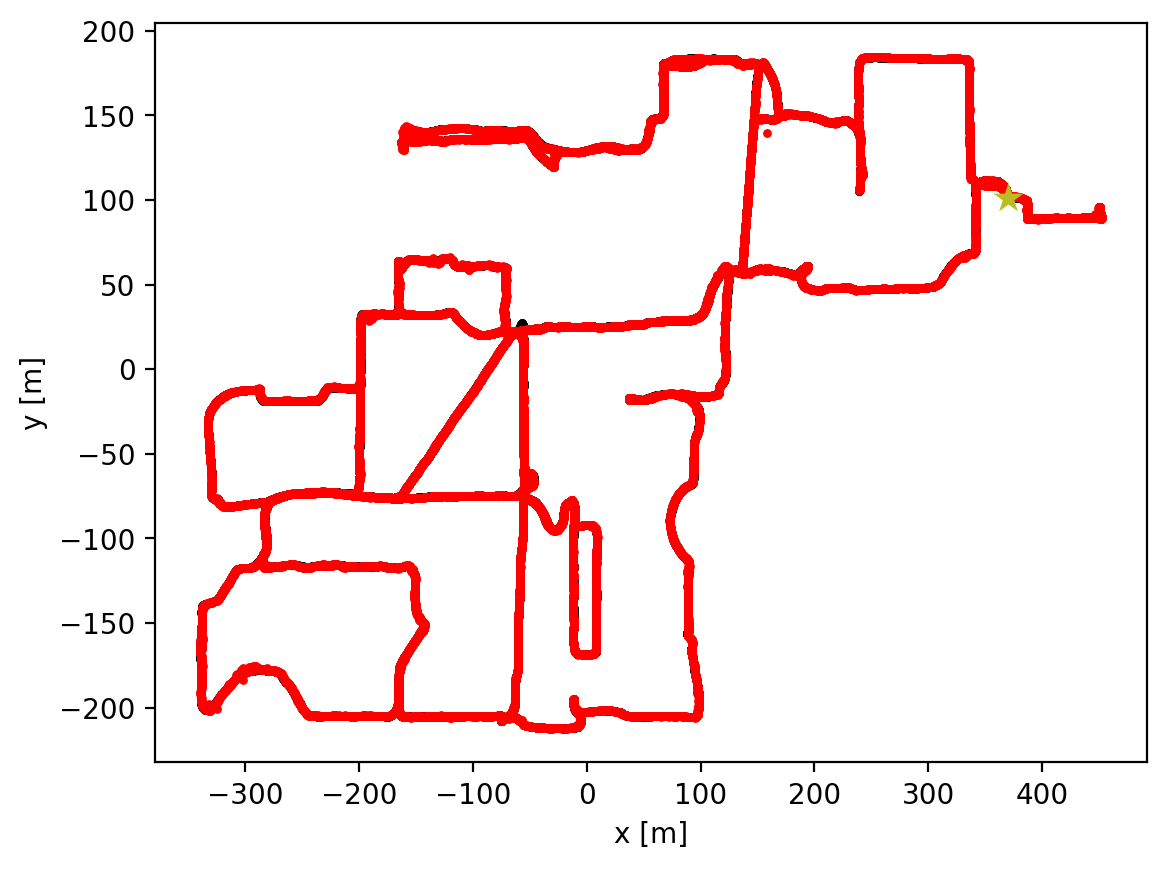} &
    \includegraphics[width=0.153\textwidth]{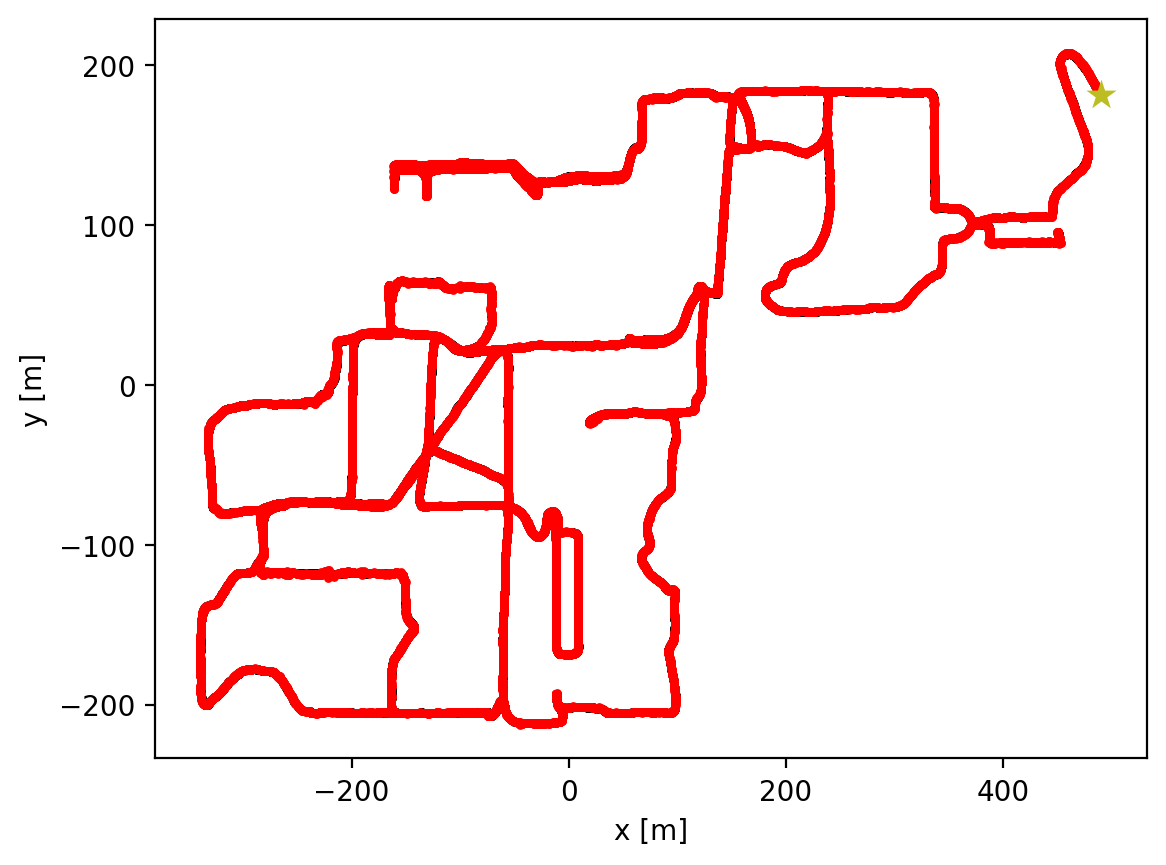} &
    \includegraphics[width=0.153\textwidth]{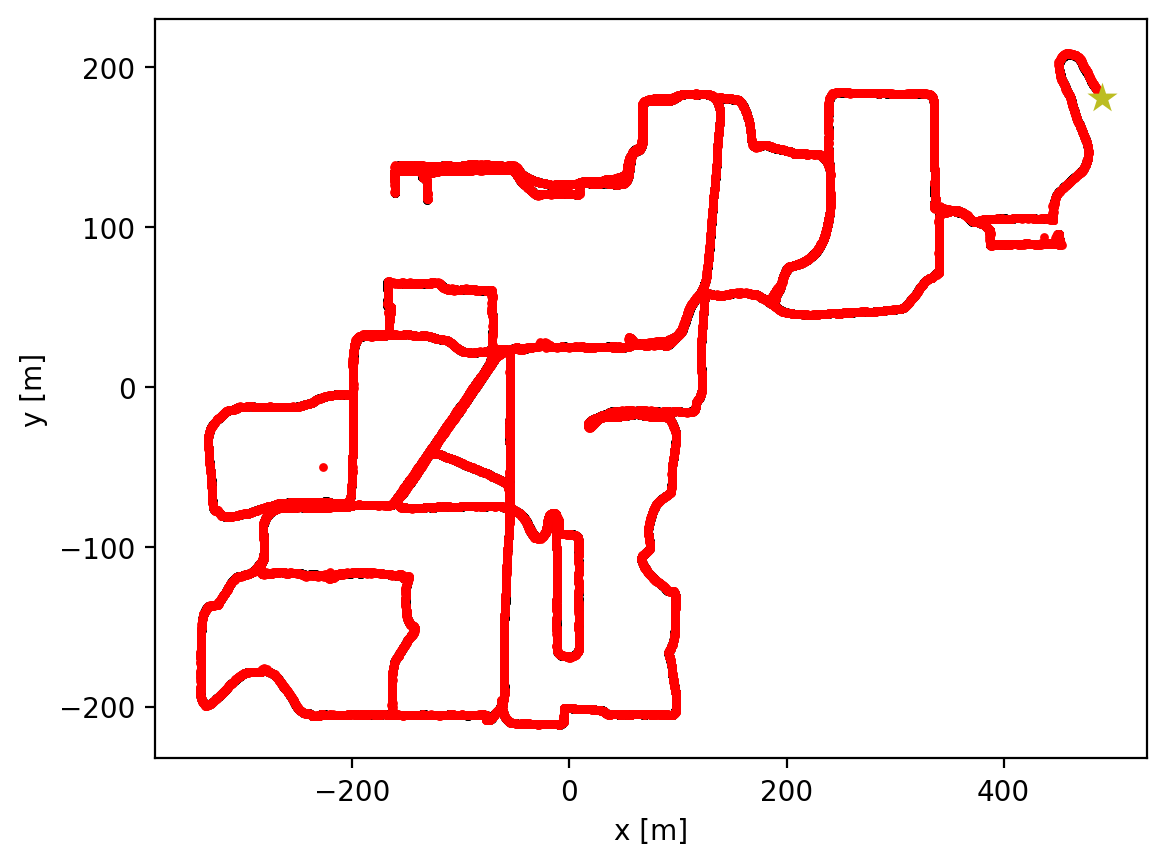} &
    \includegraphics[width=0.153\textwidth]{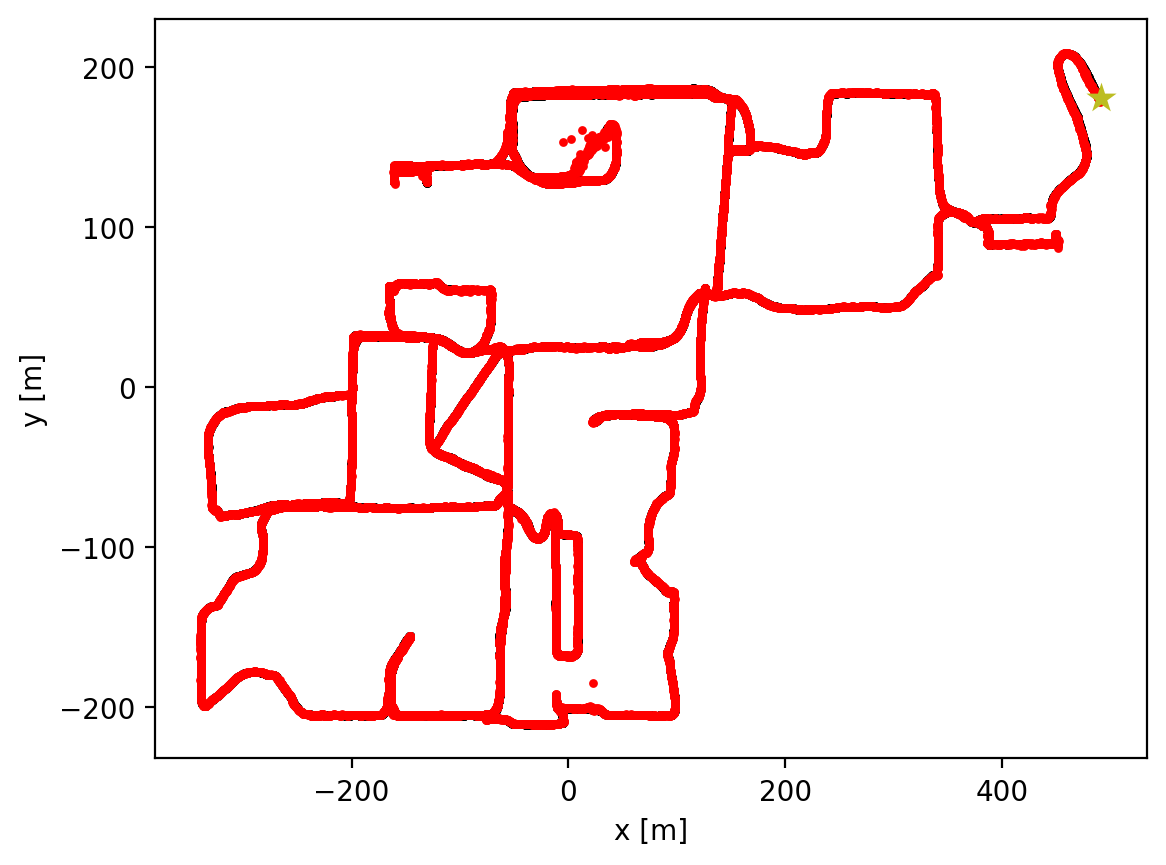} \\
  \end{tabular*}
  \caption{Visualization on NCLT; the star indicates the starting point.}
  \label{fig:supp:traj_nclt}
\end{figure*}

\begin{figure*}[t]
  \centering
  \small
  \setlength{\tabcolsep}{0pt}
  \renewcommand{\arraystretch}{0.6}
  \begin{tabular*}{\textwidth}{@{\extracolsep{\fill}}ccccc}
    & 15-13-06-37 & 17-13-26-39 & 17-14-03-00 & 18-14-14-42 \\
    \rotatebox{90}{\parbox{0.11\textwidth}{\centering LightLoc~\cite{li2025lightloc}}} &
    \includegraphics[width=0.153\textwidth]{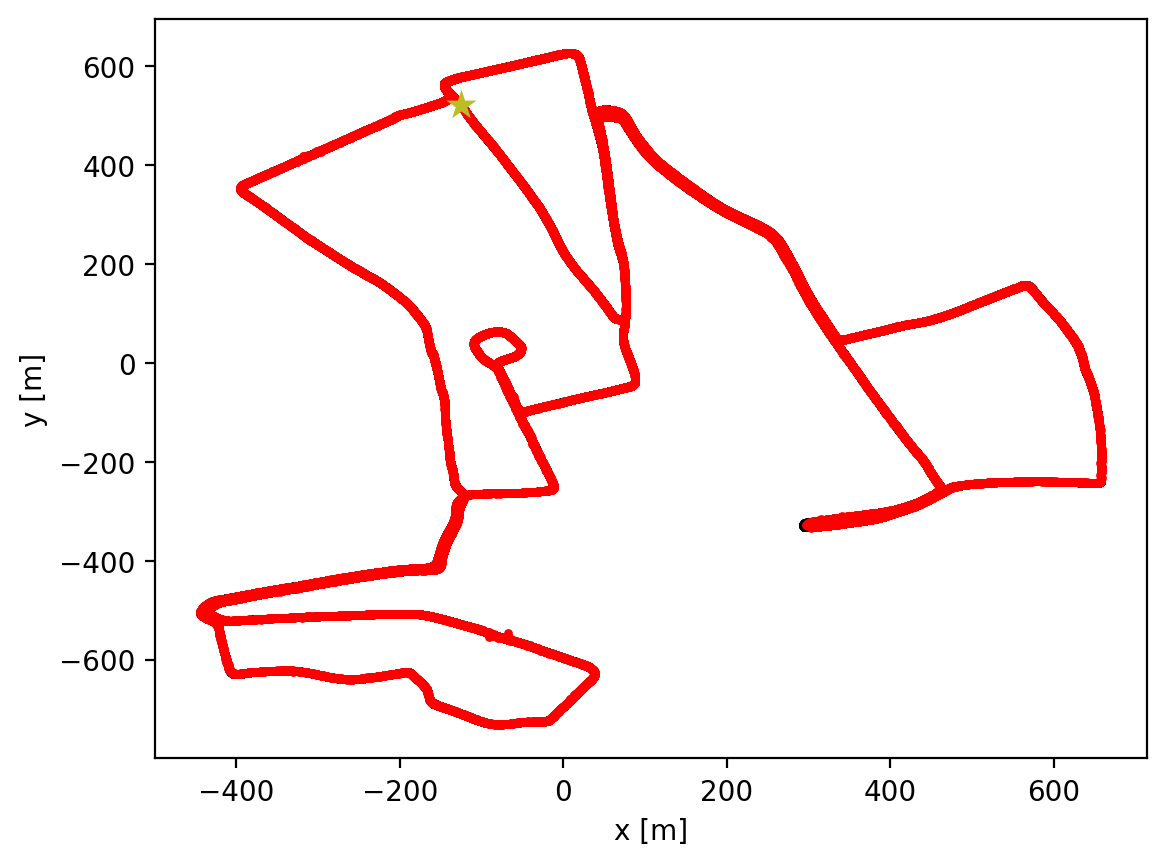} &
    \includegraphics[width=0.153\textwidth]{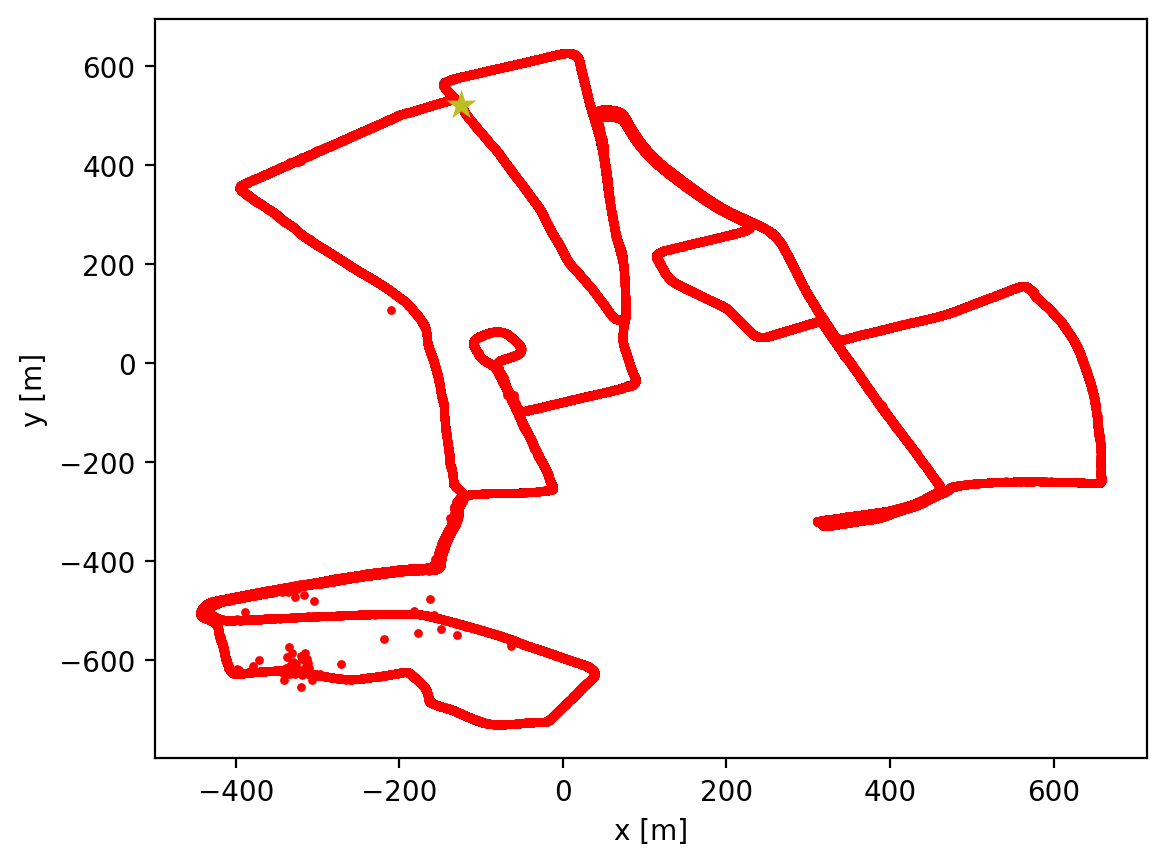} &
    \includegraphics[width=0.153\textwidth]{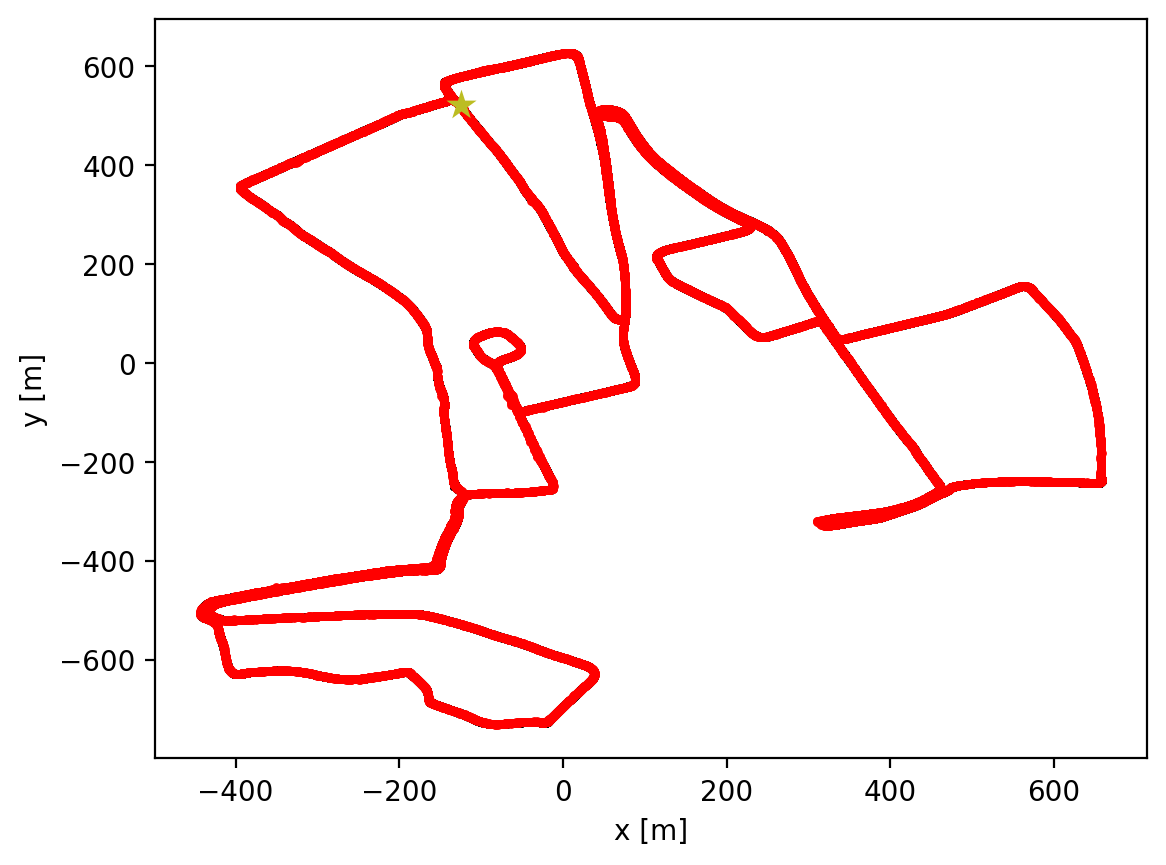} &
    \includegraphics[width=0.153\textwidth]{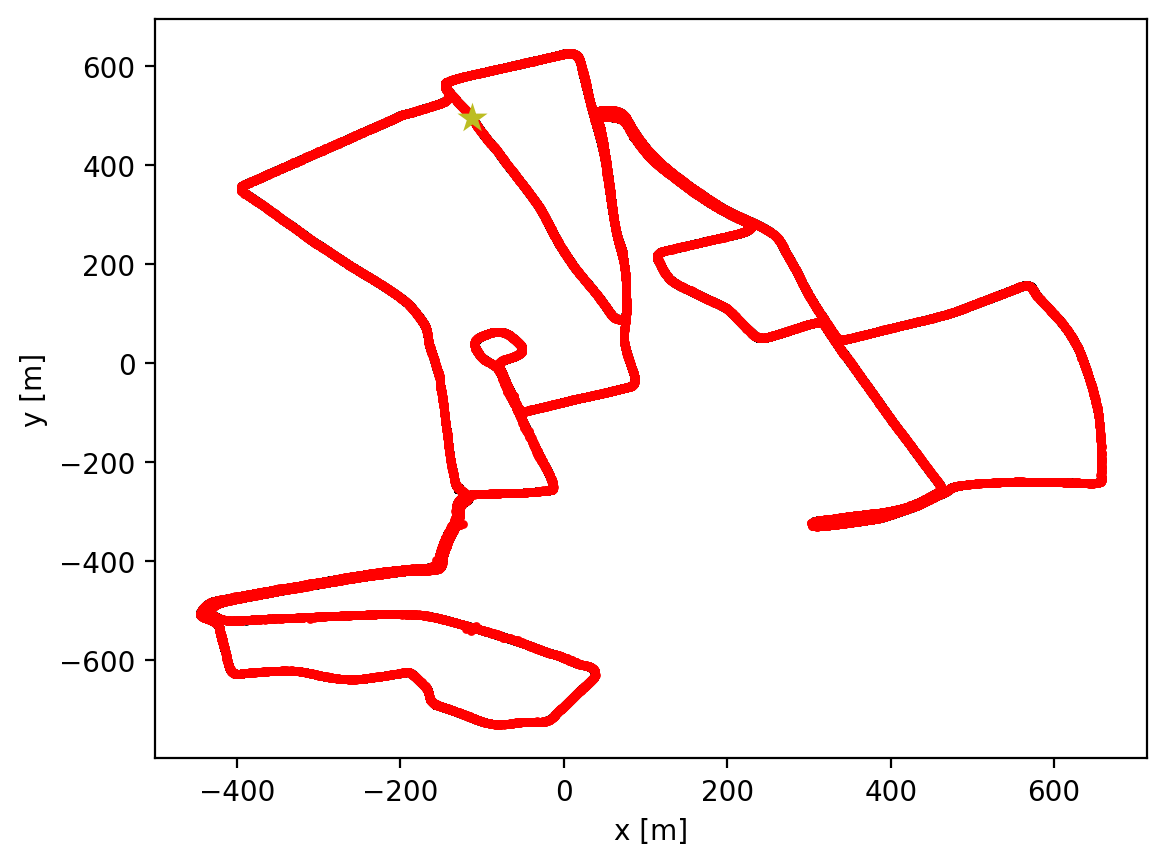} \\
    \rotatebox{90}{\parbox{0.11\textwidth}{\centering ReLoc~\cite{moon2026reloc}}} &
    \includegraphics[width=0.153\textwidth]{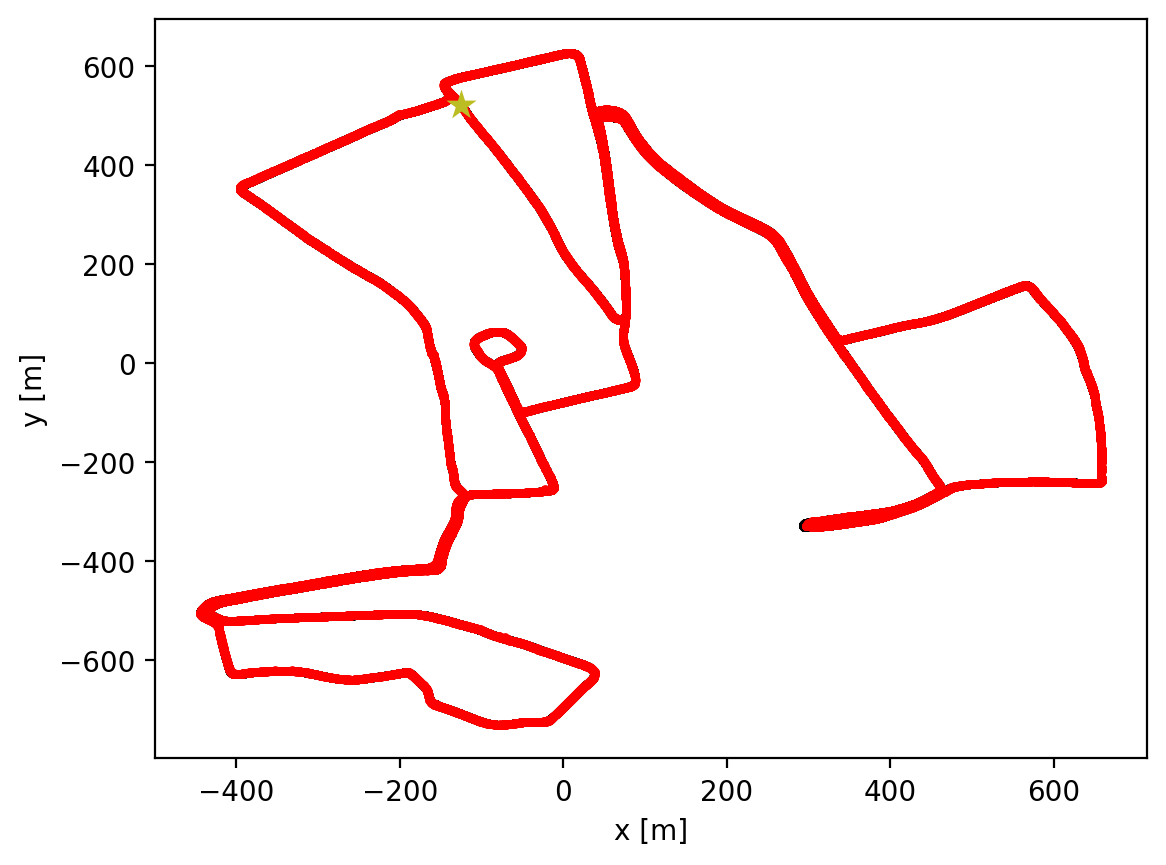} &
    \includegraphics[width=0.153\textwidth]{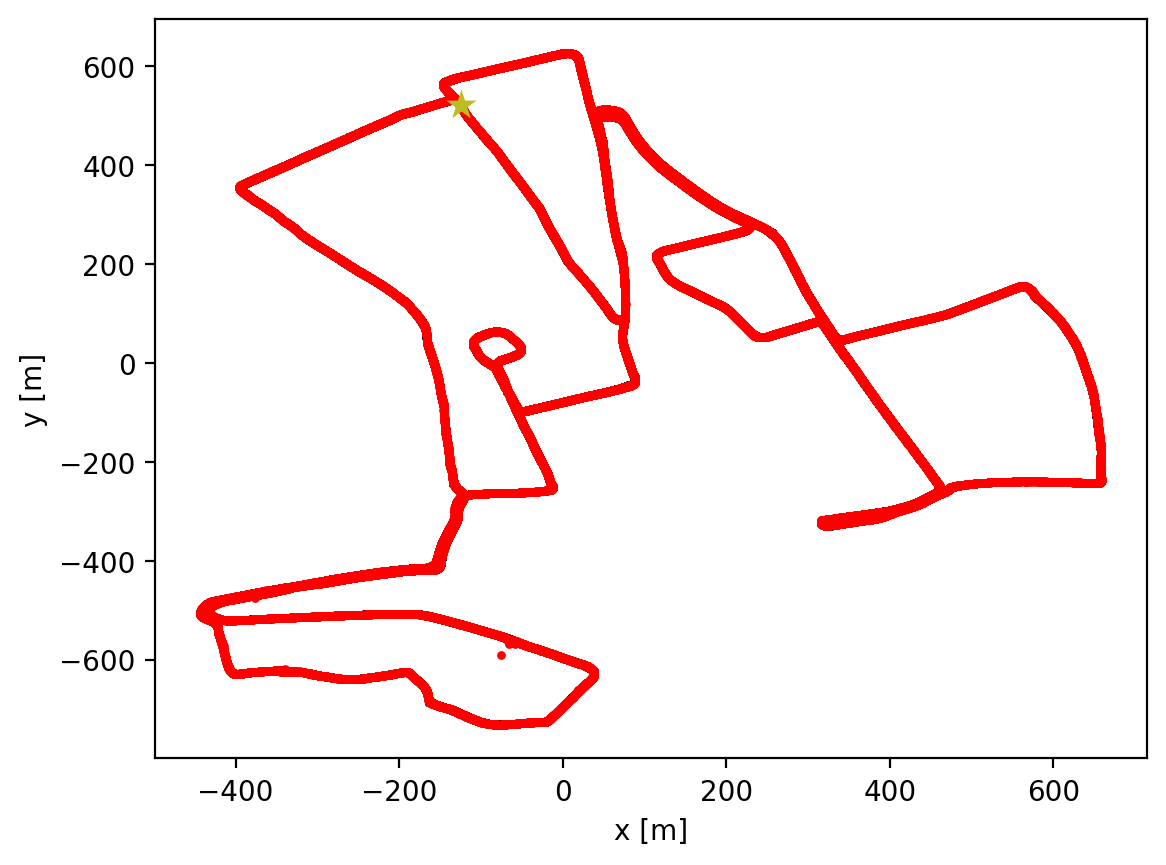} &
    \includegraphics[width=0.153\textwidth]{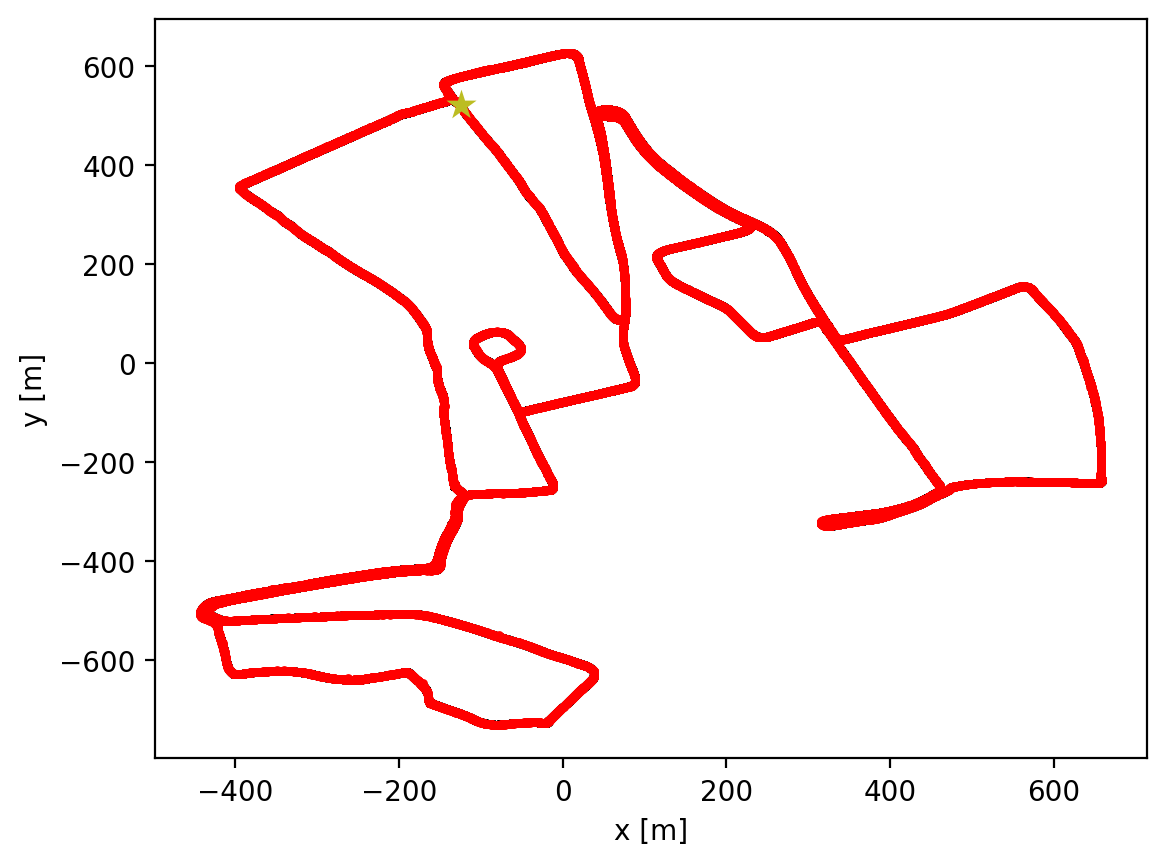} &
    \includegraphics[width=0.153\textwidth]{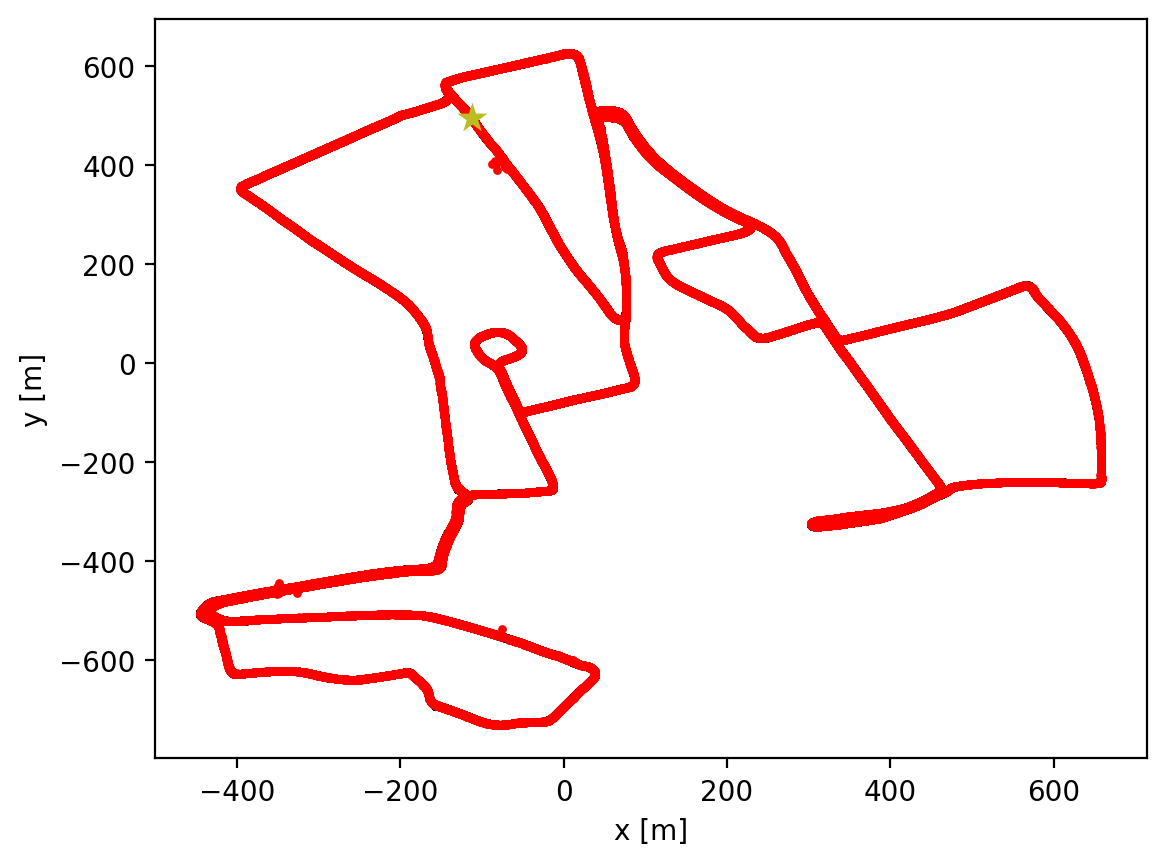} \\
    \rotatebox{90}{\parbox{0.11\textwidth}{\centering LEADER~\cite{wu2026leader}}} &
    \includegraphics[width=0.153\textwidth]{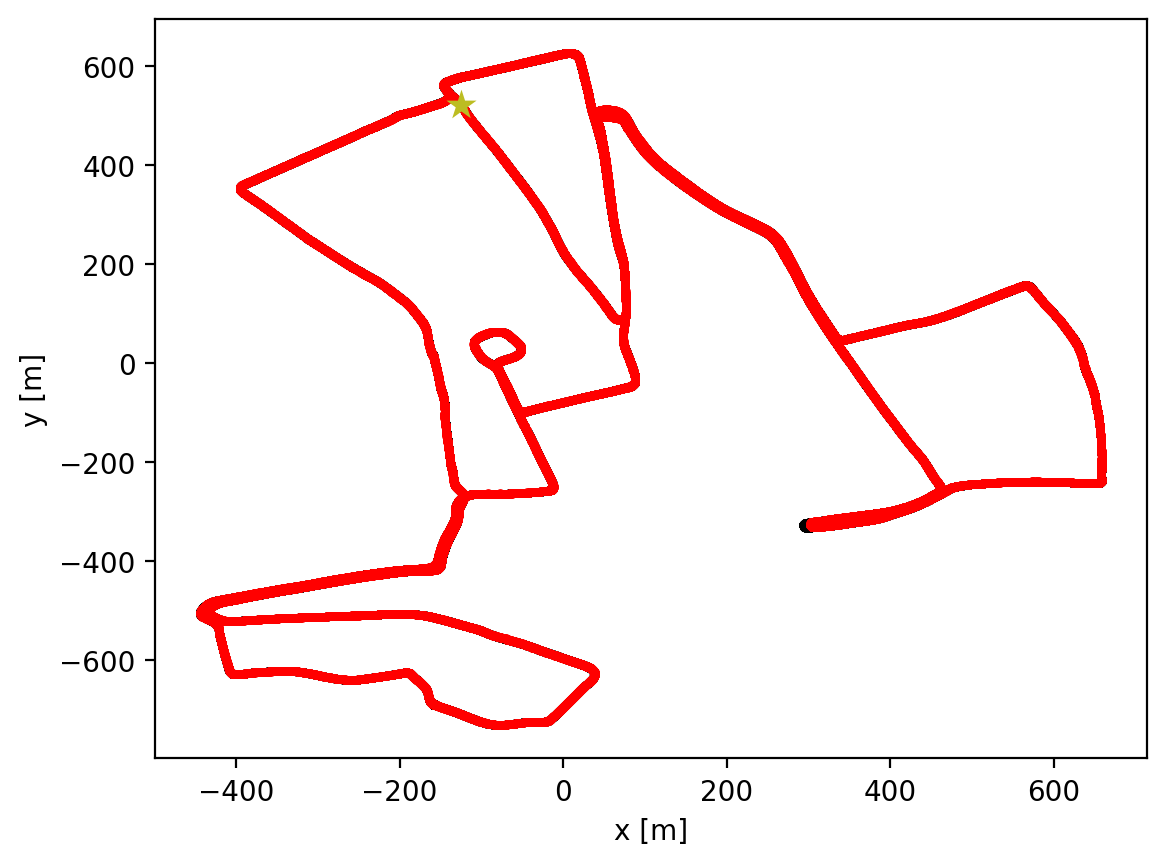} &
    \includegraphics[width=0.153\textwidth]{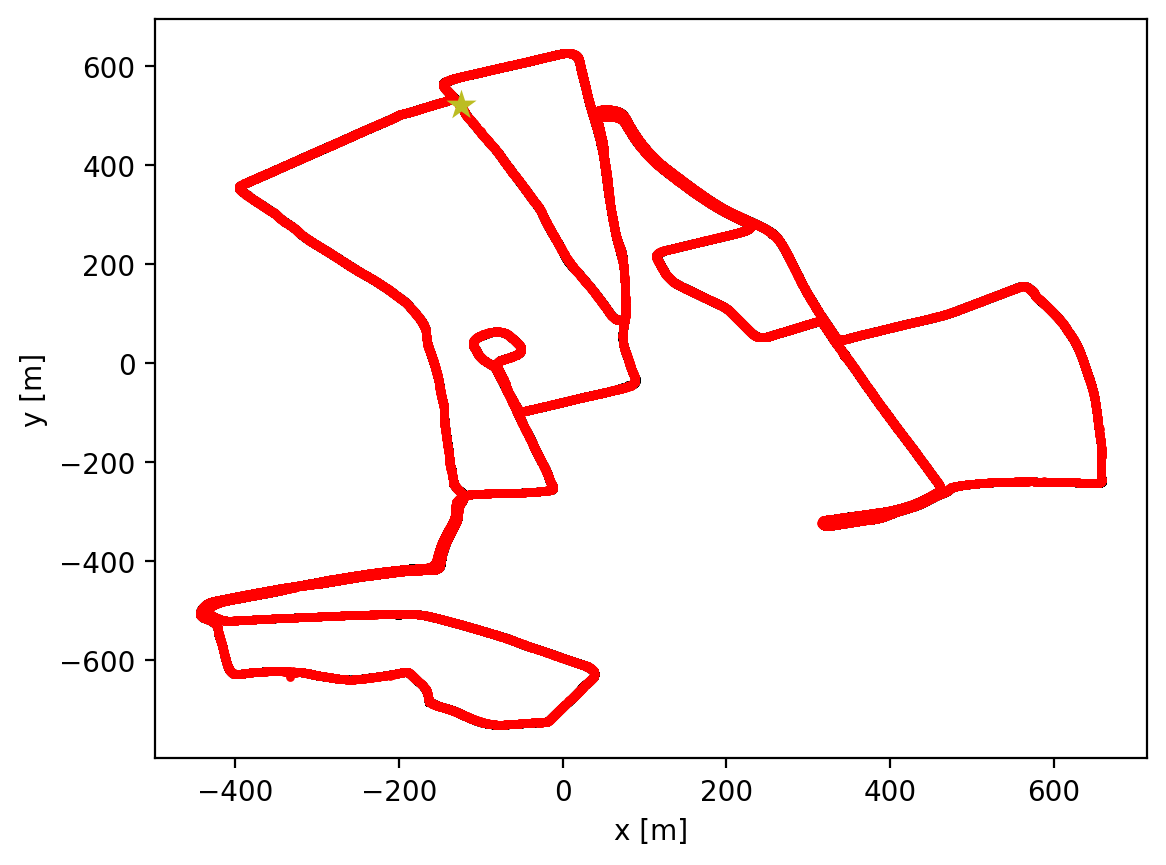} &
    \includegraphics[width=0.153\textwidth]{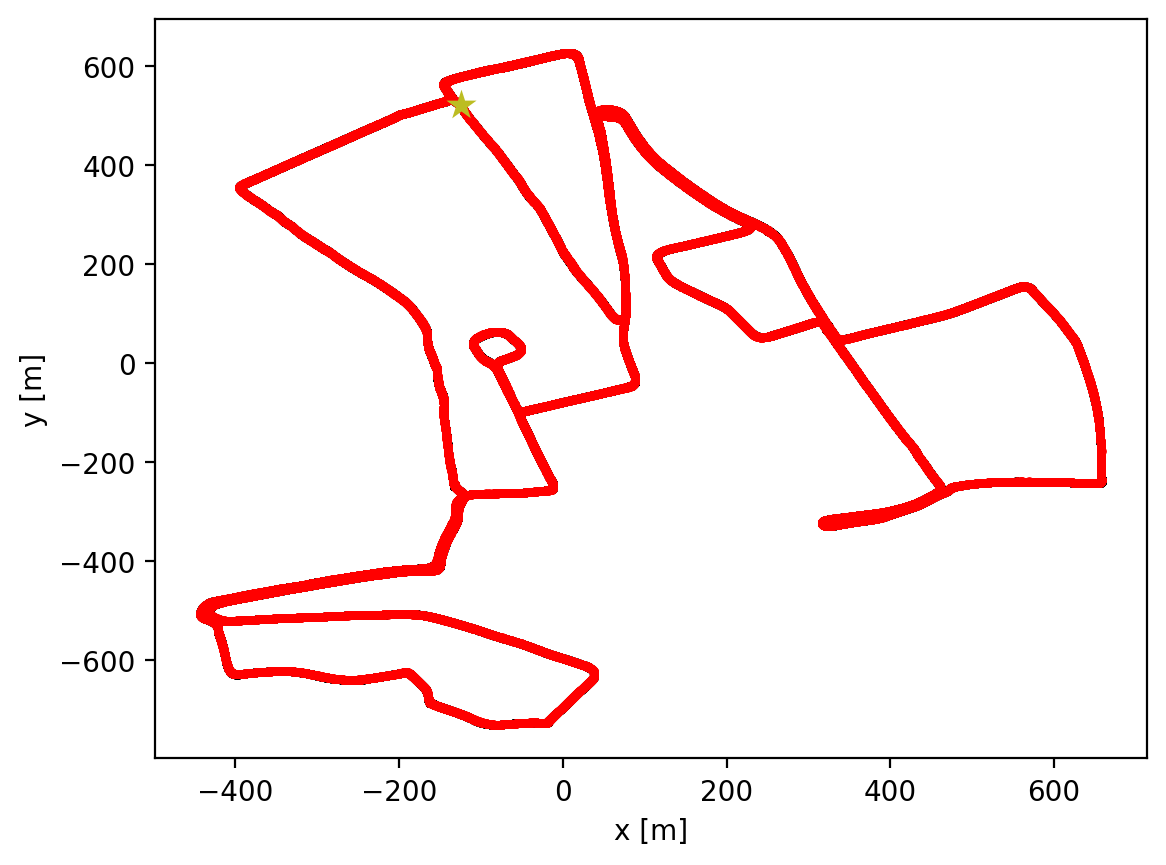} &
    \includegraphics[width=0.153\textwidth]{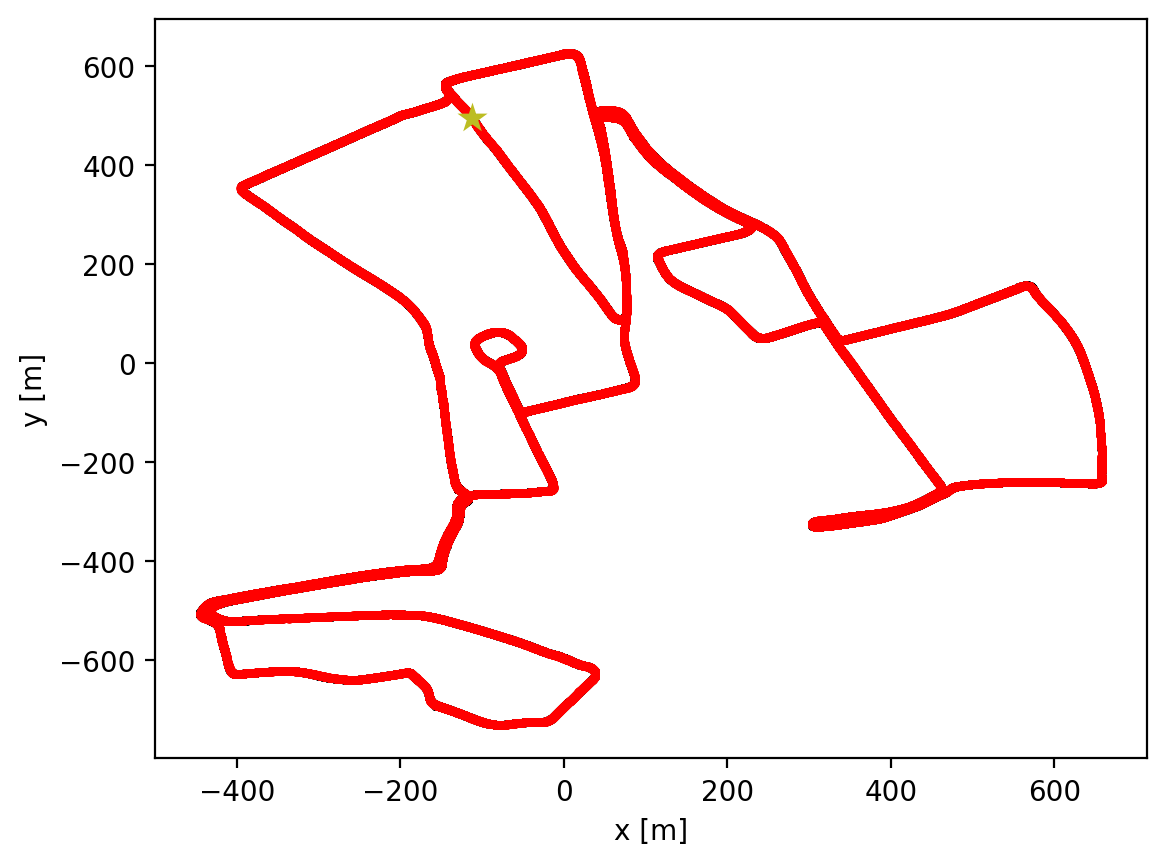} \\
    \rotatebox{90}{\parbox{0.11\textwidth}{\centering DuoLoc (ours)}} &
    \includegraphics[width=0.153\textwidth]{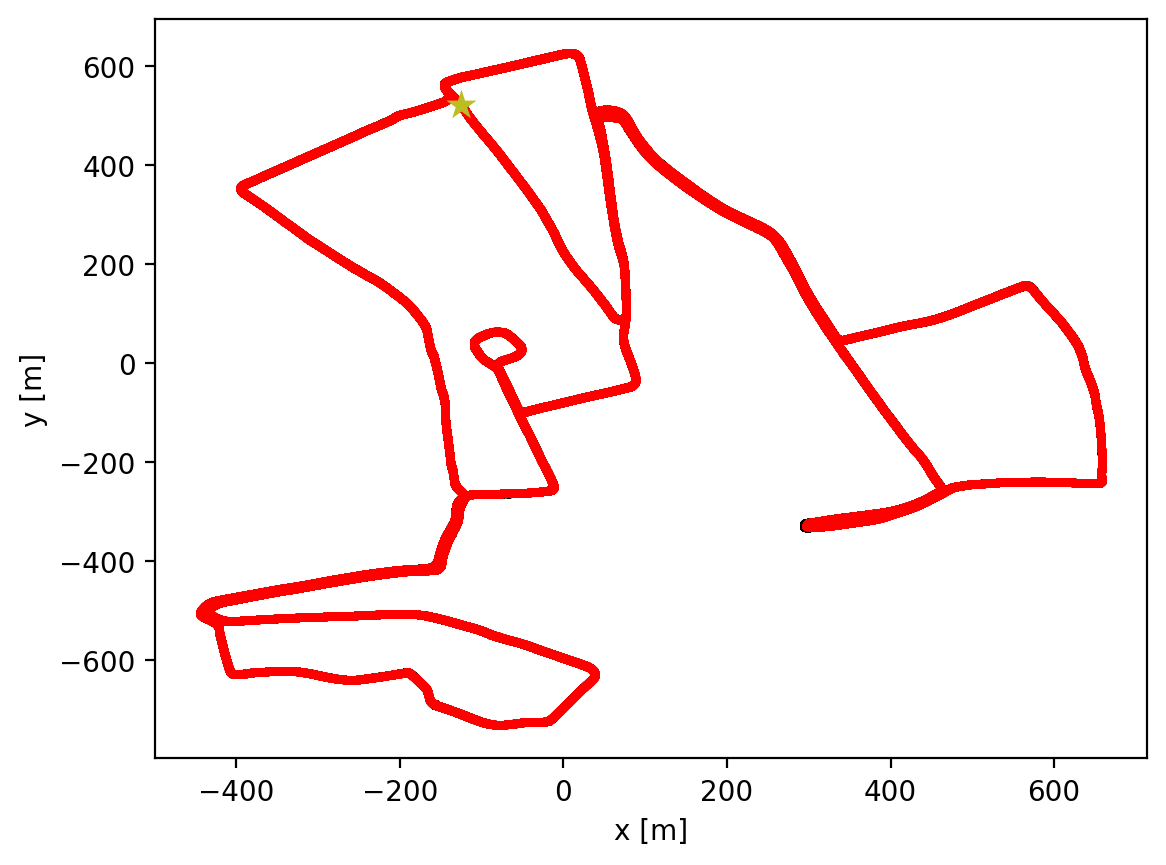} &
    \includegraphics[width=0.153\textwidth]{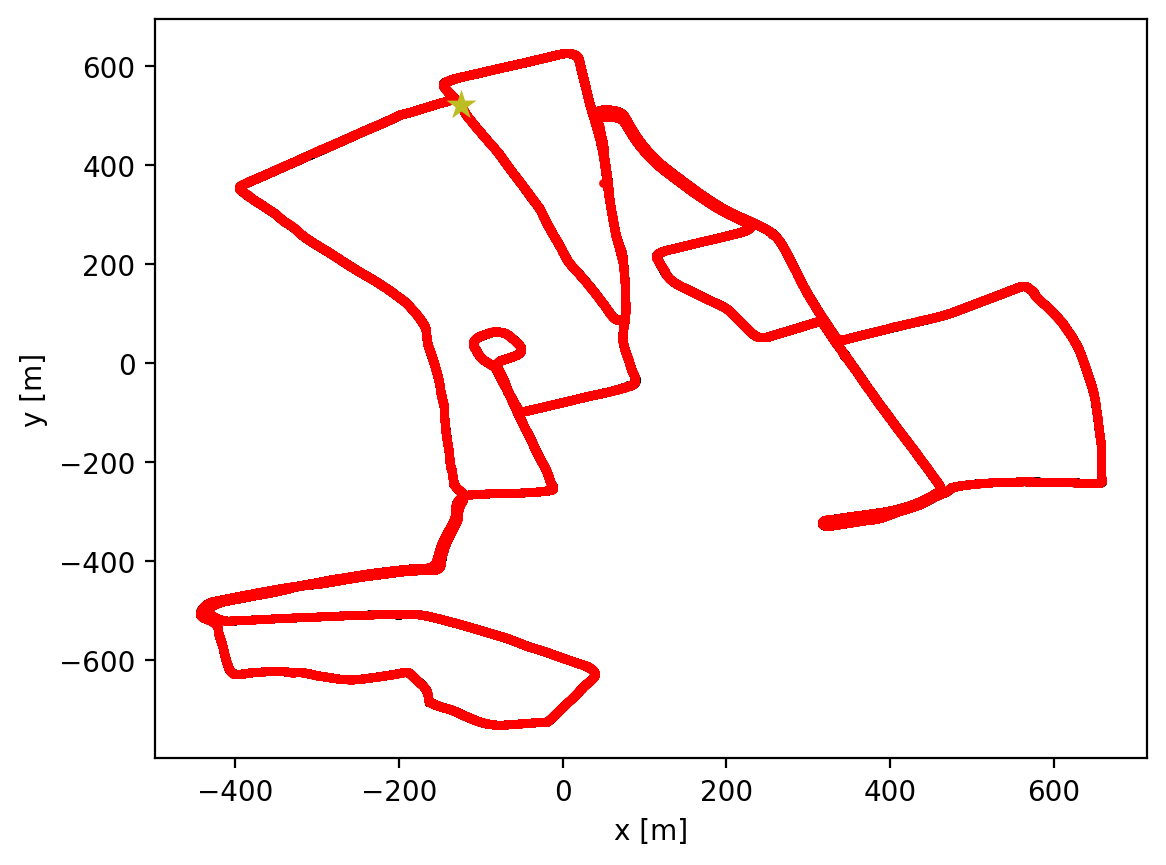} &
    \includegraphics[width=0.153\textwidth]{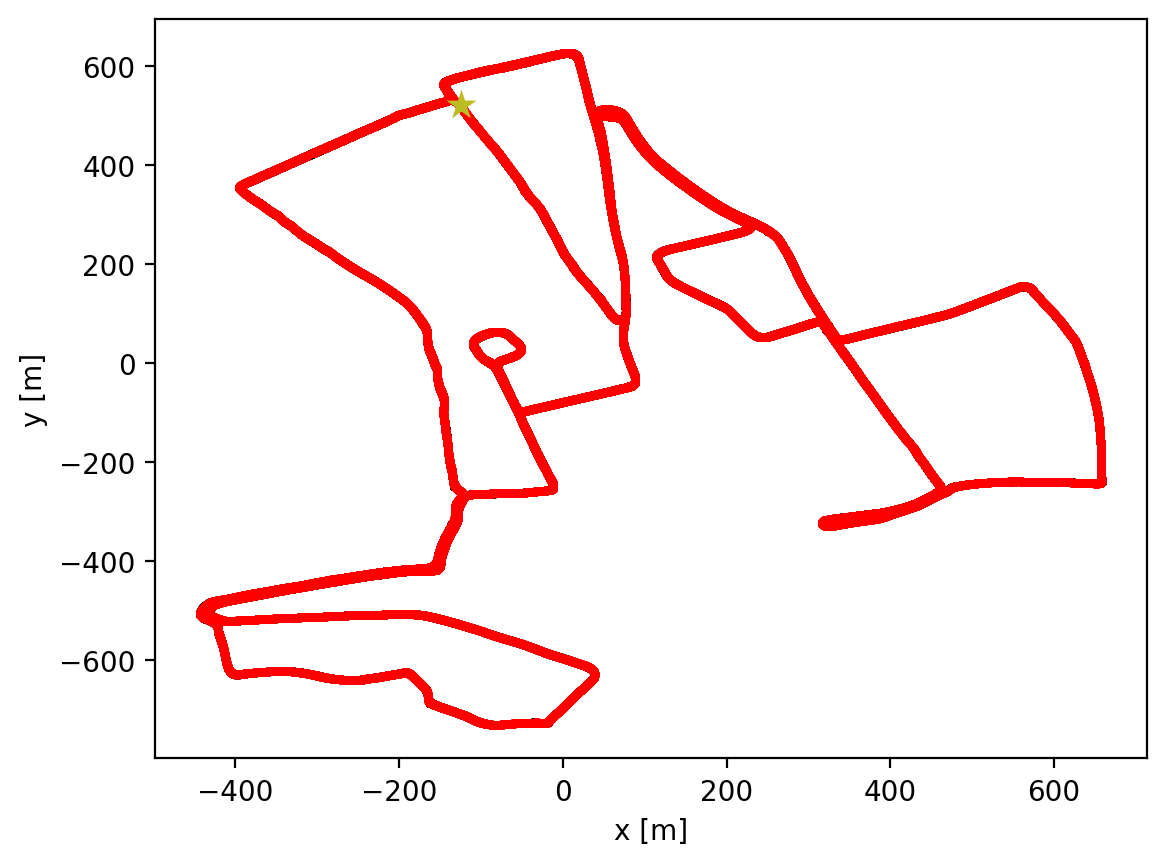} &
    \includegraphics[width=0.153\textwidth]{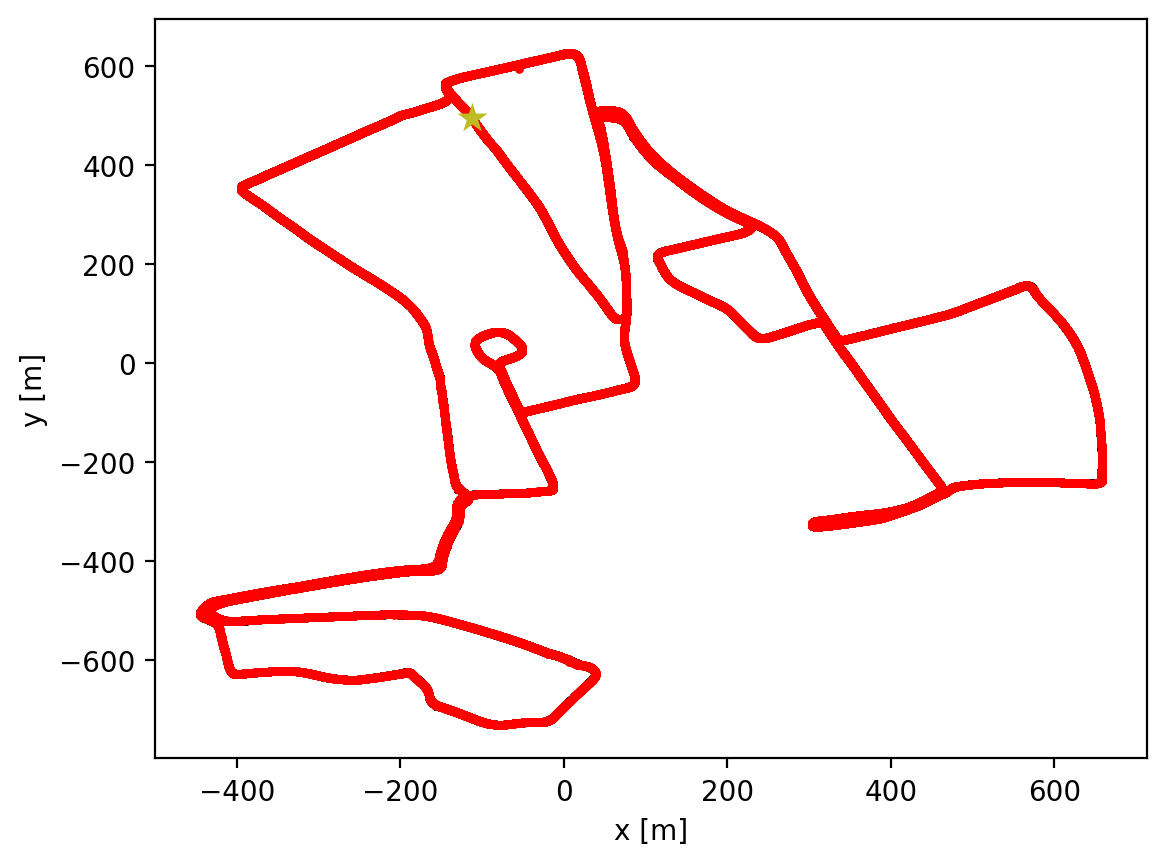} \\
  \end{tabular*}
  \caption{Visualization on CEOxford; the star indicates the starting point. Every method is trained and tested on the CEOxford labels.}
  \label{fig:supp:traj_ceoxford}
\end{figure*}

We report in \cref{tab:supp:sessions_oxford} the mean position (m) / orientation ($^\circ$) error of every QEOxford configuration of the main paper on each test session and averaged, the median position error (m), and the number of the 159\,701 test scans with a position error above 5\,m and above 20\,m. Its last row is the model trained and tested on CEOxford.
On NCLT at $G=256$, a few dozen scans with errors of tens to hundreds of metres decide the mean: the full model has 44 such scans, 43 of them on 2012-02-12 and 2012-02-19. At $G=512$ the full model has 4 scans above 20\,m on NCLT, and on QEOxford no configuration has more than 2.
NCLT~\cite{ncarlevaris-2015a} is recorded from a Segway, whose sensor tilts much more than that of the Oxford car, with a median tilt from the vertical of 2.5$^\circ$ against 1.5$^\circ$ on QEOxford, and 10\% of the NCLT test scans are tilted by more than 5.4$^\circ$. Since the slabs of DuoLoc are fixed in the sensor frame, a tilt of 2$^\circ$ already moves a point 30\,m away by about one slab, and DuoLoc is trained with rotations about the vertical axis only. The error of DuoLoc grows with the tilt faster than that of LEADER~\cite{wu2026leader}. From scans tilted by less than 1$^\circ$ to scans tilted by more than 6$^\circ$, the median position error of DuoLoc rises from 0.25 to 0.33\,m and that of LEADER from 0.23 to 0.27\,m. The tilt therefore explains part of the gap on NCLT, since DuoLoc remains 7\% behind LEADER even on the least tilted scans.
We also show the predicted positions of every method on every test session of QEOxford in \cref{fig:supp:traj_oxford} and of NCLT in \cref{fig:supp:traj_nclt}, and those of the models trained on CEOxford in \cref{fig:supp:traj_ceoxford}. Since these full routes hide errors below a metre, \cref{fig:supp:zoom} zooms in on a 50\,m stretch with a turn, where the mean error of every method is close to its mean over the session.

\section{Output scale, translation augmentation and positional encoding}
\label{sec:supp:head}

We vary three settings of the training and of the head on NCLT ($P=15$, $G=256$) and report the results in \cref{tab:supp:head}: the output scale by which the head's prediction is multiplied (100 in DuoLoc), the horizontal translation augmentation ($\pm2$\,m along $x$ and $\pm3$\,m along $y$), and the number of frequency bands of the Fourier encoding of the point position (6). The table gives the mean and median position (m) / orientation ($^\circ$) error, the mean position error with errors clipped at 5\,m (Clip.), the 90th percentile of the position error (p90, m) and the number of scans above 20\,m.
With an output scale of 10 instead of 100, every robust metric is unchanged and the mean is lower only because fewer scans fail by tens of metres.
With an output scale of 1000, every metric is worse and most gross failures fall on 2012-05-26, so the results are not sensitive to the output scale between 10 and 100, but degrade when it is too large.
Without translation augmentation, every metric is worse and the number of scans above 20\,m more than doubles.
Without the Fourier encoding of the point position, the robust metrics are again worse, and the mean and median are higher than those of the chosen configuration.

\begin{table}[!htb]
  \caption{\textbf{Output scale, translation augmentation and positional encoding} on NCLT ($P=15$, $G=256$).}
  \label{tab:supp:head}
  \centering
  \footnotesize
  \resizebox{\columnwidth}{!}{%
  \begin{tabular}{lccccc}
    \toprule
    Variant & Mean & Median & Clip. & p90 & $>20$\,m \\
    \midrule
    DuoLoc & 0.53 / 1.85 & 0.31 / 1.55 & 0.41 & 0.73 & 44 \\
    \midrule
    output scale 10 & 0.46 / 1.86 & 0.31 / 1.58 & 0.41 & 0.73 & 38 \\
    output scale 1000 & 1.06 / 2.29 & 0.40 / 1.75 & 0.57 & 1.08 & 159 \\
    \midrule
    no translation aug. & 0.62 / 2.09 & 0.34 / 1.66 & 0.47 & 0.88 & 114 \\
    \midrule
    0 Fourier bands & 0.88 / 1.87 & 0.41 / 1.57 & 0.55 & 0.99 & 71 \\
    \bottomrule
  \end{tabular}}
\end{table}

\section{RANSAC settings}
\label{sec:supp:ransac}

We vary the settings of the pose solver for the NCLT model ($P=15$, $G=512$), one at a time and without retraining, and report the results in \cref{tab:supp:ransac}. The default uses an inlier threshold $\tau=2$\,m, 4k range-balanced correspondences and a confidence of 0.95 with at least 300 iterations. The table gives the mean and median position (m) / orientation ($^\circ$) error and the 99th percentile of the position error (m) over all 104\,735 test scans, the number of scans above 20\,m, and the solver time relative to the default.
The inlier threshold has a broad optimum between 1 and 2\,m; 0.5\,m and 5\,m both cost about 0.04\,m in mean position error.
More correspondences help slightly and steadily, at a proportionally higher solver time.
Uniform instead of range-balanced sampling gives a slightly lower mean and median but a higher 99th percentile, and a stricter stopping criterion changes nothing: the solver almost always stops at its minimum number of iterations with a confident hypothesis.

\begin{table}[!htb]
  \caption{\textbf{RANSAC settings} on NCLT ($P=15$, $G=512$), one change at a time from the default.}
  \label{tab:supp:ransac}
  \centering
  \footnotesize
  \resizebox{\columnwidth}{!}{%
  \begin{tabular}{lccccc}
    \toprule
    Setting & Mean & Median & p99 & $>20$\,m & Time \\
    \midrule
    default & 0.371 / 1.80 & 0.260 / 1.55 & 1.82 & 4 & 1.0$\times$ \\
    \midrule
    $\tau=0.5$\,m & 0.412 / 1.99 & 0.265 / 1.61 & 2.86 & 9 & 1.2$\times$ \\
    $\tau=1$\,m & 0.370 / 1.84 & 0.249 / 1.55 & 2.27 & 7 & 1.1$\times$ \\
    $\tau=1.5$\,m & 0.366 / 1.81 & 0.253 / 1.55 & 1.96 & 6 & 1.0$\times$ \\
    $\tau=3$\,m & 0.385 / 1.82 & 0.272 / 1.57 & 1.88 & 4 & 1.0$\times$ \\
    $\tau=5$\,m & 0.407 / 1.88 & 0.290 / 1.61 & 2.05 & 4 & 1.0$\times$ \\
    \midrule
    1k corr. & 0.382 / 1.84 & 0.269 / 1.58 & 1.87 & 8 & 0.5$\times$ \\
    2k corr. & 0.377 / 1.82 & 0.264 / 1.57 & 1.84 & 8 & 0.7$\times$ \\
    8k corr. & 0.367 / 1.79 & 0.256 / 1.54 & 1.81 & 5 & 1.6$\times$ \\
    16k corr. & 0.361 / 1.77 & 0.252 / 1.53 & 1.77 & 3 & 3.3$\times$ \\
    \midrule
    uniform sampling & 0.365 / 1.80 & 0.246 / 1.54 & 1.94 & 4 & 1.1$\times$ \\
    conf.\ 0.999 / 1000 & 0.372 / 1.80 & 0.260 / 1.55 & 1.82 & 5 & 4.3$\times$ \\
    \bottomrule
  \end{tabular}}
\end{table}

\begin{table*}[t]
\centering
\caption{\textbf{Runtime per scan} in ms and number of parameters in millions, for all methods on the same GPU.}
\label{tab:runtime}
\small
\begin{tabular}{lccccccccc}
    \toprule
    & & \multicolumn{4}{c}{QEOxford} & \multicolumn{4}{c}{NCLT} \\
    \cmidrule(lr){3-6}\cmidrule(l){7-10}
    Method & Param. & Prep. & Net. & Solver & Total & Prep. & Net. & Solver & Total \\
    \midrule
    LightLoc~\cite{li2025lightloc} & 21.4 & 0.8 & 8.0 & 3.9 & 12.8 & 1.4 & 7.7 & 3.9 & 13.1 \\
    ReLoc~\cite{moon2026reloc} & 40.5 & 0.8 & 11.6 & 3.9 & 16.4 & 1.5 & 9.6 & 4.0 & 15.3 \\
    LEADER~\cite{wu2026leader} & 73.1 & 12.0 & 43.8 & 2.2 & 58.0 & 3.2 & 46.0 & 2.2 & 52.8 \\
    DuoLoc & 16.5 & 4.7 & 9.5 & 4.4 & 19.4 & 9.1 & 12.0 & 5.1 & 28.1 \\
    \bottomrule
  \end{tabular}
\vspace{1.2em}
\caption{\textbf{Per-session results on CEOxford.} Every method is trained and tested on the CEOxford labels.}
\label{tab:supp:sessions_ceoxford}
\footnotesize
\begin{tabular}{lcccccccc}
    \toprule
    Method & 15-13-06-37 & 17-13-26-39 & 17-14-03-00 & 18-14-14-42 & Mean & Median & $>5$\,m & $>20$\,m \\
    \midrule
    LightLoc~\cite{li2025lightloc} & 0.54 / 0.84 & 0.67 / 0.94 & 0.51 / 0.84 & 0.57 / 0.83 & 0.57 / 0.86 & 0.40 & 650 & 63 \\
    ReLoc~\cite{moon2026reloc} & 0.51 / 0.64 & 0.49 / 0.67 & 0.42 / 0.64 & 0.80 / 0.67 & 0.55 / 0.65 & 0.35 & 465 & 29 \\
    LEADER~\cite{wu2026leader} & 0.37 / 0.80 & 0.41 / 0.90 & 0.36 / 0.84 & 0.35 / 0.76 & 0.37 / 0.83 & 0.29 & 261 & 4 \\
    DuoLoc & 0.26 / 0.59 & 0.28 / 0.55 & 0.25 / 0.52 & 0.27 / 0.54 & 0.27 / 0.55 & 0.19 & 82 & 2 \\
    \bottomrule
  \end{tabular}
\end{table*}

\section{Runtime of each stage}
\label{sec:supp:runtime}
We report in \cref{tab:runtime} the runtime of each stage as the median over 400 consecutive test scans after 100 warm-up scans, for every method on the same GPU (NVIDIA RTX 5070 Ti) with the same protocol, one scan at a time from the raw scan to the pose with GPU synchronization between stages. Preprocessing includes reading the scan and its voxelization or projection, and for LEADER on QEOxford also its ground segmentation and plane fitting, and the total includes the transfers between host and GPU. All methods are timed on the same scans of sessions 15-13-06-37 (QEOxford) and 2012-02-19 (NCLT). LightLoc has 23.0\,M parameters on NCLT, since it uses 100 scene clusters there instead of 25.
LightLoc and ReLoc are faster than DuoLoc, mainly because their preprocessing is a single voxelization while DuoLoc builds two projections, but they are clearly less accurate (\cref{tab:oxford,tab:nclt} of the main paper).
LEADER's network and pose solver together take 46.0\,ms on QEOxford and 48.2\,ms on NCLT, consistent with the 46 and 48\,ms it reports, which are averaged over a batch and leave out its preprocessing.
LightLoc and ReLoc are timed with their released QEOxford and NCLT models.

\section{Training on CEOxford}
\label{sec:supp:ceoxford}

For \cref{tab:ceoxford} of the main paper, every method is trained from scratch on the CEOxford labels of the QEOxford training sessions and tested on the CEOxford labels of the four test sessions.
The scans, the split into sessions and each method's own data pipeline are unchanged, and only the poses are replaced.
LightLoc~\cite{li2025lightloc} and ReLoc~\cite{moon2026reloc} cluster the training poses for their first stage, and these clusters are regenerated from the CEOxford poses.
Each baseline is trained with its released code and the settings it uses for QEOxford, listed in \cref{tab:supp:ceoxford}, and tested with its own evaluation code. In that table, (1) and (2) are the two training stages of LightLoc and ReLoc, the voxel size is in metres, and OneCycle rises from $5\cdot10^{-4}$ to a peak of $5\cdot10^{-3}$.
DuoLoc uses exactly the settings of \cref{tab:supp:hparams}.
We report the per-session results of every method on CEOxford in \cref{tab:supp:sessions_ceoxford}, with the mean position (m) / orientation ($^\circ$) error per test session and averaged over the sessions, the median position error (m), and the number of test scans with a position error above 5\,m and above 20\,m. LightLoc and ReLoc leave out the first and last 5 scans of each session (159\,661 test scans), while LEADER and DuoLoc use all 159\,701.

We made small changes to run the released code of LightLoc and ReLoc with a recent PyTorch~\cite{paszke2019pytorch}, none of which changes the optimization, and train both in full precision, since half precision diverged in the first stage of LightLoc. Each of them was trained on a single RTX 5070 Ti. LEADER was trained with its released code, except that one $3\times3$ determinant in its pose solver is computed on the CPU, which gives the same value and avoids a crash of the batched GPU routine.

\begin{table}[!htb]
  \centering
  \caption{\textbf{Training settings on CEOxford.}}
  \label{tab:supp:ceoxford}
  \footnotesize
  \resizebox{\columnwidth}{!}{%
  \begin{tabular}{lcccccc}
    \toprule
    Method & Epochs & Batch & Optim. & LR & Schedule & Voxel \\
    \midrule
    LightLoc~\cite{li2025lightloc} (1) & 50 & 512 & AdamW & $5\cdot10^{-3}$ & OneCycle & 0.25 \\
    LightLoc (2) & 25 & 256 & AdamW & $5\cdot10^{-3}$ & OneCycle & 0.25 \\
    ReLoc~\cite{moon2026reloc} (1) & 50 & 512 & AdamW & $5\cdot10^{-3}$ & OneCycle & 0.25 \\
    ReLoc (2) & 25 & 256 & AdamW & $5\cdot10^{-3}$ & OneCycle & 0.25 \\
    LEADER~\cite{wu2026leader} & 50 & 25 & Adam & $10^{-3}$ & $\times0.9$ / epoch & 0.20 \\
    DuoLoc & 80 & 8 & AdamW & $10^{-3}$ & see \cref{tab:supp:hparams} & -- \\
    \bottomrule
  \end{tabular}}
\end{table}

\section{Cross-scoring of the CEOxford study}
\label{sec:supp:crossscoring}

We score each model, trained on QEOxford or on CEOxford, against both label sets and report the results in \cref{tab:supp:crossscoring}, averaged over the four test sessions. The cells on the labels a model was trained on are those of \cref{tab:ceoxford} of the main paper, and the other cells are our evaluation of the same models, which are the released models for LightLoc, ReLoc and LEADER on QEOxford.
Scored against the labels it was not trained on, every model has an error of 2.4 to 2.5\,m and 1.8 to 2.2$^\circ$, whatever its accuracy on its own labels.
On the test sessions the two label sets differ by about 2\,m in height and 2$^\circ$ in roll and pitch, and by 0.9\,m horizontally and 0.6$^\circ$ in yaw, which is more than the error of any model and is not removed by a single rigid transform between them.
These cells therefore mainly measure the difference between the two label sets.

\begin{table}[!htb]
  \caption{\textbf{Cross-scoring.} Mean position (m) / orientation ($^\circ$) error of each model against the QEOxford and the CEOxford test labels.}
  \label{tab:supp:crossscoring}
  \centering
  \footnotesize
  \resizebox{\columnwidth}{!}{%
  \begin{tabular}{llcc}
    \toprule
    Method & Trained on & QEOxford labels & CEOxford labels \\
    \midrule
    LightLoc~\cite{li2025lightloc} & QEOxford & 0.83 / 1.12 & 2.51 / 1.93 \\
     & CEOxford & 2.53 / 2.03 & 0.57 / 0.86 \\
    \midrule
    ReLoc~\cite{moon2026reloc} & QEOxford & 0.69 / 0.87 & 2.46 / 1.86 \\
     & CEOxford & 2.54 / 1.97 & 0.55 / 0.65 \\
    \midrule
    LEADER~\cite{wu2026leader} & QEOxford & 0.63 / 1.11 & 2.44 / 2.05 \\
     & CEOxford & 2.44 / 2.22 & 0.37 / 0.83 \\
    \midrule
    DuoLoc & QEOxford & 0.55 / 0.79 & 2.37 / 1.81 \\
     & CEOxford & 2.40 / 1.85 & 0.27 / 0.55 \\
    \bottomrule
  \end{tabular}}
\end{table}

\clearpage
{
    \small
    \bibliographystyle{ieeenat_fullname}
    \bibliography{main}

@article{RadarRobotCarDatasetArXiv,
  author = {Dan Barnes and Matthew Gadd and Paul Murcutt and Paul Newman and Ingmar Posner},
  title = {The {Oxford} {Radar} {RobotCar} Dataset: A Radar Extension to the {Oxford} {RobotCar} Dataset},
  journal = {arXiv preprint arXiv: 1909.01300},
  url = {https://arxiv.org/pdf/1909.01300},
  year = {2019}
}

@ARTICLE { ncarlevaris-2015a,
    AUTHOR = { Nicholas Carlevaris-Bianco and Arash K. Ushani and Ryan M. Eustice },
    TITLE = { University of {Michigan} {North} {Campus} long-term vision and {LiDAR} dataset },
    JOURNAL = { International Journal of Robotics Research },
    YEAR = { 2015 },
    VOLUME = { 35 },
    NUMBER = { 9 },
    PAGES = { 1023--1035 },
}

@ARTICLE{9617633,
  author={Wang, Wei and Wang, Bing and Zhao, Peijun and Chen, Changhao and Clark, Ronald and Yang, Bo and Markham, Andrew and Trigoni, Niki},
  journal={IEEE Sensors Journal}, 
  title={{PointLoc}: Deep Pose Regressor for {LiDAR} Point Cloud Localization}, 
  year={2022},
  volume={22},
  number={1},
  pages={959-968},
  doi={10.1109/JSEN.2021.3128683}}

@article{YU2022108685,
title = {{LiDAR}-based localization using universal encoding and memory-aware regression},
journal = {Pattern Recognition},
volume = {128},
pages = {108685},
year = {2022},
issn = {0031-3203},
doi = {https://doi.org/10.1016/j.patcog.2022.108685},
url = {https://www.sciencedirect.com/science/article/pii/S0031320322001662},
author = {Shangshu Yu and Cheng Wang and Chenglu Wen and Ming Cheng and Minghao Liu and Zhihong Zhang and Xin Li}
}

@inproceedings{wang2023hypliloc,
  title={{HypLiLoc}: Towards effective {LiDAR} pose regression with hyperbolic fusion},
  author={Wang, Sijie and Kang, Qiyu and She, Rui and Wang, Wei and Zhao, Kai and Song, Yang and Tay, Wee Peng},
  booktitle={2023 IEEE/CVF Conference on Computer Vision and Pattern Recognition (CVPR)},
  pages={5176--5185},
  year={2023},
  organization={IEEE}
}

@INPROCEEDINGS{10657300,
  author={Li, Wen and Yang, Yuyang and Yu, Shangshu and Hu, Guosheng and Wen, Chenglu and Cheng, Ming and Wang, Cheng},
  booktitle={2024 IEEE/CVF Conference on Computer Vision and Pattern Recognition (CVPR)}, 
  title={{DiffLoc}: Diffusion Model for Outdoor {LiDAR} Localization}, 
  year={2024},
  volume={},
  number={},
  pages={15045-15054},
  doi={10.1109/CVPR52733.2024.01425}}

@inproceedings{kendall2015posenet,
  title={{PoseNet}: A convolutional network for real-time {6-DOF} camera relocalization},
  author={Kendall, Alex and Grimes, Matthew and Cipolla, Roberto},
  booktitle={Proceedings of the IEEE international conference on computer vision},
  pages={2938--2946},
  year={2015}
}

@INPROCEEDINGS{10204339,
  author={Li, Wen and Yu, Shangshu and Wang, Cheng and Hu, Guosheng and Shen, Siqi and Wen, Chenglu},
  booktitle={2023 IEEE/CVF Conference on Computer Vision and Pattern Recognition (CVPR)}, 
  title={{SGLoc}: Scene Geometry Encoding for Outdoor {LiDAR} Localization}, 
  year={2023},
  volume={},
  number={},
  pages={9286-9295},
  doi={10.1109/CVPR52729.2023.00896}}

@INPROCEEDINGS{10654844,
  author={Yang, Bochun and Li, Zijun and Lil, Wen and Cai, Zhipeng and Wen, Chenglu and Zang, Yu and Muller, Matthias and Wang, Cheng},
  booktitle={2024 IEEE/CVF Conference on Computer Vision and Pattern Recognition (CVPR)}, 
  title={{LiSA}: {LiDAR} Localization with Semantic Awareness}, 
  year={2024},
  volume={},
  number={},
  pages={15271-15280},
  doi={10.1109/CVPR52733.2024.01446}}

@inproceedings{li2025lightloc,
  title={{LightLoc}: Learning outdoor {LiDAR} localization at light speed},
  author={Li, Wen and Liu, Chen and Yu, Shangshu and Liu, Dunqiang and Zhou, Yin and Shen, Siqi and Wen, Chenglu and Wang, Cheng},
  booktitle={2025 IEEE/CVF Conference on Computer Vision and Pattern Recognition (CVPR)},
  pages={6680--6689},
  year={2025},
  organization={IEEE}
}

@InProceedings{Yang_2025_ICCV,
    author    = {Yang, Yuyang and Li, Wen and Ao, Sheng and Xu, Qingshan and Yu, Shangshu and Guo, Yu and Zhou, Yin and Shen, Siqi and Wang, Cheng},
    title     = {{RALoc}: Enhancing Outdoor {LiDAR} Localization via Rotation Awareness},
    booktitle = {Proceedings of the IEEE/CVF International Conference on Computer Vision (ICCV)},
    month     = {October},
    year      = {2025},
    pages     = {3304-3313}
}

@article{moon2026reloc,
  title={{ReLoc}: Rethinking Scene Coordinate Regression Architecture for Robust Outdoor {LiDAR}-based Localization},
  author={Moon, Heejoon and Cho, Yurim and Hong, Je Hyeong},
  journal={arXiv preprint arXiv:2609.33344},
  year={2026}
}

@InProceedings{wu2026leader,
    author    = {Wu, Jianshi and Zhu, Minghang and Liu, Dunqiang and Li, Wen and Ao, Sheng and Shen, Siqi and Wen, Chenglu and Wang, Cheng},
    title     = {{LEADER}: Learning Reliable Local-to-Global Correspondences for LiDAR Relocalization},
    booktitle = {Proceedings of the IEEE/CVF Conference on Computer Vision and Pattern Recognition (CVPR)},
    month     = {June},
    year      = {2026},
    pages     = {9932-9942}
}

@article{zhu2026single,
  title={From Single Scan to Sequential Consistency: A New Paradigm for {LiDAR} Relocalization},
  author={Zhu, Minghang and Wang, Zhijing and Guo, Yuxin and Li, Wen and Ao, Sheng and Wang, Cheng},
  journal={arXiv preprint arXiv:2602.03198},
  year={2026}
}

@article{choudhury2026mb,
  title={{MB-Loc}: Multi-planar Bird's-eye-view Localization in outdoor {LiDAR} scenes},
  author={Choudhury, Ayaan and Savalia, Preet and Pydah, Anirudh and Sharma, Avinash},
  journal={arXiv preprint arXiv:2606.08744},
  year={2026}
}

@inproceedings{Levinson2007MapBasedPV,
  title={Map-Based Precision Vehicle Localization in Urban Environments},
  author={Jesse Levinson and Michael Montemerlo and Sebastian Thrun},
  booktitle={Robotics: Science and Systems Conference},
  year={2007},
  url={https://api.semanticscholar.org/CorpusID:17573047}
}

@INPROCEEDINGS{8593953,
  author={Kim, Giseop and Kim, Ayoung},
  booktitle={2018 IEEE/RSJ International Conference on Intelligent Robots and Systems (IROS)}, 
  title={{Scan Context}: Egocentric Spatial Descriptor for Place Recognition Within {3D} Point Cloud Map}, 
  year={2018},
  volume={},
  number={},
  pages={4802-4809},
  doi={10.1109/IROS.2018.8593953}}

@INPROCEEDINGS{8578568,
  author={Uy, Mikaela Angelina and Lee, Gim Hee},
  booktitle={2018 IEEE/CVF Conference on Computer Vision and Pattern Recognition}, 
  title={{PointNetVLAD}: Deep Point Cloud Based Retrieval for Large-Scale Place Recognition}, 
  year={2018},
  volume={},
  number={},
  pages={4470-4479},
  doi={10.1109/CVPR.2018.00470}}

@ARTICLE{121791,
  author={Besl, P.J. and McKay, Neil D.},
  journal={IEEE Transactions on Pattern Analysis and Machine Intelligence}, 
  title={A method for registration of {3-D} shapes}, 
  year={1992},
  volume={14},
  number={2},
  pages={239-256},
  doi={10.1109/34.121791}}

@article{CHEN1992145,
title = {Object modelling by registration of multiple range images},
journal = {Image and Vision Computing},
volume = {10},
number = {3},
pages = {145-155},
year = {1992},
note = {Range Image Understanding},
issn = {0262-8856},
doi = {https://doi.org/10.1016/0262-8856(92)90066-C},
url = {https://www.sciencedirect.com/science/article/pii/026288569290066C},
author = {Yang Chen and Gérard Medioni}
}

@article{Fischler1981RandomSC,
  title={Random sample consensus: a paradigm for model fitting with applications to image analysis and automated cartography},
  author={Martin A. Fischler and Robert C. Bolles},
  journal={Commun. ACM},
  year={1981},
  volume={24},
  pages={381-395},
  url={https://api.semanticscholar.org/CorpusID:972888}
}

@ARTICLE{4767965,
  author={Arun, K. S. and Huang, T. S. and Blostein, S. D.},
  journal={IEEE Transactions on Pattern Analysis and Machine Intelligence}, 
  title={Least-Squares Fitting of Two {3-D} Point Sets}, 
  year={1987},
  volume={PAMI-9},
  number={5},
  pages={698-700},
  doi={10.1109/TPAMI.1987.4767965}}

@article{vizzo2023kiss,
  title={{KISS-ICP}: In defense of point-to-point {ICP} -- simple, accurate, and robust registration if done the right way},
  author={Vizzo, Ignacio and Guadagnino, Tiziano and Mersch, Benedikt and Wiesmann, Louis and Behley, Jens and Stachniss, Cyrill},
  journal={IEEE Robotics and Automation Letters},
  volume={8},
  number={2},
  pages={1029--1036},
  year={2023},
  publisher={IEEE}
}

@article{article,
author = {Grisetti, Giorgio and Kümmerle, Rainer and Stachniss, Cyrill and Burgard, Wolfram},
year = {2010},
month = {12},
pages = {31-43},
title = {A Tutorial on Graph-Based {SLAM}},
volume = {2},
journal = {IEEE Intelligent Transportation Systems Magazine},
doi = {10.1109/MITS.2010.939925}
}

@article{Shoemake1985AnimatingRW,
  title={Animating rotation with quaternion curves},
  author={Ken Shoemake},
  journal={Proceedings of the 12th annual conference on Computer graphics and interactive techniques},
  year={1985},
  url={https://api.semanticscholar.org/CorpusID:11290566}
}

@inproceedings{he2016deep,
  title={Deep residual learning for image recognition},
  author={He, Kaiming and Zhang, Xiangyu and Ren, Shaoqing and Sun, Jian},
  booktitle={Proceedings of the IEEE conference on computer vision and pattern recognition},
  pages={770--778},
  year={2016}
}

@inproceedings{qi2017pointnet,
  title={{PointNet}: Deep learning on point sets for {3D} classification and segmentation},
  author={Qi, Charles R and Su, Hao and Mo, Kaichun and Guibas, Leonidas J},
  booktitle={Proceedings of the IEEE conference on computer vision and pattern recognition},
  pages={652--660},
  year={2017}
}

@inproceedings{lang2019pointpillars,
  title={{PointPillars}: Fast encoders for object detection from point clouds},
  author={Lang, Alex H and Vora, Sourabh and Caesar, Holger and Zhou, Lubing and Yang, Jiong and Beijbom, Oscar},
  booktitle={2019 IEEE/CVF conference on computer vision and pattern recognition (CVPR)},
  pages={12689--12697},
  year={2019},
  organization={IEEE}
}

@inproceedings{choy20194d,
  title={{4D} spatio-temporal {ConvNets}: {Minkowski} convolutional neural networks},
  author={Choy, Christopher and Gwak, JunYoung and Savarese, Silvio},
  booktitle={2019 IEEE/CVF conference on computer vision and pattern recognition (CVPR)},
  pages={3070--3079},
  year={2019},
  organization={IEEE}
}

@INPROCEEDINGS{8967762,
  author={Milioto, Andres and Vizzo, Ignacio and Behley, Jens and Stachniss, Cyrill},
  booktitle={2019 IEEE/RSJ International Conference on Intelligent Robots and Systems (IROS)}, 
  title={{RangeNet++}: Fast and Accurate {LiDAR} Semantic Segmentation}, 
  year={2019},
  volume={},
  number={},
  pages={4213-4220},
  doi={10.1109/IROS40897.2019.8967762}}

@inproceedings{woo2018cbam,
  title={{CBAM}: Convolutional block attention module},
  author={Woo, Sanghyun and Park, Jongchan and Lee, Joon-Young and Kweon, In So},
  booktitle={European conference on computer vision},
  pages={3--19},
  year={2018},
  organization={Springer}
}

@article{mildenhall2021nerf,
  title={{NeRF}: Representing scenes as neural radiance fields for view synthesis},
  author={Mildenhall, Ben and Srinivasan, Pratul P and Tancik, Matthew and Barron, Jonathan T and Ramamoorthi, Ravi and Ng, Ren},
  journal={Communications of the ACM},
  volume={65},
  number={1},
  pages={99--106},
  year={2021},
  publisher={ACM, New York, NY, USA}
}

@article{loshchilov2017decoupled,
  title={Decoupled weight decay regularization},
  author={Loshchilov, Ilya},
  journal={arXiv preprint arXiv:1711.05101},
  year={2017}
}

@inproceedings{
yu2025gtrloc,
title={{GTR-Loc}: Geospatial Text Regularization Assisted Outdoor {LiDAR} Localization},
author={Shangshu Yu and Wen Li and Xiaotian Sun and Zhimin Yuan and Xin Wang and Sijie Wang and Rui She and Cheng Wang},
booktitle={The Thirty-ninth Annual Conference on Neural Information Processing Systems},
year={2025},
url={https://openreview.net/forum?id=2Y2m0DZBfL}
}

@INPROCEEDINGS{9423215,
  author={Komorowski, Jacek},
  booktitle={2021 IEEE Winter Conference on Applications of Computer Vision (WACV)}, 
  title={{MinkLoc3D}: Point Cloud Based Large-Scale Place Recognition}, 
  year={2021},
  volume={},
  number={},
  pages={1789-1798},
  doi={10.1109/WACV48630.2021.00183}}

@inproceedings{10.1109/ICRA46639.2022.9811737,
author = {Hou, Zhixing and Yan, Yan and Xu, Chengzhong and Kong, Hui},
title = {{HiTPR}: Hierarchical Transformer for Place Recognition in Point Cloud},
year = {2022},
publisher = {IEEE Press},
url = {https://doi.org/10.1109/ICRA46639.2022.9811737},
doi = {10.1109/ICRA46639.2022.9811737},
booktitle = {2022 International Conference on Robotics and Automation (ICRA)},
pages = {2612–2618},
numpages = {7}
}

@InProceedings{Xia_2023_ICCV,
    author    = {Xia, Yan and Gladkova, Mariia and Wang, Rui and Li, Qianyun and Stilla, Uwe and Henriques, Jo\~ao F and Cremers, Daniel},
    title     = {{CASSPR}: Cross Attention Single Scan Place Recognition},
    booktitle = {Proceedings of the IEEE/CVF International Conference on Computer Vision (ICCV)},
    month     = {October},
    year      = {2023},
    pages     = {8461-8472}
}

@InProceedings{Wang_2019_ICCV,
author = {Wang, Yue and Solomon, Justin M.},
title = {Deep Closest Point: Learning Representations for Point Cloud Registration},
booktitle = {Proceedings of the IEEE/CVF International Conference on Computer Vision (ICCV)},
month = {October},
year = {2019}
}

@article{chen2023sc2pcrpp,
author = {Chen, Zhi and Sun, Kun and Yang, Fan and Guo, Lin and Tao, Wenbing},
year = {2023},
month = {05},
pages = {12358-12376},
title = {{SC2-PCR++}: Rethinking the Generation and Selection for Efficient and Robust Point Cloud Registration},
volume = {45},
journal = {IEEE Transactions on Pattern Analysis and Machine Intelligence},
doi = {10.1109/TPAMI.2023.3272557}
}

@article{paszke2019pytorch,
  title={{PyTorch}: An imperative style, high-performance deep learning library},
  author={Paszke, Adam and Gross, Sam and Massa, Francisco and Lerer, Adam and Bradbury, James and Chanan, Gregory and Killeen, Trevor and Lin, Zeming and Gimelshein, Natalia and Antiga, Luca and others},
  journal={Advances in neural information processing systems},
  volume={32},
  year={2019}
}

@INPROCEEDINGS{kim2010multiple,
  author={Kim, Been and Kaess, Michael and Fletcher, Luke and Leonard, John and Bachrach, Abraham and Roy, Nicholas and Teller, Seth},
  booktitle={2010 IEEE International Conference on Robotics and Automation}, 
  title={Multiple relative pose graphs for robust cooperative mapping}, 
  year={2010},
  volume={},
  number={},
  pages={3185-3192},
  doi={10.1109/ROBOT.2010.5509154}}

@INPROCEEDINGS{kim2022ltmapper,
  author={Kim, Giseop and Kim, Ayoung},
  booktitle={2022 International Conference on Robotics and Automation (ICRA)}, 
  title={{LT-mapper}: A Modular Framework for {LiDAR}-based Lifelong Mapping}, 
  year={2022},
  volume={},
  number={},
  pages={7995-8002},
  doi={10.1109/ICRA46639.2022.9811916}}

@inproceedings{xu2021rpvnet,
  title={{RPVNet}: A deep and efficient range-point-voxel fusion network for {LiDAR} point cloud segmentation},
  author={Xu, Jianyun and Zhang, Ruixiang and Dou, Jian and Zhu, Yushi and Sun, Jie and Pu, Shiliang},
  booktitle={2021 IEEE/CVF international conference on computer vision (ICCV)},
  pages={16004--16013},
  year={2021},
  organization={IEEE}
}

@inproceedings{zhou2020end,
  title={End-to-end multi-view fusion for {3D} object detection in {LiDAR} point clouds},
  author={Zhou, Yin and Sun, Pei and Zhang, Yu and Anguelov, Dragomir and Gao, Jiyang and Ouyang, Tom and Guo, James and Ngiam, Jiquan and Vasudevan, Vijay},
  booktitle={Conference on Robot Learning},
  pages={923--932},
  year={2020},
  organization={PMLR}
}

@inproceedings{li2022cpgnet,
  title={{CPGNet}: Cascade point-grid fusion network for real-time {LiDAR} semantic segmentation},
  author={Li, Xiaoyan and Zhang, Gang and Pan, Hongyu and Wang, Zhenhua},
  booktitle={2022 International Conference on Robotics and Automation (ICRA)},
  pages={11117--11123},
  year={2022},
  organization={IEEE}
}

@inproceedings{luo2023bevplace,
  title={{BEVPlace}: Learning {LiDAR}-based place recognition using bird's eye view images},
  author={Luo, Lun and Zheng, Shuhang and Li, Yixuan and Fan, Yongzhi and Yu, Beinan and Cao, Si-Yuan and Li, Junwei and Shen, Hui-Liang},
  booktitle={2023 IEEE/CVF International Conference on Computer Vision (ICCV)},
  pages={8666--8675},
  year={2023},
  organization={IEEE}
}

@ARTICLE{ma2022ral,
  author={Ma, Junyi and Zhang, Jun and Xu, Jintao and Ai, Rui and Gu, Weihao and Chen, Xieyuanli},
  journal={IEEE Robotics and Automation Letters}, 
  title={{OverlapTransformer}: An Efficient and Yaw-Angle-Invariant Transformer Network for {LiDAR}-Based Place Recognition}, 
  year={2022},
  volume={7},
  number={3},
  pages={6958-6965},
  doi={10.1109/LRA.2022.3178797}}

@INPROCEEDINGS{5509700,
  author={Levinson, Jesse and Thrun, Sebastian},
  booktitle={2010 IEEE International Conference on Robotics and Automation}, 
  title={Robust vehicle localization in urban environments using probabilistic maps}, 
  year={2010},
  volume={},
  number={},
  pages={4372-4378},
  doi={10.1109/ROBOT.2010.5509700}}

@ARTICLE{7490340,
  author={Paden, Brian and Čáp, Michal and Yong, Sze Zheng and Yershov, Dmitry and Frazzoli, Emilio},
  journal={IEEE Transactions on Intelligent Vehicles}, 
  title={A Survey of Motion Planning and Control Techniques for Self-Driving Urban Vehicles}, 
  year={2016},
  volume={1},
  number={1},
  pages={33-55},
  doi={10.1109/TIV.2016.2578706}}

@article{yu2021cofinet,
  title={{Cofinet}: Reliable coarse-to-fine correspondences for robust pointcloud registration},
  author={Yu, Hao and Li, Fu and Saleh, Mahdi and Busam, Benjamin and Ilic, Slobodan},
  journal={Advances in Neural Information Processing Systems},
  volume={34},
  pages={23872--23884},
  year={2021}
}

@inproceedings{10.1609/aaai.v39i9.33055,
author = {Yuan, Yongzhe and Wu, Yue and Fan, Xiaolong and Gong, Maoguo and Miao, Qiguang and Ma, Wenping},
title = {Where precision meets efficiency: transformation diffusion model for point cloud registration},
year = {2025},
isbn = {978-1-57735-897-8},
publisher = {AAAI Press},
url = {https://doi.org/10.1609/aaai.v39i9.33055},
doi = {10.1609/aaai.v39i9.33055},
booktitle = {Proceedings of the Thirty-Ninth AAAI Conference on Artificial Intelligence and Thirty-Seventh Conference on Innovative Applications of Artificial Intelligence and Fifteenth Symposium on Educational Advances in Artificial Intelligence},
articleno = {1082},
numpages = {9},
series = {AAAI'25/IAAI'25/EAAI'25}
}

@article{warrier2026crossweave,
  title={CrossWeave: Cross-Modal Scene and Instance Retrieval from Sparse 2D-3D Alignment},
  author={Warrier, Aadith and Punnavajhala, Gnana Prakash and Tourani, Siddharth and Khan, Muhammad Haris and Sharma, Avinash and Krishna, Madhava},
  journal={arXiv preprint arXiv:2610.40525},
  year={2026}
}
}
\end{document}